\documentclass[11pt]{article}
\usepackage[a4paper,margin=1in]{geometry}
\usepackage[nottoc,numbib]{tocbibind}
\usepackage{lmodern}
\usepackage[dvipsnames]{xcolor}

\usepackage{amsmath, amssymb, amsthm, mathtools}
\usepackage{bm, mathrsfs, dsfont}
\allowdisplaybreaks

\usepackage{graphicx, booktabs, float}

\usepackage{authblk}
\usepackage[round]{natbib}
\usepackage[hyphens]{url}
\usepackage{fancyhdr}

\usepackage{hyperref}
\hypersetup{colorlinks=true, citecolor=Plum, linkcolor=PineGreen}
\usepackage{cleveref}

\theoremstyle{plain}
\newtheorem{theorem}{Theorem}[section]
\newtheorem{definition}{Definition}[section]

\newtheorem{lemma}{Lemma}[section]
\newtheorem{corollary}{Corollary}[section]

\theoremstyle{definition}
\newtheorem{remark}{Remark}[section]

\newcommand{\R}{\mathbb R}

\newcommand{\E}{\mathbb E}
\DeclareMathOperator{\Var}{Var}
\DeclareMathOperator{\Cov}{Cov}

\DeclareMathOperator{\rank}{rank}
\DeclareMathOperator{\tr}{tr}
\DeclareMathOperator{\spanset}{span}

\DeclareMathOperator*{\argmin}{arg\,min}

\renewcommand{\epsilon}{\varepsilon}

\newcommand{\st}{\text{ s.t. }}

\title{Optimal Gaussian Approximations Can Jump in R\'enyi Variational Inference}

\author{Ian Zhang\thanks{Equal contribution. Correspondence to
    Ian Zhang (\texttt{ianz.zhang@mail.utoronto.ca}) and
    Noah Ripstein (\texttt{noah.ripstein@mail.utoronto.ca}).}}
\author{Noah Ripstein\protect\footnotemark[1]}
\affil{Department of Statistical Sciences, University of Toronto, Toronto, Canada}

\date{\today}

\begin{document}
\maketitle

\begin{abstract}
    In R\'enyi $\alpha$-variational inference, changing the divergence order $\alpha$ can change which features of the target distribution a variational approximation captures. Let $P$ be a mixture of $K \geq 2$ Gaussians in $\R^d$ with distinct means. We show that the parameters of a Gaussian $Q$ minimizing $D_\alpha(Q\|P)$ cannot be chosen continuously in $\alpha$ once we scale the component means by a sufficiently large factor $\mu$, keeping the positive weights and covariance matrices fixed. For each such mixture, we also obtain a strictly positive lower bound on the worst-case amortization gap that holds for every continuous predictor of the optimal parameters. As $\mu \to \infty$ with $t = \alpha\log\mu > 0$ fixed, the minimum divergence converges to a piecewise linear function of $t$ determined by the weights and the arrangement of the means, and wherever its slope exists, it gives the number of directions in which an optimal Gaussian is broad for all sufficiently large $\mu$. For all sufficiently large $\mu$, the number of broad directions is nonincreasing in $\alpha$. In one dimension, it drops from one to zero at a unique order $\alpha_c$ satisfying $\alpha_c\log\mu \to \log(1/w_*)$, where $w_*$ is the largest mixture weight.
\end{abstract}

\section{Introduction}\label{sec:introduction}

Variational inference (VI) approximates a posterior distribution by minimizing a divergence over a tractable family of distributions \citep{bleiVariationalInferenceReview2017}. For example, if we fit a single Gaussian to a posterior with two well-separated modes, a broad Gaussian can cover both modes, while a narrow Gaussian centred near one mode puts little probability on the other. Standard VI minimizes the reverse Kullback-Leibler (KL) divergence and tends to be \textit{mode-seeking} \citep{shengModeCollapseMeanField2025, foglianiAnnealingVariationalInference2026}. \smash{R\'enyi} VI introduces a divergence order $\alpha$ that interpolates between mode-seeking and mass-covering behaviour \citep{liRenyiDivergenceVariational2016, hernandez-lobatoBlackBoxAlphaDivergence2016}, with $\alpha = 1$ recovering standard VI and smaller orders favouring mass-covering approximations.

Even for a fixed posterior, the preferred value of $\alpha$ can depend on how the approximation will be used. In Bayesian neural network regression, \citet{liRenyiDivergenceVariational2016} found that prediction error and predictive log-likelihood can favour different divergence orders. For a correlated Gaussian posterior approximated by a factorized Gaussian, \citet{margossianVariationalInferenceUncertainty2025} showed that the entropy of the optimal approximation varies continuously with $\alpha$ and equals the posterior entropy at a unique order in $(0, 1)$.

Because fitting a separate approximation at each value of $\alpha$ can be costly, amortized VI provides a way to share this cost across related inference problems \citep{gershmanAmortizedInferenceProbabilistic2014, amosTutorialAmortizedOptimization2023}. \citet{battagliaAmortisingHyperparametersGeneralised2025} held the data fixed and trained a single model to approximate the posterior across a range of prior and loss hyperparameters, including a power on the likelihood \citep[see also][]{carmonaScalableSemiModularInference2022, elsemullerSensitivityAwareAmortizedBayesian2024, sunAmortizedSimulationbasedInference2026}. In shallow Bayesian linear networks, how the likelihood power should scale with network width can depend on whether one wants to recover the untempered posterior predictive mean or variance \citep{zhangImpactLikelihoodTempering2026}. In \smash{R\'enyi} VI, one could similarly amortize over $\alpha$ by learning a function that predicts the optimal variational parameters from it.

A neural network with continuous activation functions gives a continuous predictor. If the optimal parameters cannot be chosen continuously in $\alpha$, any such network must incur a strictly positive excess divergence at some order, known as the amortization gap \citep{cremerInferenceSuboptimalityVariational2018, margossianAmortizedVariationalInference2024}. Methods that amortize over a hyperparameter often rely on the optimal solution varying continuously with it \citep{lorraineStochasticHyperparameterOptimization2018}. \citet{dosovitskiyYouOnlyTrain2019}, for instance, describe the existence of a continuous optimal predictor as ``the most restrictive condition'' of their analysis. We therefore study the continuity of the optimal variational parameters as a function of $\alpha$ and the location of any discontinuities.

In this paper, we approximate a Gaussian mixture by a single Gaussian, allowing both its mean and covariance matrix to vary. For example, if the means of three well-separated components form a triangle in $\R^2$, a Gaussian covering all three must be broad in two directions. As $\alpha$ increases, the optimal Gaussian can become narrow in one direction at a time or in both directions at once, depending on the restrictions on its covariance matrix. Related work has focused on different regimes. \citet{margossianVariationalInferenceLocationScale2025} studied an equally weighted mixture of two Gaussians under the reverse KL with the scale held fixed, and \citet{zellingerEvenMoreGuarantees2026} showed that mean recovery for a fixed-scale Gaussian approximation to a symmetric mixture of uniforms can depend on the divergence order. For two well-separated components, \citet{shengModeCollapseMeanField2025} showed that the optimal mean-field approximation under the reverse KL switches from one component to the other as the mixture weight crosses a threshold. Here, we instead fix the target and vary the divergence order. Earlier work also examined related Gaussian mixtures numerically \citep{minkaDivergenceMeasuresMessage2005, matsumotoSurprisalRenyiFreeEnergy2026}, with \citet{ardeshiriAnalyticalApproximationsBayesian2015} plotting the fitted mean and standard deviation over a range of divergence orders. However, a numerical sweep cannot distinguish a discontinuity from a rapid continuous change in the optimal parameters, and the fitted approximation can depend on the initialization \citep{matsumotoSurprisalRenyiFreeEnergy2026} and may only be locally optimal \citep{bertholomAsymptoticsAlphaDivergenceVariational2024}.

Our main result considers mixtures of $K \geq 2$ Gaussians in $\R^d$ with means $\mu a_1,\ldots,\mu a_K$, where the $a_i$ are distinct. We fix the $a_i$, the positive mixture weights, and the component covariance matrices, which need not be equal. For all sufficiently large $\mu$, the optimal parameters cannot be chosen continuously on $(0,1]$, and as $\alpha$ increases, the number of directions in which an optimal Gaussian is broad decreases in one or more jumps (Theorem~\ref{thm:separated-mixtures}). Specifically, for each nonempty subset $\mathcal C$ of components, let $w_{\mathcal C}$ be its total weight and $d_{\mathcal C}$ the dimension of the smallest affine subspace containing its means. For an unrestricted covariance matrix and fixed $t = \alpha\log\mu > 0$, the minimum divergence converges to
\begin{equation*}
    f(t) = \min_{\mathcal C}\left\{d_{\mathcal C}t + \log\frac{1}{w_{\mathcal C}}\right\} \quad \text{as } \mu \to \infty.
\end{equation*}
For a block diagonal covariance matrix, including the mean-field case, we project the means onto each block and sum the corresponding dimensions to obtain $d_{\mathcal C}$.

At each $t$ where $f$ is differentiable, every optimal Gaussian is broad in $f'(t)$ directions for all sufficiently large $\mu$. If the lines attaining $f(t_0)$ have exactly two distinct slopes $k_1 > k_2$, then the number of broad directions decreases from $k_1$ to $k_2$ at a unique order $\alpha_c$ near $t_0/\log\mu$, with $\alpha_c\log\mu \to t_0$. In one dimension, the optimal Gaussian switches from broad to narrow at a unique order $\alpha_c$ satisfying $\alpha_c\log\mu \to \log(1/w_*)$, where $w_*$ is the largest weight (Corollary~\ref{thm:critical-order}). In the triangle example with an unrestricted covariance matrix, the number of broad directions decreases from two to one and then to zero. In Section~\ref{sec:several-components}, we also test 270 random mixtures of three to five Gaussians. At $\mu = 10^6$, the successive decreases we detected agreed with the changes in slope of $f$ for 267 of them. For finite $\mu$, we propose a simple rule to predict which components the optimal Gaussian covers at each order as well.

At fixed separation, we can say more for the two-component mixture $w\mathcal N(\mu,1)+(1-w)\mathcal N(-\mu,1)$. For $w = 1/2$, the optimal parameters cannot be chosen continuously for any $\mu \geq 3$ (Theorem~\ref{thm:main-symmetric}). Keeping $\mu = 3$ and increasing $w$ to $1-10^{-5}$, we obtain a unique, continuously varying optimum even though the target is still bimodal (Theorem~\ref{thm:imbalanced-continuity}). These two-component results extend to $\R^d$ when the components have a common covariance matrix and the approximating Gaussian has an unrestricted covariance matrix (Appendix~\ref{app:multivariate}).

For the mixtures in Theorem~\ref{thm:separated-mixtures} with sufficiently large $\mu$, we obtain a strictly positive lower bound on the worst-case amortization gap that applies to every continuous predictor (Theorem~\ref{cor:amortization-gap}). For the equally weighted two-component mixture above, we obtain such a bound for every $\mu \geq 3$.

\section{Background}\label{sec:background}
Let $\Pi(\cdot \mid \mathcal D)$ denote the posterior distribution of $\theta \in \Theta \subseteq \R^d$ given data $\mathcal D$. Standard VI approximates this posterior by minimizing the reverse KL divergence over a variational family $ \mathcal Q = \{Q_\psi : \psi \in \Psi\}$, where $\Psi \subseteq \R^k$ \citep{bleiVariationalInferenceReview2017}. Writing $\pi(\cdot \mid \mathcal D)$ and $q_\psi$ for the posterior and variational densities, respectively, we assume that $q_\psi(\theta) > 0$ only where $\pi(\theta \mid \mathcal D) > 0$.

\smash{R\'enyi} $\alpha$-variational inference ($\alpha$-VI) minimizes \smash{R\'enyi}'s $\alpha$-divergence \citep{renyiMeasuresEntropyInformation1961, liRenyiDivergenceVariational2016}.

\begin{definition}[\smash{R\'enyi} $\alpha$-divergence]
    Let $P$ and $Q$ have densities $p$ and $q$ on $\Theta$, respectively. For $\alpha > 0$, $\alpha \neq 1$, the \smash{R\'enyi} $\alpha$-divergence of $P$ with respect to $Q$ is
    \begin{equation*}
        D_\alpha(P\|Q) = \frac{1}{\alpha - 1} \log \int_{\Theta} p(x)^\alpha q(x)^{1-\alpha}\,dx.
    \end{equation*}
\end{definition}

In this paper, we restrict our attention to divergence orders $\alpha \in (0,1]$ and define $D_1(P \| Q) = D_{\mathrm{KL}}(P \| Q)$ by continuity from the left. Moreover, $D_\alpha(P \| Q)$ is nondecreasing in $\alpha$ \citep{vanervenRenyiDivergenceKullbackLeibler2014}. When the minimum is attained, we approximate $\Pi(\cdot \mid \mathcal D)$ with $Q_\alpha^* = Q_{\psi_\alpha^*}$, where
\begin{equation*}
    \psi_\alpha^* \in \mathcal M_\alpha \coloneqq \argmin_{\psi \in \Psi} D_\alpha(Q_\psi \| \Pi(\cdot \mid \mathcal D)).
\end{equation*}
In particular, when $\alpha = 1$, we recover standard VI.

Notice that rescaling the objective by $1/\alpha$ does not change the set of minimizers. By the skew symmetry of the \smash{R\'enyi} divergence \citep{vanervenRenyiDivergenceKullbackLeibler2014}, for any fixed $Q \in  \mathcal Q$ and $0 < \alpha < 1$,
\begin{align*}
    \frac{1}{\alpha} D_\alpha(Q \| \Pi(\cdot \mid \mathcal D)) &= \frac{1}{1-\alpha} D_{1-\alpha}(\Pi(\cdot \mid \mathcal D) \| Q) \\
    &\to D_{\mathrm{KL}}(\Pi(\cdot \mid \mathcal D) \| Q) 
\end{align*}
as $\alpha \to 0^+$.

\section{Motivation}\label{sec:motivation}
For a fixed dataset $\mathcal D$ and an interval $\mathcal A \subseteq (0,1]$, we aim to learn a neural network $f_\phi : \mathcal A \to \Psi$ such that $f_\phi(\alpha) \in \mathcal M_\alpha$ for every $\alpha \in \mathcal A$. If the network has continuous activation functions, this is possible only if the optimal parameters can be chosen continuously in $\alpha$.

\begin{definition}[Continuous selection]\label{def:continuous-selection}
    A \textit{continuous selection} of optimal parameters on an interval $\mathcal A \subseteq (0,1]$ is a continuous map $\alpha \mapsto \psi_\alpha$ from $\mathcal A$ to $\Psi$ such that $\psi_\alpha \in \mathcal M_\alpha$ for every $\alpha \in \mathcal A$.
\end{definition}

Depending on the choice of $\alpha$, the optimal variational approximation may be mass-covering or mode-seeking \citep{minkaDivergenceMeasuresMessage2005}. Suppose, for example, that for $\alpha$ in a neighbourhood of some $\alpha_c$, a broad Gaussian and a narrow Gaussian both locally minimize the divergence. If the broad Gaussian is globally optimal just below $\alpha_c$ and the narrow Gaussian just above it, the optimal parameters jump at $\alpha_c$. In Section~\ref{sec:general}, we show that for any univariate Gaussian mixture with fixed positive weights, there is exactly one such order when the component means are sufficiently far apart. Notice that a continuous predictor moving from the broad Gaussian to the narrow one must attain every intermediate standard deviation, and the resulting Gaussian need not be optimal.

For a function $f : \mathcal A \to \Psi$ and $\alpha \in \mathcal A$, we define the \textit{amortization gap} by
\begin{align*}
    \mathfrak G_{\mathrm{amort}}^\alpha(f) \coloneqq{} & D_\alpha\left(Q_{f(\alpha)} \| \Pi(\cdot \mid \mathcal D)\right) \\
    & - \inf_{\psi \in \Psi} D_\alpha\left(Q_\psi \| \Pi(\cdot \mid \mathcal D)\right),
\end{align*}
provided the infimum is finite. This gap is nonnegative and equals zero precisely when $f(\alpha) \in \mathcal M_\alpha$.

For the network $f_\phi$, the worst-case and average amortization gaps are $\sup_{\alpha \in \mathcal A} \mathfrak G_{\mathrm{amort}}^\alpha(f_\phi)$ and $\E_{\alpha \sim \rho}[\mathfrak G_{\mathrm{amort}}^\alpha(f_\phi)]$, respectively, where $\rho$ is a distribution on $\mathcal A$.

\section{Gaussian Mixture Models}\label{sec:symmetric}\label{sec:general}
For $0 \leq w \leq 1$ and $\mu > 0$, we consider the Gaussian mixture
\begin{equation*}
    P_{w, \mu} = w \mathcal N(\mu, 1) + (1 - w) \mathcal N(-\mu, 1)
\end{equation*}
and the variational family
\begin{equation*}
     \mathcal Q = \{\mathcal N(m, s^2) : m \in \R, s > 0\}.
\end{equation*}
For $\psi = (m,s) \in \Psi = \R \times \R_+$, write $Q_\psi = \mathcal N(m,s^2)$.

Notice that if $X \sim P_{w,\mu}$, then $-X \sim P_{1-w,\mu}$. Since the reflection of $Q_{m,s}$ is $Q_{-m,s}$, it suffices to consider $w \geq 1/2$. When $w = 1$, the target distribution itself belongs to $ \mathcal Q$. So, in the two-component setting, we restrict our attention to $w \in [1/2,1)$.

Full proofs are given in Appendix~\ref{app:symmetric-proofs}.

For $\alpha \in (0,1]$ and $\psi \in \Psi$, write
\begin{equation*}
    F_\alpha(\psi) = D_\alpha(Q_\psi \| P_{w,\mu}), \qquad H_\alpha(\psi) = \frac{F_\alpha(\psi)}{\alpha},
\end{equation*}
and set $H_0(\psi) = D_{\mathrm{KL}}(P_{w,\mu} \| Q_\psi)$.

For $\alpha \in [0,1]$, let $\mathcal M_\alpha$ be the set of global minimizers of $H_\alpha$ over $\Psi$. By Lemma~\ref{lem:stability-minimizers}, $\mathcal M_\alpha$ is nonempty and varies upper hemicontinuously with $\alpha$ \citep{bergeTopologicalSpaces1963}. At $\alpha = 0$, the optimal Gaussian has the same mean and variance as $P_{w,\mu}$, given by
\begin{equation*}
    M = (2w-1)\mu, \qquad V = 1 + 4w(1-w)\mu^2,
\end{equation*}
respectively. Moreover, for all sufficiently small $\alpha > 0$, the global minimizer $\psi_\alpha$ is unique and $\psi_\alpha \to \psi_0 = (M,\sqrt V)$ as $\alpha \to 0^+$ (Lemma~\ref{lem:general-small-order-minimizer}).



\subsection{Discontinuity for Sufficiently Separated Components}

For $w \in [1/2, 1)$, we separate the optimal Gaussians for small $\alpha$ from those at $\alpha = 1$ by their standard deviations. A continuous selection would have to attain every intermediate standard deviation. For all sufficiently large $\mu$, however, no optimal Gaussian has standard deviation $8$ at any $\alpha \in (0,1]$ (Appendix~\ref{app:large-separation-proof}).


\begin{theorem}\label{thm:large-separation}
    Fix $w \in [1/2,1)$. There exists some $\mu_0 > 0$, depending only on $w$, such that for every $\mu \geq \mu_0$, the following hold.
    \begin{enumerate}
        \item[(i)] There exists some $\alpha_c \in (0,1)$ such that $\mathcal M_{\alpha_c}$ contains both a point $(m,s)$ with $s > 8$ and a point $(m',s')$ with $s' < 8$.
        \item[(ii)] There is no continuous selection of optimal parameters on $(0,1]$.
    \end{enumerate}
\end{theorem}

\subsection{Location of the Discontinuity}\label{sec:location-discontinuity}
In Theorem~\ref{thm:large-separation}, we establish that there exists a jump in $\alpha \in (0, 1)$. However, the theorem does not give the order of the jump, nor does it say whether the optimal Gaussian can switch back. We now discuss where the jump occurs. 

Here, we compare the losses of the narrow Gaussian $Q_{\mu,1}$ and the broad Gaussian $Q_{\psi_0}$. For the narrow $Q_{\mu, 1}$, we notice it is exactly the heavier component of $P_{w, \mu}$. By \eqref{eq:heavy-component-bound}, its loss satisfies 
\begin{equation}\label{eq:narrow-bound}
    F_\alpha(\mu, 1) \leq \log \frac 1w, \qquad \forall \alpha \in (0, 1],
\end{equation}
and this bound is independent of $\alpha$ and $\mu$. 

On the other hand, the broad Gaussian $Q_{\psi_0}$ has the same mean and variance as $P_{w, \mu}$, so it covers both modes. By skew symmetry, the monotonicity of \smash{R\'enyi} divergence in $\alpha$, and \eqref{eq:moment-matching-bound}, its loss satisfies \begin{equation}\label{eq:broad-bound}
F_\alpha(\psi_0) \leq \frac{\alpha}{2(1-\alpha)} \log V, \qquad \forall \alpha \in (0, 1),
\end{equation}
and this bound tends to zero as $\alpha \to 0^+$, but grows with both $\alpha$ and $\mu$.

The two bounds \eqref{eq:narrow-bound} and \eqref{eq:broad-bound} are equal at $\alpha = \bar \alpha$, where
\begin{equation}\label{eq:alpha-bar}
    \bar\alpha = \frac{\log(1/w)}{\log(1/w) + \frac{1}{2}\log V}.
\end{equation}
Below $\bar\alpha$, the bound for the broad Gaussian is smaller, while above it the bound for the narrow Gaussian is smaller. Since $(1/2) \log V$ grows like $\log \mu$, we have
\begin{equation*}
    \bar \alpha \log \mu \to \log \frac 1w, \qquad \text{as }\mu \to \infty.
\end{equation*}
Now fix $t > 0$ and let $\alpha = t/\log\mu$. As $\mu \to \infty$, the smaller of the two upper bounds in \eqref{eq:narrow-bound} and \eqref{eq:broad-bound} converges to
\begin{equation*}
    \min\left\{t, \log\frac{1}{w}\right\}.
\end{equation*}
Thus far, we have only compared two particular Gaussians. We now show that the minimum divergence has the same limit, and that for all sufficiently large $\mu$, the optimal Gaussian switches from broad to narrow exactly once. Both follow as a special case of a more general result for Gaussian mixtures.

\subsection{Separated Gaussian Mixtures}\label{sec:separated-mixtures}

When there are more than two components, a Gaussian can cover some of them without covering all of them. For example, suppose the means of three components form a triangle in $\R^2$. A Gaussian with an unrestricted covariance matrix can cover two of the components by being broad along the line joining their means, while covering all three requires it to be broad in two directions. So, for each subset of components, we compare its total weight with the number of directions in which a Gaussian must be broad to cover it.

Fix $K \geq 2$ and $d \geq 1$. For $\mu > 0$, we consider the Gaussian mixture
\begin{equation*}
    P_{\mathbf w,\mu} = \sum_{i=1}^K w_i \mathcal N(\mu a_i,\Sigma_i),
\end{equation*}
where $a_1,\ldots,a_K \in \R^d$ are distinct, $w_i > 0$, $\sum_{i=1}^K w_i = 1$ and $\Sigma_i$ is positive definite for every $i$. We fix the $a_i$, $w_i$ and $\Sigma_i$ throughout.

Let $\mathcal B$ be a fixed partition of $\{1,\ldots,d\}$. We approximate $P_{\mathbf w,\mu}$ by $Q_\psi = \mathcal N(m,C)$, where $\psi = (m,C)$ and $C$ is positive definite and block diagonal with respect to $\mathcal B$. Let $\Psi$ be the set of all such parameters. As before, write $F_\alpha(\psi) = D_\alpha(Q_\psi \| P_{\mathbf w,\mu})$ and let $\mathcal M_\alpha$ be the set of global minimizers of $F_\alpha$ over $\Psi$.

For each nonempty set $\mathcal C \subseteq \{1,\ldots,K\}$, let $w_{\mathcal C} = \sum_{i \in \mathcal C} w_i$ and
\begin{equation*}
    d_{\mathcal C} = \sum_{B \in \mathcal B} \dim \operatorname{aff}\{a_{i,B} : i \in \mathcal C\},
\end{equation*}
where $a_{i,B}$ denotes the restriction of $a_i$ to the coordinates in $B$. For an unrestricted covariance matrix, $d_{\mathcal C}$ is the dimension of the smallest affine subspace containing the means of the components in $\mathcal C$. For a diagonal covariance matrix, it is the number of coordinates in which these means vary.

Write $d_* = d_{\{1,\ldots,K\}}$. For $t > 0$, let
\begin{equation*}
    f(t) = \min_{\mathcal C}\left\{d_{\mathcal C}t + \log\frac{1}{w_{\mathcal C}}\right\},
\end{equation*}
where the minimum is over all nonempty sets of component indices. Notice that $f$ is the minimum of finitely many lines, each with slope $d_{\mathcal C}$ and intercept $\log(1/w_{\mathcal C})$.

For $\mu > 1$, let $r_\mu = \mu/(\log\mu)^2$. We say that $Q_\psi$ is \textit{broad in $k$ directions} if exactly $k$ of its principal standard deviations, given by the square roots of the eigenvalues of $C$ counted with multiplicity, exceed $r_\mu$. We denote this number by $k(\psi)$.

\begin{theorem}\label{thm:separated-mixtures}
    For every $\mu > 0$ and $\alpha \in (0,1]$, $\mathcal M_\alpha$ is nonempty. Furthermore, the following hold.
    \begin{enumerate}
        \item[(i)] As $\mu \to \infty$,
        \begin{equation*}
            \min_{\psi \in \Psi} F_{t/\log\mu}(\psi)
            = f(t) + O\left(\frac{\log\log\mu}{\log\mu}\right)
        \end{equation*}
        uniformly for $t$ in any compact interval $\mathcal I \subseteq (0,\infty)$. If, for every $t \in \mathcal I$, all lines attaining $f(t)$ have the same slope $k$, then for all sufficiently large $\mu$, every $\psi \in \mathcal M_\alpha$ satisfies $k(\psi) = k$ whenever $\alpha\log\mu \in \mathcal I$.

        \item[(ii)] For all sufficiently large $\mu$, no optimal Gaussian has a principal standard deviation equal to $r_\mu$ at any $\alpha \in (0,1]$, and $k(\psi_1) \geq k(\psi_2)$ whenever $0 < \alpha_1 < \alpha_2 \leq 1$ and $\psi_i \in \mathcal M_{\alpha_i}$ for $i=1,2$.

        \item[(iii)] There exist $0 < A < B$ such that for all sufficiently large $\mu$, every $\alpha \in (0,1]$ and every $\psi \in \mathcal M_\alpha$,
        \begin{align*}
            \alpha\log\mu \leq A &\implies k(\psi) = d_*, \\
            \alpha\log\mu \geq B &\implies k(\psi) = 0.
        \end{align*}
        In particular, for all sufficiently large $\mu$, there is no continuous selection of optimal parameters on $(0,1]$.

        \item[(iv)] Suppose that for some $t_0 > 0$, the lines attaining $f(t_0)$ have exactly two distinct slopes $k_1 > k_2$. There exists $\epsilon > 0$ such that for all sufficiently large $\mu$, the interval $|\alpha\log\mu - t_0| < \epsilon$ contains a unique order $\alpha_c \in (0,1)$ at which both counts occur. Throughout this interval,
        \begin{equation*}
            \{k(\psi) : \psi \in \mathcal M_\alpha\} =
            \begin{cases}
                \{k_1\}, & \alpha < \alpha_c, \\
                \{k_1,k_2\}, & \alpha = \alpha_c, \\
                \{k_2\}, & \alpha > \alpha_c.
            \end{cases}
        \end{equation*}
        There is no continuous selection of optimal parameters on any interval $\mathcal A \subseteq (0,1]$ containing $\alpha_c$ in its interior. Moreover, as $\mu \to \infty$,
        \begin{equation*}
            \alpha_c\log\mu = t_0 + O\left(\frac{\log\log\mu}{\log\mu}\right).
        \end{equation*}
    \end{enumerate}
\end{theorem}


For $d = 1$, we call a Gaussian with standard deviation $s$ broad if $s > r_\mu$ and narrow if $s < r_\mu$.

\begin{corollary}\label{thm:critical-order}
    Let $d = 1$ and $w_* = \max_i w_i$. For all sufficiently large $\mu$, there is a unique $\alpha_c \in (0,1)$ for which the following hold.
    \begin{enumerate}
        \item[(i)] Every optimal Gaussian is broad for $0 < \alpha < \alpha_c$ and narrow for $\alpha_c < \alpha \leq 1$.
        \item[(ii)] At $\alpha_c$, a broad and a narrow Gaussian are both optimal, and no optimal Gaussian has $s = r_\mu$.
        \item[(iii)] There is no continuous selection of optimal parameters on any interval containing $\alpha_c$ in its interior.
    \end{enumerate}
    Moreover, as $\mu \to \infty$,
    \begin{equation*}
        \alpha_c\log\mu = \log\frac{1}{w_*} + O\left(\frac{\log\log\mu}{\log\mu}\right).
    \end{equation*}
\end{corollary}

For $P_{w,\mu}$, we have $w_* = w$, so $\alpha_c\log\mu$ and $\bar\alpha\log\mu$ both converge to $\log(1/w)$.

\subsection{Discontinuity for Symmetric Bimodal Mixtures}\label{sec:main-result-symmetric}
Theorem~\ref{thm:large-separation} and Corollary~\ref{thm:critical-order} hold for sufficiently large $\mu$, but do not give an explicit threshold. For equal weights, $w = 1/2$, we show that $\mu \geq 3$ suffices for a discontinuity to occur.

Write $P_\mu = P_{1/2,\mu}$ throughout this subsection. By symmetry, two Gaussians with means $m$ and $-m$ and the same standard deviation have the same divergence from $P_\mu$. We show that the optimal Gaussian is unique and centred at zero for all sufficiently small $\alpha > 0$, whereas for $\mu \geq 3$, every optimal Gaussian has nonzero mean at $\alpha = 1$. These endpoint results alone allow for the possibility that the optimal mean moves continuously away from zero. 

We now combine Lemmas~\ref{lem:general-small-order-minimizer}, \ref{lem:no-merging} and~\ref{lem:endpoint-comparison} to show that the optimal parameters cannot be chosen continuously in $\alpha$.


\begin{theorem}\label{thm:main-symmetric}
    Let $w = 1/2$ and $\mu \geq 3$. Then, the following hold.
    \begin{enumerate}
        \item[(i)] There exists $\delta > 0$ such that $\mathcal M_\alpha = \{(0,s_\alpha)\}$ for every $\alpha \in (0,\delta]$.
        \item[(ii)] Every $(m,s) \in \mathcal M_1$ satisfies $m \neq 0$.
        \item[(iii)] There exists $\alpha_c \in (\delta,1)$ such that $\mathcal M_{\alpha_c}$ contains both a point $(0,s)$ and a point $(m',s')$ with $m' \neq 0$.
        \item[(iv)] There is no continuous selection of optimal parameters on $(0,1]$.
    \end{enumerate}
\end{theorem}


See Remark~\ref{rem:symmetric-threshold} in Appendix~\ref{app:main-theorem-symmetric-proof} for a discussion of smaller $\mu$.

\subsection{Continuity for Sufficiently Imbalanced Mixtures}

In Theorem~\ref{thm:large-separation}, we fixed $w \in [1/2, 1)$ and showed that for all sufficiently large $\mu$, the optimal parameters cannot be chosen continuously in $\alpha$. We now fix $\mu$ and let $w \to 1$. Notice that $P_{w,\mu}$ then converges to $\mathcal N(\mu, 1)$, which itself belongs to $ \mathcal Q$. Thus, for $w$ sufficiently close to one, we would expect the optimal Gaussian approximation to be close to $\mathcal N(\mu, 1)$ for every $\alpha \in (0, 1]$.

The following theorem shows that for $\mu = 3$ and $w$ sufficiently close to one, the optimal Gaussian approximation is unique for every $\alpha \in (0, 1]$ and its parameters vary continuously with $\alpha$. In particular, both conclusions hold at $w = 1 - 10^{-5}$, where $P_{w,3}$ is still bimodal. To establish uniqueness, we show that for each $\alpha \in (0,1]$, all global minimizers lie in a neighbourhood of $(3,1)$ in which $F_\alpha$ has at most one joint stationary point.

\begin{theorem}\label{thm:imbalanced-continuity}
    Let $\mu = 3$ and $1 - 10^{-5} \leq w < 1$. Then, the following hold.
    \begin{enumerate}
        \item[(i)] For every $\alpha \in (0, 1]$, there exists some $\psi_\alpha \in \Psi$ such that $\mathcal M_\alpha = \{\psi_\alpha\}$.
        \item[(ii)] The map $\alpha \mapsto \psi_\alpha$ is continuous on $(0, 1]$. In particular, it is the unique continuous selection of optimal parameters on $(0, 1]$.
        \item[(iii)] If $w = 1 - 10^{-5}$, then the density $p_{w,3}$ has exactly two local maxima.
    \end{enumerate}
\end{theorem}

In particular, when $\mu = 3$, both $P_{1/2,3}$ and $P_{1-10^{-5},3}$ are bimodal \citep{robertsonDescriptivePropertiesNormal1969, rayTopographyMultivariateNormal2005}. By Theorem~\ref{thm:main-symmetric}, there is no continuous selection of optimal parameters for $P_{1/2,3}$, whereas Theorem~\ref{thm:imbalanced-continuity} gives a unique continuous selection for $P_{1-10^{-5},3}$. Thus, bimodality alone does not force the optimal parameters to vary discontinuously with $\alpha$. This is consistent with the numerical results in Section~\ref{sec:solution-paths}, where our procedure detects no discontinuity for $w = 0.99$ and $\mu = 6$.

\section{Lower Bounds on the Amortization Gap}\label{sec:amortization}
Suppose that the optimal parameters cannot be chosen continuously on $(0,1]$. Then, every continuous predictor $f$ incurs a strictly positive amortization gap at some order. This alone does not rule out a sequence of continuous predictors whose worst-case gaps tend to zero.

%
%
%
%
%
For each sufficiently separated mixture in Theorem~\ref{thm:separated-mixtures}, we obtain a strictly positive lower bound on the worst-case gap that is independent of $f$. If $f$ is close enough to optimal at $\alpha = A/\log\mu$ and $\alpha = 1$, with $A$ as in part (iii), then the largest principal standard deviation of the predicted Gaussian must equal $r_\mu$ at some intermediate order. By part (ii), no optimal Gaussian attains this value. For $P_{1/2,\mu}$ with $\mu \geq 3$, we use the same argument with $|m|$ in place of the largest principal standard deviation (Appendix~\ref{app:amortization-proofs}).

\begin{theorem}\label{cor:amortization-gap}
    The following hold.
    \begin{enumerate}
        \item[(i)] For $P_{1/2,\mu}$ with $\mu \geq 3$, there exists $\eta > 0$, depending only on $\mu$, such that every continuous function $f : (0, 1] \to \Psi$ satisfies
        \begin{equation*}
            \sup_{\alpha \in (0, 1]} \mathfrak G_{\mathrm{amort}}^\alpha(f) \geq \eta.
        \end{equation*}
        \item[(ii)] In the setting of Theorem~\ref{thm:separated-mixtures}, for all sufficiently large $\mu$, the same bound holds for some $\eta > 0$ depending only on $P_{\mathbf w,\mu}$ and the partition $\mathcal B$.
    \end{enumerate}
\end{theorem}

For a feedforward neural network with continuous activation functions, the bound in Theorem~\ref{cor:amortization-gap} is independent of its width, depth and parameters. The average gap can still be small (Section~\ref{sec:numerical-amortization}). For example, if the gap is bounded by $C$ and exceeds $\varepsilon$ only on a measurable set $\mathcal I$, then its average under $\rho$ is at most $\varepsilon + C\Pr_{\alpha \sim \rho}(\alpha \in \mathcal I)$.

In contrast, under the conditions of Theorem~\ref{thm:imbalanced-continuity}, we can make the worst-case amortization gap arbitrarily small using a feedforward neural network with a single hidden layer (Appendix~\ref{app:neural-approximation}).

\section{Numerical Experiments}\label{sec:numerical-experiments}
In Sections~\ref{sec:solution-paths} and~\ref{sec:discontinuity-regimes}, we evaluate $H_\alpha$ by Gauss-Legendre quadrature and use several initializations to search for local minima at each order. We refine the grid in $\alpha$ adaptively and estimate $\alpha_c$ by finding where two competing minima have the same objective value (Appendix~\ref{app:numerical-methods}).

\subsection{Optimal Variational Solution Paths}\label{sec:solution-paths}

\begin{figure}[hbtp]
    \centering
    \includegraphics[width=0.70\linewidth]{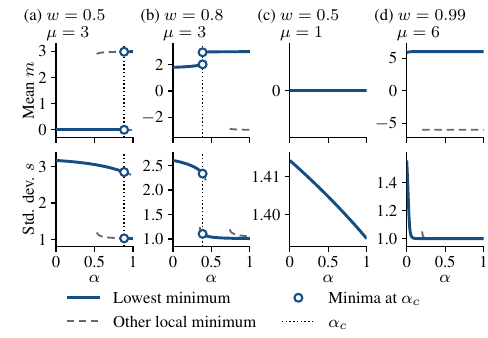}
    \caption{Fitted means (top) and standard deviations (bottom) at the lowest identified minima (solid blue) and other local minima (dashed grey). For $w = 1/2$, we plot $|m|$ by symmetry. The vertical dotted lines indicate the estimated critical orders and the open circles show the competing minima at these orders. The vertical scales differ across panels.}
    \label{fig:solution-paths}
\end{figure}

We first consider the 66 targets with
\begin{equation*}
    w \in \{0.50,0.55,\ldots,0.95,0.99\}, \quad \mu \in \{1,2,\ldots,6\}.
\end{equation*}
Figure~\ref{fig:solution-paths} shows how the fitted mean and standard deviation vary with $\alpha$ for four of these targets. We give additional examples in Appendix~\ref{app:additional-solution-paths}.

For $w = 1/2$ and $\mu = 3$, the centred Gaussian gives the smallest divergence below the estimated critical order $\alpha_c \approx 0.8851$ and the two noncentred Gaussians give the smallest divergence above it. Notice that the noncentred local minima appear before $\alpha_c$ and the centred Gaussian remains a local minimum beyond $\alpha_c$. For both noncentred minima, $|m|$ remains bounded away from zero as $\alpha$ approaches $\alpha_c$, consistent with Lemma~\ref{lem:no-merging}.

Keeping $\mu = 3$ and increasing $w$ to $0.8$, we again detect jumps in both $m$ and $s$, now at $\alpha_c \approx 0.3858$. In this case, the broader Gaussian no longer has mean zero.

We detect no discontinuity for $w = 1/2$ and $\mu = 1$ or for $w = 0.99$ and $\mu = 6$. In the latter case, a Gaussian concentrated near the component with smaller weight is a local minimum for some orders, but never gives the smallest divergence we found.

\subsection{Numerical Regimes of Discontinuity}\label{sec:discontinuity-regimes}

\begin{figure}[htbp]
    \centering
    \includegraphics[width=0.70\linewidth]{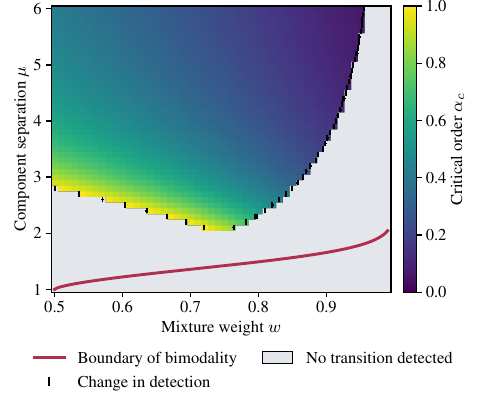}
    \caption{Estimated critical orders $\alpha_c$ from the original grid search. Grey cells indicate that we detected no discontinuity. Targets above the red curve are bimodal \citep{robertsonDescriptivePropertiesNormal1969, rayTopographyMultivariateNormal2005}. The black marks bracket the boundaries of the region in which we detected a discontinuity (Appendix~\ref{app:jump-magnitudes}).}
    \label{fig:discontinuity-regimes}
\end{figure}

We now vary $w$ from $0.50$ to $0.99$ in increments of $0.01$ and $\mu$ from $1$ to $6$ in increments of $0.1$. In our original search, we detected a single discontinuity for 1,519 of the 2,550 targets and none for the remaining 1,031 (Figure~\ref{fig:discontinuity-regimes}). All 1,519 targets were bimodal. However, we detected no discontinuity for 788 other bimodal targets.

The smallest value of $\mu$ on our grid for which we detected a jump was $2.1$. For $\mu \in \{2.1,2.2,\ldots,2.8\}$, we found jumps only at intermediate weights. Among the targets with a detected jump, the estimated critical order decreased with increasing $w$ at fixed $\mu$ and with increasing $\mu$ at fixed $w$.


Failing to detect a discontinuity on a finite grid does not establish continuity. For example, by following the competing stationary points as $w$ varied, we detected five more discontinuities on the original grid (Appendix~\ref{app:jump-magnitudes}).

\subsection{Critical Orders for Large Separation}\label{sec:large-separation-experiments}

We next compare $\alpha_c\log\mu$ with its limit $\log(1/w)$ in Corollary~\ref{thm:critical-order}. For each of the 11 weights in Section~\ref{sec:solution-paths}, we vary $\log_{10}\mu$ from $1$ to $8$ in increments of $0.1$.

Using a closed-form approximation, we check numerically for a unique change from a broad to a narrow Gaussian (Appendix~\ref{app:large-separation-numerics}). The check fails for only five of the 781 targets, all with $w = 0.99$ and $\mu < 27$. For $w = 1/2$, it succeeds from $\mu = 5.1$ on a finer grid, whereas the sufficient conditions in Appendix~\ref{app:critical-order-proof} require $\mu \geq 681$ (Table~\ref{tab:large-separation-orders}).

\begin{figure}[htbp]
    \centering
    \includegraphics[width=0.70\linewidth]{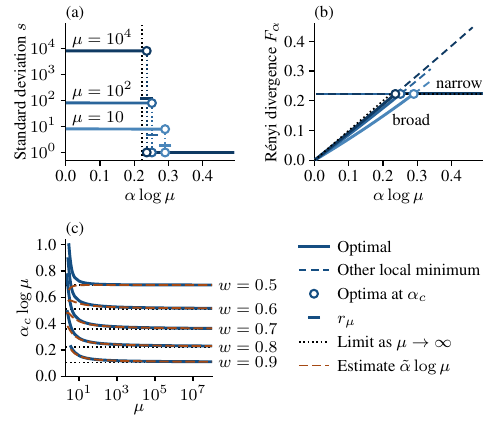}
    \caption{For $w = 0.8$ and $\mu = 10$, $10^2$ and $10^4$ (light to dark), we plot (a) the optimal standard deviation and (b) the divergence at the broad and narrow local minima. Horizontal marks in (a) indicate $r_\mu$. The dotted line in (b) gives $f(t) = \min\{t,\log(1/w)\}$. (c) Rescaled critical orders, their estimates from \eqref{eq:alpha-tilde} (dashed orange) and their limits (dotted black).}
    \label{fig:critical-order}
\end{figure}

Notice in Figure~\ref{fig:critical-order} that the convergence is slow. For $w = 0.8$, we obtain $\alpha_c \log\mu \approx 0.290$, $0.251$, $0.236$ and $0.229$ for $\mu = 10$, $10^2$, $10^4$ and $10^8$, respectively, while $\log(1/0.8) \approx 0.223$.

Replacing the upper bound $(1/2)\log V$ in \eqref{eq:alpha-bar} with $H_0(\psi_0)$ gives a more accurate estimate for finite $\mu$,
\begin{equation}\label{eq:alpha-tilde}
    \tilde\alpha = \frac{\log(1/w)}{\log(1/w) + H_0(\psi_0)}.
\end{equation}
For every $w \leq 0.95$ on our grid, $\tilde\alpha$ is within $5\%$ of $\alpha_c$ for $\mu \geq 10$ and within $1\%$ for $\mu \geq 100$.

\subsection{Discontinuities for Separated Gaussian Mixtures}\label{sec:several-components}

\begin{figure}[t]
    \centering
    \includegraphics[width=0.70\linewidth]{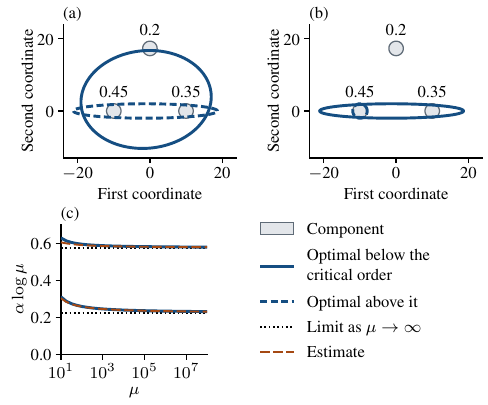}
    \caption{Competing Gaussians at (a) the first and (b) the second critical order for $\mu = 10$, with contours at two standard deviations. (c) Rescaled critical orders (solid blue), estimates from \eqref{eq:component-set-bound} (dashed orange) and limits from Theorem~\ref{thm:separated-mixtures} (dotted black).}
    \label{fig:components-in-plane}
\end{figure}

We now take $\Sigma_i = I_d$ and allow the approximating Gaussian to have an unrestricted covariance matrix. Returning to the example in Section~\ref{sec:separated-mixtures}, we take the means to be the vertices of an equilateral triangle of side length $2\mu$ and the weights to be $0.45$, $0.35$ and $0.2$. The largest total weight of any pair is $0.8$, so
\begin{equation*}
    f(t) = \min\{2t,t+\log(1/0.8),\log(1/0.45)\}.
\end{equation*}
By Theorem~\ref{thm:separated-mixtures}, for all sufficiently large $\mu$, the number of broad directions decreases from two to one and then to zero. The corresponding values of $\alpha_c\log\mu$ converge to $\log(1/0.8) \approx 0.223$ and $\log(0.8/0.45) \approx 0.575$, respectively.

We detect both changes for all 29 values of $\mu$ from $10$ to $10^8$ in Figure~\ref{fig:components-in-plane}. Notice that between the two jumps the fitted Gaussian is broad along the line joining the means of the first two components.

We next consider 270 random mixtures of three to five Gaussians with $d \leq 3$ and minimum distance $2\mu$ between means. At each of the 1,958 jumps we detected, the number of broad directions either decreased or stayed the same. The successive decreases agreed with the changes in the slope of $f$ for 211 mixtures at $\mu = 10$, 245 at $\mu = 10^2$, 264 at $\mu = 10^4$ and 267 at $\mu = 10^6$ (Table~\ref{tab:several-components}).

For $d = 1$ and $\mu = 10^6$, we detected a single change from broad to narrow for each of the 90 mixtures. In two cases, we also detected a jump between broad Gaussians. Corollary~\ref{thm:critical-order} does not rule out such jumps. For fixed weights and $a_i$, we conjecture that they disappear for all sufficiently large $\mu$.

For finite $\mu$ and each nonempty set $\mathcal C$ of component indices, let $P_{\mathcal C} = \sum_{i \in \mathcal C} (w_i/w_{\mathcal C})\mathcal N(\mu a_i,I_d)$. Let $Q_{\mathcal C}$ be the Gaussian with the same mean and covariance matrix as $P_{\mathcal C}$. As in \eqref{eq:narrow-bound} and \eqref{eq:broad-bound}, for every $\alpha \in (0,1)$,
\begin{equation}\label{eq:component-set-bound}
    D_\alpha(Q_{\mathcal C} \| P_{\mathbf w,\mu}) \leq \log\frac{1}{w_{\mathcal C}} + \frac{\alpha}{1-\alpha} D_{\mathrm{KL}}(P_{\mathcal C} \| Q_{\mathcal C}).
\end{equation}
We use the set $\mathcal C$ minimizing this bound to predict which components the optimal Gaussian covers. We estimate the critical orders by the values of $\alpha$ at which this set changes (Appendix~\ref{app:several-components}).

We correctly predicted every change in the set of covered components for all 270 mixtures at both $\mu = 10^4$ and $\mu = 10^6$. Across all four separations, we matched estimates to 1,956 of the 1,958 detected critical orders, each with relative error below $10\%$.

\subsection{Average and Worst-Case Amortization Gaps}\label{sec:numerical-amortization}

We now compare the average and worst-case amortization gaps for the two examples with $\mu = 3$ in Figure~\ref{fig:solution-paths}. Notice that at this separation, Theorem~\ref{cor:amortization-gap} gives a lower bound for $w = 1/2$, but makes no claim for $w = 0.8$. We follow the lowest identified minima except on an interval of width $\delta$ centred at $\alpha_c$, where we interpolate linearly in $(m,\log s)$.

Suppose $\alpha$ is uniformly distributed on $(0,1]$. For $w = 1/2$, decreasing $\delta$ from $0.1$ to $0.001$ reduces the estimated average gap from $0.0164$ to $0.000164$, while the maximum observed gap remains approximately $0.32$. Thus, the average gap can be small even when the gap near $\alpha_c$ is substantial (Appendix~\ref{app:amortization-results}).

\section{Discussion}\label{sec:discussion}

We have shown that even when the target distribution is fixed and the variational family consists of all Gaussian distributions, the optimal variational parameters do not necessarily vary continuously with the divergence order. For sufficiently separated Gaussian mixtures, we characterized how the number of directions in which an optimal Gaussian is broad changes with $\alpha$ and obtained asymptotic expressions for the orders at which these changes occur. At finite separation, our two-component results show that bimodality alone is insufficient to determine whether a discontinuity occurs.

Our results also provide a geometric interpretation of the transition between mass-covering and mode-seeking behaviour. Covering additional mixture components increases the total weight captured by the approximation, but may require it to be broad in additional directions. The relative cost of these directions increases with the divergence order. Consequently, the optimal Gaussian can transition through a sequence of intermediate configurations, covering progressively fewer components before concentrating near a single mode.

The triangle example illustrates how the geometry of the component means and the restrictions on the variational covariance matrix interact. With an unrestricted covariance matrix, the slope of $f$ changes twice for any choice of positive weights. Indeed, for $w_1 \geq w_2 \geq w_3 > 0$, we have $w_1+w_2 \geq (1+w_1)/2 > \sqrt{w_1}$ (Appendix~\ref{app:several-components}). Thus, for all sufficiently large $\mu$, the optimal Gaussian becomes narrow in one direction at a time.

For a mean-field Gaussian, even the orientation of the triangle matters. In Figure~\ref{fig:components-in-plane}, the means of the two components with the largest weights differ only in the first coordinate, so restricting the covariance matrix to be diagonal gives the same $f$. Now keep the weights fixed and rotate the triangle so that each pair of means differs in both coordinates. Then $d_{\mathcal C} = 2$ for every set with at least two components, so $f(t) = \min\{2t,\log(1/0.45)\}$. By Theorem~\ref{thm:separated-mixtures}, for all sufficiently large $\mu$, the optimal mean-field Gaussian becomes narrow in both directions at once.

When fitting a Gaussian over a range of orders, we could initialize each optimization at the solution obtained for the preceding order \citep[see][for path-following methods]{guddatParametricOptimizationSingularities1990}. In our experiments, optimizing in increasing and decreasing order of $\alpha$ sometimes gave different approximations at the same $\alpha$. This occurred because we continued to follow a local minimum after it ceased to be globally optimal.

This suggests that when amortizing over $\alpha$, we could learn a separate predictor for each branch of local minima and select the approximation with the smallest \smash{R\'enyi} divergence \citep[see also][]{tangDiscontinuitySensitiveOptimalControl2019}. The selected parameters need not vary continuously with $\alpha$, in which case Theorem~\ref{cor:amortization-gap} does not apply. The bound in \eqref{eq:component-set-bound} suggests which local minima to include.

For two of the univariate mixtures in Section~\ref{sec:several-components}, we detected a jump between broad Gaussians even at $\mu = 10^6$. It remains to determine whether such jumps can occur for arbitrarily large $\mu$ with the weights and $a_i$ fixed.

Finally, although Theorem~\ref{thm:imbalanced-continuity} shows that bimodality is insufficient for a discontinuity to occur, we do not know whether it is necessary in the two-component setting.

\section*{Acknowledgements}

Noah Ripstein acknowledges financial support from the Natural Sciences and Engineering Research Council of Canada and from CANSSI Ontario.

\section*{AI Disclosure Statement}
Throughout this paper, generative AI was used primarily to aid in developing and verifying mathematical proofs and claims, and in designing, implementing and running experiments. It was also used to suggest research ideas and conjectures through facilitated discussion, to identify and summarize relevant literature, to produce figures, to interpret results, and to assist in drafting the manuscript. All decisions regarding ideas to pursue and results to present were ultimately made by the authors themselves. The authors wrote the final proofs and checked them line by line, reviewed the experimental code and results, and read the cited sources. The authors take full responsibility for the content in this paper.

\bibliographystyle{apalike}
\bibliography{main}

\clearpage
\appendix
\thispagestyle{empty}

\section{Proofs in Section~\ref{sec:symmetric}}\label{app:symmetric-proofs}
Write $P_\mu = P_{1/2,\mu}$ and $p_\mu = p_{1/2,\mu}$.

\subsection{Proof of Lemma~\ref{lem:kl-endpoints}}\label{app:kl-endpoints-proof}
We will use the continuity of the second derivatives in the following lemma to show that the strict convexity of $H_0$ near its minimizer persists for small positive $\alpha$.

\begin{lemma}\label{lem:kl-endpoints}
    The following hold:
    \begin{enumerate}
        \item[(i)] The map $(\alpha, \psi) \mapsto H_\alpha(\psi)$ is continuous on $[0, 1] \times \Psi$. In particular, for every $\psi \in \Psi$, $H_\alpha(\psi) \to D_{\mathrm{KL}}(P_{w,\mu} \| Q_\psi)$ as $\alpha \to 0^+$ and $H_\alpha(\psi) \to D_{\mathrm{KL}}(Q_\psi \| P_{w,\mu})$ as $\alpha \to 1^-$.
        \item[(ii)] For every $\alpha \in [0, 1]$, $H_\alpha$ is twice continuously differentiable on $\Psi$, and its first and second partial derivatives in $\psi$ are continuous as functions of $(\alpha, \psi)$ on $[0, 1] \times \Psi$.
    \end{enumerate}
\end{lemma}

\begin{proof}
    Let $\varphi$ denote the standard Gaussian density and write $p = p_{w,\mu}$ for the density of $P_{w,\mu}$, so that
    \begin{equation*}
        p(x) = w\varphi(x-\mu) + (1-w)\varphi(x+\mu).
    \end{equation*}
    For $(\alpha,\psi)\in[0,1]\times\Psi$, let
    \begin{equation*}
        I(\alpha,\psi)=\int q_\psi(x)^\alpha\, p(x)^{1-\alpha}\,dx,
        \qquad h(\alpha,\psi)=\log I(\alpha,\psi),
    \end{equation*}
    so  $F_\alpha(\psi)=h(\alpha,\psi)/(\alpha-1)$ for $\alpha\in(0,1)$.

    Since the integrand is positive, $I>0$, so continuity of $I$ implies continuity of $h=\log I$. On $(0,1)\times\Psi$, we have $H_\alpha(\psi)=h(\alpha,\psi)/(\alpha(\alpha-1))$ with $\alpha(\alpha-1)\neq0$. It therefore suffices to show that $I$ is continuous on $(0,1)\times\Psi$.

    For fixed $x \in \R$, note that since $s  >0$, $q_\psi(x)$ is continuous in $\psi$ over $\Psi$. Then, since $q_\psi > 0$ and $p > 0$, and from rewriting
    \begin{equation}\label{eq:lem1-integrand-rewritten}
        q_\psi(x)^\alpha p(x)^{1-\alpha} = \exp\left(\alpha \log q_\psi(x) + (1-\alpha) \log p(x)\right),
    \end{equation}
    the mapping $(\alpha, \psi) \mapsto q_\psi(x)^{\alpha}p(x)^{1-\alpha}$ is continuous over $(0, 1)\times \Psi$ for all fixed $x \in \R$.

    Fix $(\alpha_0,\psi_0)\in(0,1)\times\Psi$ with $\psi_0=(m_0,s_0)$, and let $(\alpha_n,\psi_n)_{n\ge1}$ be any sequence in $(0,1)\times\Psi$ converging to $(\alpha_0,\psi_0)$, with $\psi_n=(m_n,s_n)$. The rectangle $K=[m_0-1,m_0+1]\times[s_0/2,\,2s_0]$ is a compact subset of $\Psi$ containing $\psi_0$ in its interior, so $\psi_n\in K$ for all large $n$.  For any $\psi=(m,s)\in K$ we have $s_0/2\leq s\leq 2s_0$ and $|m|\leq|m_0|+1$, so using $(x-m)^2\geq x^2/2-m^2$,
    \begin{align*}
        q_\psi(x) = \frac{1}{\sqrt{2\pi s^2}} \exp\left(-\frac{(x-m)^2}{2s^2}\right) \leq \frac{1}{\sqrt{2\pi s^2}} \exp\left(-\frac{x^2/2 - m^2}{2s^2}\right)\leq C\exp(-c x^2) ,
    \end{align*}
    where $C=\frac{2}{s_0\sqrt{2\pi}}\exp(2(|m_0|+1)^2/s_0^2)$ and $c=1/(16s_0^2)$. By the weighted AM-GM inequality,
    \begin{equation*}
        q_\psi(x)^\alpha p(x)^{1-\alpha} \leq \alpha q_\psi(x) + (1-\alpha) p(x) \leq C\exp(-cx^2) + p(x),
    \end{equation*}
    for all $(\alpha, \psi) \in (0, 1) \times K$ and $x\in\R$, and the right-hand side is integrable, since
    \begin{equation*}
        \int \left(C\exp(-cx^2) + p(x)\right)\,dx = C\sqrt{\pi/c} + 1 < \infty.
    \end{equation*}
    Choose $N$ such that $\psi_n \in K$ for all $n \geq N$. Then, for all $n\geq N$ and $x\in\R$,
    \begin{equation*}
        q_{\psi_n}(x)^{\alpha_n} p(x)^{1-\alpha_n} \leq C\exp(-cx^2) + p(x),
    \end{equation*}
    and by the pointwise continuity of $q_\psi(x) ^\alpha p(x)^{1-\alpha}$, for all $x \in \R$,
    \begin{equation*}
        \lim_{n\to\infty}q_{\psi_n}(x)^{\alpha_n} p(x)^{1-\alpha_n} = q_{\psi_0}(x)^{\alpha_0} p(x)^{1-\alpha_0}.
    \end{equation*}
    By the dominated convergence theorem, this implies
    \begin{equation*}
        \lim_{n\to\infty} \int q_{\psi_n}(x)^{\alpha_n} p(x)^{1-\alpha_n}\,dx = \int \lim_{n\to\infty}q_{\psi_n}(x)^{\alpha_n} p(x)^{1-\alpha_n}\,dx = \int q_{\psi_0}(x)^{\alpha_0} p(x)^{1-\alpha_0}\,dx.
    \end{equation*}
    Since the sequence was arbitrary, $I$ is continuous at $(\alpha_0,\psi_0)$, and since $(\alpha_0,\psi_0)\in(0,1)\times\Psi$ was arbitrary, $I$ is continuous on $(0,1)\times\Psi$. Hence $H_\alpha(\psi)$ is continuous on $(0,1)\times\Psi$.

    The argument above applies verbatim with $[0,1]$ in place of $(0,1)$, since the pointwise continuity, weighted AM-GM inequality, and bound on $K$ all hold for $\alpha\in[0,1]$. This implies $I$ and $h$ are continuous on $[0,1]\times\Psi$, with $h(0,\psi)=h(1,\psi)=0$. 

    Fix $\psi_0\in\Psi$ and let $K$, $C$, $c$ be as defined earlier. For $\psi=(m,s)\in K$, $|\log q_\psi(x)|\leq\frac12|\log(2\pi s^2)|+(x-m)^2/(2s^2)$. Notice that since $w \geq 1/2$ and $\varphi(x) \leq 1/\sqrt{2\pi}$ for every $x \in \R$, we have
    \begin{equation}\label{eq:general-density-bounds}
        \frac{1}{2}\varphi(x-\mu) \leq w\varphi(x-\mu) \leq p(x) \leq \frac{w}{\sqrt{2\pi}} + \frac{1-w}{\sqrt{2\pi}} = \frac{1}{\sqrt{2\pi}}.
    \end{equation}
    Thus, there is some $C_1>0$ with $|\log q_\psi(x)|+|\log p(x)|\leq C_1(1+x^2)$ for all $\psi\in K$ and $x\in\R$. This implies
    \begin{equation*}
        \left|q_\psi(x)^\alpha p(x)^{1-\alpha}\log\frac{q_\psi(x)}{p(x)}\right| \leq C_1\left(C\exp(-cx^2)+p(x)\right)(1+x^2)
    \end{equation*}
    for all $(\alpha,\psi)\in[0,1]\times K$ and $x\in\R$. The right-hand side is integrable because $p$ and $\exp(-cx^2)$ both have finite second moments. The dominated convergence theorem therefore permits the interchange of differentiation and integration, so for $\alpha\in[0,1]$ (one-sided at the endpoints),
    \begin{equation*}
        \partial _\alpha I = \int \partial_\alpha \left(q_\psi(x)^\alpha p(x)^{1-\alpha}\right)\,dx = \int q_\psi(x)^{\alpha} p(x)^{1-\alpha } \log \frac{q_\psi(x)}{p(x)}\,dx, 
    \end{equation*}
    and 
    \begin{equation*}
        \partial _\alpha h = \frac{1}{I(\alpha, \psi)}\int q_\psi(x)^{\alpha} p(x)^{1-\alpha } \log \frac{q_\psi(x)}{p(x)}\,dx.
    \end{equation*}
    Via a similar argument as over $(0, 1) \times \Psi$, $\partial_\alpha I$ is continuous on $[0,1]\times\Psi$, and thus so is $\partial _\alpha h$.

    At $\alpha = 0$ and $\alpha = 1$, $I(0,\psi)=\int p(x)\,dx=1$ and $I(1,\psi)=\int q_\psi(x)\,dx=1$, so
    \begin{align*}
        \partial_\alpha h(0,\psi) &= \int p(x)\log\frac{q_\psi(x)}{p(x)}\,dx = -D_{\mathrm{KL}}(P_{w,\mu}\|Q_\psi),\\
        \partial_\alpha h(1,\psi) &= \int q_\psi(x)\log\frac{q_\psi(x)}{p(x)}\,dx = D_{\mathrm{KL}}(Q_\psi\|P_{w,\mu}),
    \end{align*}
    both of which are finite by the bound above.

    For $\alpha \in (0, 1)$, the fundamental theorem of calculus, and $h(0, \psi) = h(1, \psi) = 0$ give 
    \begin{equation*}
        H_\alpha(\psi) = -\frac{1}{1-\alpha} \int_0^1 \partial _\alpha h(u\alpha, \psi)\,du  = \frac{1}{\alpha} \int_0^1 \partial _\alpha h(\alpha + u(1-\alpha), \psi)\,du
    \end{equation*}
    Both integrals over $u$ are continuous in $(\alpha,\psi)$ on $[0,1]\times\Psi$: $\partial_\alpha h$ is continuous, hence bounded on $[0,1]\times K$ for every compact $K\subset\Psi$, so the dominated convergence theorem applies with a constant dominating function. Therefore the first expression is continuous on $[0,1)\times\Psi$, and at $\alpha=0$ it equals $-\partial_\alpha h(0,\psi)=D_{\mathrm{KL}}(P_{w,\mu}\|Q_\psi)=H_0(\psi)$. Likewise, the second expression is continuous on $(0,1]\times\Psi$, and at $\alpha=1$ it equals $\partial_\alpha h(1,\psi)=D_{\mathrm{KL}}(Q_\psi\|P_{w,\mu})=H_1(\psi)$. Thus $(\alpha,\psi)\mapsto H_\alpha(\psi)$ agrees with a continuous function on each of $[0,1)\times\Psi$ and $(0,1]\times\Psi$. These two sets are open in $[0,1]\times\Psi$ and cover it, so $(\alpha,\psi)\mapsto H_\alpha(\psi)$ is continuous on $[0,1]\times\Psi$, which proves (i).

    To show (ii), fix $\psi_0\in\Psi$ and let $K$, $C$, $c$ be as defined earlier, and fix $\alpha\in[0,1]$ and $x\in\R$. From \eqref{eq:lem1-integrand-rewritten}, we have 
    \begin{align*}
        \partial_m(q_\psi(x)^\alpha p(x)^{1-\alpha}) &= \alpha \frac{x-m}{s^2} q_\psi(x)^\alpha p(x)^{1-\alpha},\\
        \partial_s(q_\psi(x)^\alpha p(x)^{1-\alpha}) &= \alpha\left(\frac{(x-m)^2}{s^3} - \frac 1s \right) q_\psi(x)^\alpha p(x)^{1-\alpha},\\
        \partial_{mm}(q_\psi(x)^\alpha p(x)^{1-\alpha}) &= \left(\frac{\alpha^2(x-m)^2}{s^4} - \frac{\alpha}{s^2}\right) q_\psi(x)^\alpha p(x)^{1-\alpha},\\
        \partial_{ms}(q_\psi(x)^\alpha p(x)^{1-\alpha}) &= \left(\frac{\alpha^2(x-m)^3}{s^5} - \frac{(\alpha^2 + 2\alpha)(x-m)}{s^3}\right) q_\psi(x)^\alpha p(x)^{1-\alpha},\\
        \partial_{ss}(q_\psi(x)^\alpha p(x)^{1-\alpha}) &= \left(\frac{\alpha^2(x-m)^4}{s^6} - \frac{(2\alpha^2 + 3\alpha)(x-m)^2}{s^4} + \frac{\alpha^2+\alpha}{s^2}\right) q_\psi(x)^\alpha p(x)^{1-\alpha}. 
    \end{align*}
    For $\psi=(m,s)\in K$ and $\alpha\in[0,1]$, we have $|x-m|\leq|x|+|m_0|+1$ and $s_0/2\leq s\leq 2s_0$, so every polynomial factor above is bounded in absolute value by $C_2(1+x^4)$ for some constant $C_2>0$ depending only on $K$. Combined with $q_\psi(x)^\alpha p(x)^{1-\alpha}\leq C\exp(-cx^2)+p(x)$, each of the five derivatives above is bounded in absolute value by
    \begin{equation*}
        C_2(1+x^4)\left(C\exp(-cx^2)+p(x)\right)
    \end{equation*}
    for all $(\alpha,\psi)\in[0,1]\times K$ and $x\in\R$, and this is integrable because $\exp(-cx^2)$ and $p$ have finite fourth moments. By the DCT, we can exchange integral and derivative, so $I(\alpha,\cdot)$ is twice differentiable on $\Psi$, and its first and second partial derivatives are the integrals of the expressions above.

    For each fixed $x\in\R$, the five expressions above are continuous in $(\alpha,\psi)$ on $[0,1]\times\Psi$. On $[0,1]\times K$, they are all bounded in absolute value by the same integrable function. By the DCT, the first and second partial derivatives of $I$ in $\psi$ are continuous on $[0,1]\times\Psi$, as in the proof of (i).

    We now show that the same holds for $\partial_\alpha I$. Recall that its integrand is $$q_\psi(x)^\alpha p(x)^{1-\alpha}\log(q_\psi(x)/p(x)).$$ Since $p$ does not depend on $\psi$, the partial derivatives of the log ratio in $m$ and $s$ are
    \begin{equation*}
        \partial_m\log q_\psi(x)=\frac{x-m}{s^2},
        \qquad
        \partial_s\log q_\psi(x)=-\frac{1}{s}+\frac{(x-m)^2}{s^3}.
    \end{equation*}
    These are polynomials in $x$ of degree at most two, and the same holds after differentiating either expression once more in $m$ or $s$. Their coefficients are bounded on $K$, since $m$ is bounded and $s$ is bounded away from zero. Applying the product rule and using the five expressions above, each first and second partial derivative of the integrand in $\psi$ is a sum of terms of the form
    \begin{equation*}
        q_\psi(x)^\alpha p(x)^{1-\alpha}P(x)
        \qquad\text{or}\qquad
        q_\psi(x)^\alpha p(x)^{1-\alpha}P(x)\log\frac{q_\psi(x)}{p(x)},
    \end{equation*}
    where $P$ is a polynomial in $x$ of degree at most four with coefficients bounded on $[0,1]\times K$. Since $|\log(q_\psi(x)/p(x))|\leq C_1(1+x^2)$, each derivative is bounded in absolute value by
    \begin{equation*}
        C_3(1+x^6)\left(C\exp(-cx^2)+p(x)\right)
    \end{equation*}
    for some $C_3>0$ and all $(\alpha,\psi)\in[0,1]\times K$ and $x\in\R$. The right-hand side is integrable because $\exp(-cx^2)$ and $p$ both have finite sixth moments. We can therefore differentiate under the integral in $\psi$ up to twice. The resulting integrands are continuous in $(\alpha,\psi)$ for each fixed $x$, so the same bound and the DCT show that the first and second partial derivatives of $\partial_\alpha I$ in $\psi$ are continuous on $[0,1]\times\Psi$. Since $I>0$ and $\partial_\alpha h=(\partial_\alpha I)/I$, the quotient rule gives the same result for $\partial_\alpha h$.
    
    For $\alpha\in(0,1)$, we have $H_\alpha(\psi)=\log I(\alpha,\psi)/(\alpha(\alpha-1))$. Differentiating in $m$ gives
    \begin{equation*}
        \partial_m H_\alpha=\frac{1}{\alpha(\alpha-1)}\frac{\partial_m I}{I},
        \qquad
        \partial_{mm}H_\alpha=\frac{1}{\alpha(\alpha-1)}\left(\frac{\partial_{mm}I}{I}-\frac{(\partial_m I)^2}{I^2}\right).
    \end{equation*}
    Both expressions are continuous on $(0,1)\times\Psi$, and the same argument applies to $\partial_s H_\alpha$, $\partial_{ms}H_\alpha$, and $\partial_{ss}H_\alpha$.
    
    It remains to check continuity at $\alpha=0$ and $\alpha=1$. From (i), we have two integral expressions for $H_\alpha$. The first and second partial derivatives of $\partial_\alpha h$ in $\psi$ are continuous, hence bounded on $[0,1]\times K$. We can therefore differentiate under the integral over $u$ in both expressions, using a constant as the dominating function. For example, differentiating in $m$ gives
    \begin{align*}
        \partial_m H_\alpha(\psi)
        &= -\frac{1}{1-\alpha}\int_0^1\partial_m\partial_\alpha h(u\alpha,\psi)\,du\\
        &= \frac{1}{\alpha}\int_0^1\partial_m\partial_\alpha h(\alpha+u(1-\alpha),\psi)\,du
    \end{align*}
    for $\alpha\in(0,1)$. By the DCT, the first expression extends continuously to $\alpha=0$, where it equals $-\partial_m\partial_\alpha h(0,\psi)=\partial_m H_0(\psi)$. Likewise, the second extends continuously to $\alpha=1$, where it equals $\partial_m\partial_\alpha h(1,\psi)=\partial_m H_1(\psi)$. Here we used $H_0(\psi)=-\partial_\alpha h(0,\psi)$ and $H_1(\psi)=\partial_\alpha h(1,\psi)$, as shown in (i). Thus $\partial_m H_\alpha(\psi)$ is continuous on $[0,1]\times\Psi$. The same argument applies to each of the other first and second partial derivatives in $\psi$. In particular, fixing any $\alpha\in[0,1]$ gives $H_\alpha\in C^2(\Psi)$, which proves (ii).
\end{proof}

\subsection{Proof of Lemma~\ref{lem:unif-lb-compact}}\label{app:unif-lb-compact-proof}
Since $\Psi$ is noncompact, we next show that, for each fixed $C$, the sublevel sets of $H_\alpha$ are contained in a common compact set as $\alpha$ varies over $[0,1]$.

\begin{lemma}\label{lem:unif-lb-compact}
    Let $p_{w,\mu}$ and $q_\psi$ denote the densities of $P_{w,\mu}$ and $Q_\psi$, respectively. Define the Hellinger affinity $A(\psi)$ and the function $G(\psi)$ by
    \begin{equation*}
        A(\psi) = \int \sqrt{p_{w,\mu}(x)q_\psi(x)}\,dx, \qquad G(\psi) = -2\log A(\psi).
    \end{equation*}
    The following hold.
    \begin{enumerate}
        \item[(i)] For every $\alpha \in [0,1]$ and $\psi \in \Psi$,
        \begin{equation*}
            H_\alpha(\psi) \geq \frac{G(\psi)}{\max\{\alpha,1-\alpha\}} \geq G(\psi).
        \end{equation*}
        \item[(ii)] For every $C \in \R$, the set $K_C = \{\psi \in \Psi : G(\psi) \leq C\}$ is compact.
        \item[(iii)] For every $C \in \R$ and every $\alpha \in [0,1]$,
        \begin{equation*}
            \{\psi \in \Psi : H_\alpha(\psi) \leq C\} \subseteq K_C.
        \end{equation*}
    \end{enumerate}
\end{lemma}

\begin{proof}
    For part (i), fix $\psi \in \Psi$ and write
    \begin{equation*}
        I(\alpha,\psi) = \int q_\psi(x)^\alpha p_{w,\mu}(x)^{1-\alpha}\,dx, \qquad h(\alpha,\psi) = \log I(\alpha,\psi).
    \end{equation*}
    We first show that $h(\alpha,\psi)$ is convex in $\alpha$. Let $\alpha_1,\alpha_2 \in [0,1]$ and $t \in (0,1)$. By H\"older's inequality,
    \begin{align*}
        I(t\alpha_1+(1-t)\alpha_2,\psi)
        &= \int \big(q_\psi(x)^{\alpha_1}p_{w,\mu}(x)^{1-\alpha_1}\big)^t \big(q_\psi(x)^{\alpha_2}p_{w,\mu}(x)^{1-\alpha_2}\big)^{1-t}\,dx \\
        &\leq I(\alpha_1,\psi)^t I(\alpha_2,\psi)^{1-t}.
    \end{align*}
    Taking logarithms gives
    \begin{equation*}
        h(t\alpha_1+(1-t)\alpha_2,\psi) \leq t h(\alpha_1,\psi) + (1-t)h(\alpha_2,\psi),
    \end{equation*}
    with equality when $t=0$ or $t=1$. Thus, $h(\alpha,\psi)$ is convex in $\alpha$.

    Notice that $h(0,\psi) = h(1,\psi) = 0$, since both $p_{w,\mu}$ and $q_\psi$ integrate to one. Moreover, $h(1/2,\psi) = \log A(\psi)$. For $0 \leq \alpha \leq 1/2$, we can write $\alpha = (1-2\alpha)\cdot 0 + 2\alpha \cdot (1/2)$, so by convexity,
    \begin{equation*}
        h(\alpha,\psi) \leq (1-2\alpha)h(0,\psi) + 2\alpha h(1/2,\psi) = 2\alpha\log A(\psi).
    \end{equation*}
    Similarly, for $1/2 \leq \alpha \leq 1$, we have
    \begin{equation*}
        h(\alpha,\psi) \leq 2(1-\alpha)h(1/2,\psi) + (2\alpha-1)h(1,\psi) = 2(1-\alpha)\log A(\psi).
    \end{equation*}
    Combining the two bounds gives $h(\alpha,\psi) \leq 2\min\{\alpha,1-\alpha\}\log A(\psi)$. Since $\alpha(\alpha-1) < 0$ for $0 < \alpha < 1$, it follows that
    \begin{equation*}
        H_\alpha(\psi) = \frac{h(\alpha,\psi)}{\alpha(\alpha-1)} \geq \frac{-2\log A(\psi)}{\max\{\alpha,1-\alpha\}} = \frac{G(\psi)}{\max\{\alpha,1-\alpha\}}.
    \end{equation*}
    By Lemma~\ref{lem:kl-endpoints}(i), the inequality extends to $\alpha=0$ and $\alpha=1$ by continuity. Since both densities are strictly positive, $A(\psi)>0$. By the Cauchy-Schwarz inequality,
    \begin{equation*}
        A(\psi) \leq \left(\int p_{w,\mu}(x)\,dx\right)^{1/2}\left(\int q_\psi(x)\,dx\right)^{1/2} = 1.
    \end{equation*}
    Thus, $G(\psi) \geq 0$. Since $\max\{\alpha,1-\alpha\} \leq 1$, the second inequality in (i) follows.

    For part (ii), fix $C \in \R$ and write $\psi = (m,s)$. By the definition of $G$,
    \begin{equation*}
        K_C = \{(m,s) \in \Psi : A(m,s) \geq e^{-C/2}\}.
    \end{equation*}
    We show that this lower bound on $A(m,s)$ bounds $|m|$ and $s$ from above and bounds $s$ away from zero.

    Let $\varphi_{a,b}$ denote the density of $\mathcal N(a,b^2)$. Using $p_{w,\mu}(x) = w\varphi_{\mu,1}(x) + (1-w)\varphi_{-\mu,1}(x)$ and the inequality $\sqrt{u+v} \leq \sqrt{u}+\sqrt{v}$ for $u,v \geq 0$, we obtain
    \begin{equation*}
        A(m,s) \leq \sqrt{w}\int \sqrt{\varphi_{\mu,1}(x)\varphi_{m,s}(x)}\,dx + \sqrt{1-w}\int \sqrt{\varphi_{-\mu,1}(x)\varphi_{m,s}(x)}\,dx.
    \end{equation*}
    Completing the square gives
    \begin{equation*}
        \int \sqrt{\varphi_{a,1}(x)\varphi_{m,s}(x)}\,dx = \sqrt{\frac{2s}{1+s^2}}\exp\left(-\frac{(m-a)^2}{4(1+s^2)}\right).
    \end{equation*}
    Hence,
    \begin{equation}\label{eq:general-affinity-bound}
        A(m,s) \leq \sqrt{\frac{2s}{1+s^2}}\left(\sqrt{w}\exp\left(-\frac{(m-\mu)^2}{4(1+s^2)}\right) + \sqrt{1-w}\exp\left(-\frac{(m+\mu)^2}{4(1+s^2)}\right)\right).
    \end{equation}

    By the Cauchy-Schwarz inequality, $\sqrt{w} + \sqrt{1-w} \leq \sqrt{2}$. Since both exponential terms in \eqref{eq:general-affinity-bound} are at most one, we have $A(m,s) \leq \sqrt{2}\sqrt{2s/(1+s^2)}$. This bound tends to zero both as $s \to 0^+$ and as $s \to \infty$, uniformly in $m$. We can therefore choose $0 < s_- < s_+ < \infty$ such that every $(m,s) \in K_C$ satisfies $s_- \leq s \leq s_+$.

    Now suppose that $s \in [s_-,s_+]$ and $|m| \geq \mu$. For each $a \in \{\pm\mu\}$,
    \begin{equation*}
        \frac{(m-a)^2}{4(1+s^2)} \geq \frac{(|m|-\mu)^2}{4(1+s_+^2)}.
    \end{equation*}
    The right-hand side tends to infinity as $|m| \to \infty$. It follows from \eqref{eq:general-affinity-bound} that $A(m,s) \to 0$ uniformly over $s \in [s_-,s_+]$. Thus, there exists $L < \infty$ such that
    \begin{equation*}
        K_C \subseteq [-L,L] \times [s_-,s_+] \subseteq \Psi.
    \end{equation*}
    Finally, $A(\psi) = \exp(-H_{1/2}(\psi)/4)$ is continuous in $\psi$ by Lemma~\ref{lem:kl-endpoints}(i). Hence, $K_C$ is a closed subset of the compact rectangle $[-L,L] \times [s_-,s_+]$ and is therefore compact.

    For part (iii), if $H_\alpha(\psi) \leq C$, then part (i) gives $G(\psi) \leq H_\alpha(\psi) \leq C$. Thus, $\psi \in K_C$, as required.
\end{proof}

\subsection{Proof of Lemma~\ref{lem:stability-minimizers}}\label{app:stability-minimizers-proof}
Combining the joint continuity from Lemma~\ref{lem:kl-endpoints} with the compactness bound from Lemma~\ref{lem:unif-lb-compact}, we can now establish existence of global minimizers and describe how the set of minimizers varies with $\alpha$ \citep{bergeTopologicalSpaces1963}.

\begin{lemma}\label{lem:stability-minimizers}
    For $\alpha \in [0,1]$, let
    \begin{equation*}
        v(\alpha) = \inf_{\psi \in \Psi} H_\alpha(\psi), \qquad \mathcal M_\alpha = \{\psi \in \Psi : H_\alpha(\psi) = v(\alpha)\}.
    \end{equation*}
    The following hold.
    \begin{enumerate}
        \item[(i)] For every $\alpha \in [0,1]$, $\mathcal M_\alpha$ is nonempty, and the graph
        \begin{equation*}
            \Gamma = \{(\alpha,\psi) \in [0,1] \times \Psi : \psi \in \mathcal M_\alpha\}
        \end{equation*}
        is compact.
        \item[(ii)] The minimum value $v(\alpha)$ is continuous in $\alpha$ on $[0,1]$.
        \item[(iii)] The map $\alpha \mapsto \mathcal M_\alpha$ is upper hemicontinuous on $[0,1]$. That is, for every $\alpha_0 \in [0,1]$ and every open set $U \subseteq \Psi$ containing $\mathcal M_{\alpha_0}$, there exists some $\delta > 0$ such that $\mathcal M_\alpha \subseteq U$ whenever $\alpha \in [0,1]$ and $|\alpha-\alpha_0| < \delta$.
    \end{enumerate}
    For every $\varepsilon \in (0,1)$, the same conclusions hold for $F_\alpha$ on $[\varepsilon,1]$.
\end{lemma}

\begin{proof}
    Fix $\psi_0 \in \Psi$. By Lemma~\ref{lem:kl-endpoints}(i), the map $\alpha \mapsto H_\alpha(\psi_0)$ is continuous on $[0,1]$, so
    \begin{equation*}
        C \coloneqq \max_{\alpha \in [0,1]} H_\alpha(\psi_0) < \infty.
    \end{equation*}
    Since $G(\psi) = -2\log A(\psi) = D_{1/2}(Q_\psi \| P_{w,\mu})$, the set
    \begin{equation*}
        K \coloneqq K_C = \{\psi \in \Psi : D_{1/2}(Q_\psi \| P_{w,\mu}) \leq C\}
    \end{equation*}
    is compact by Lemma~\ref{lem:unif-lb-compact}(ii). Moreover, by part (i) of the same lemma,
    \begin{equation*}
        D_{1/2}(Q_{\psi_0} \| P_{w,\mu}) \leq H_\alpha(\psi_0) \leq C,
    \end{equation*}
    so $\psi_0 \in K$. Now fix $\alpha \in [0,1]$. Since $H_\alpha$ is continuous on the nonempty compact set $K$, the extreme value theorem gives some $\psi_\alpha^* \in K$ such that
    \begin{equation*}
        H_\alpha(\psi_\alpha^*) = \min_{\psi \in K} H_\alpha(\psi).
    \end{equation*}
    For any $\psi \in \Psi \setminus K$, Lemma~\ref{lem:unif-lb-compact}(i) and the definition of $K$ give
    \begin{equation*}
        H_\alpha(\psi) \geq D_{1/2}(Q_\psi \| P_{w,\mu}) > C \geq H_\alpha(\psi_0) \geq H_\alpha(\psi_\alpha^*),
    \end{equation*}
    where the last inequality follows since $\psi_0 \in K$. Thus, $\psi_\alpha^*$ is a global minimizer of $H_\alpha$, and every global minimizer lies in $K$. Since $\alpha$ was arbitrary, $\emptyset \neq \mathcal M_\alpha \subseteq K$ for every $\alpha \in [0,1]$.

    To show compactness of $\Gamma$, notice that $\Gamma \subseteq [0,1] \times K$. Let $\{(\alpha_n,\psi_n)\}_{n=1}^\infty$ be a sequence in $\Gamma$ that converges to $(\alpha,\psi) \in [0,1] \times K$. Fix any $\tilde\psi \in \Psi$. Since $\psi_n \in \mathcal M_{\alpha_n}$, we have
    \begin{equation*}
        H_{\alpha_n}(\psi_n) \leq H_{\alpha_n}(\tilde\psi)
    \end{equation*}
    for every $n$. By the joint continuity of $(\alpha,\psi) \mapsto H_\alpha(\psi)$ from Lemma~\ref{lem:kl-endpoints}(i), taking $n \to \infty$ gives
    \begin{equation*}
        H_\alpha(\psi) \leq H_\alpha(\tilde\psi).
    \end{equation*}
    Since $\tilde\psi \in \Psi$ was arbitrary, $\psi \in \mathcal M_\alpha$, so $(\alpha,\psi) \in \Gamma$. Thus, $\Gamma$ is a closed subset of the compact set $[0,1] \times K$ and is therefore compact.

    To show continuity of $v$ on $[0,1]$, fix $\alpha_0 \in [0,1]$ and choose $\psi_0^* \in \mathcal M_{\alpha_0}$. We have $v(\alpha_0) = H_{\alpha_0}(\psi_0^*)$. For any $\alpha \in [0,1]$, the definition of $v$ gives $v(\alpha) \leq H_\alpha(\psi_0^*)$. Thus,
    \begin{equation}\label{eq:lem3-first-direction}
        v(\alpha) - v(\alpha_0) \leq H_\alpha(\psi_0^*) - H_{\alpha_0}(\psi_0^*).
    \end{equation}
    Now choose any $\psi_\alpha^* \in \mathcal M_\alpha$. Then, $v(\alpha) = H_\alpha(\psi_\alpha^*)$. At $\alpha_0$, the minimum is at most the value at this same point, so $v(\alpha_0) \leq H_{\alpha_0}(\psi_\alpha^*)$. Hence,
    \begin{equation}\label{eq:lem3-second-direction}
        v(\alpha_0) - v(\alpha) \leq H_{\alpha_0}(\psi_\alpha^*) - H_\alpha(\psi_\alpha^*).
    \end{equation}
    Since both $\psi_0^*$ and $\psi_\alpha^*$ belong to $K$, combining \eqref{eq:lem3-first-direction} and \eqref{eq:lem3-second-direction} gives
    \begin{equation*}
        |v(\alpha) - v(\alpha_0)| \leq \sup_{\psi \in K} |H_\alpha(\psi) - H_{\alpha_0}(\psi)|.
    \end{equation*}
    By Lemma~\ref{lem:kl-endpoints}(i), the map $(\alpha,\psi) \mapsto H_\alpha(\psi)$ is continuous on the compact set $[0,1] \times K$ and is therefore uniformly continuous there. Thus, the right-hand side tends to zero as $\alpha \to \alpha_0$, which proves continuity of $v$.

    To show upper hemicontinuity of $\alpha \mapsto \mathcal M_\alpha$, we use the open-set definition in part (iii) \citep{border2016correspondences}. Suppose for contradiction that there exist $\alpha_0 \in [0,1]$ and an open set $U \subseteq \Psi$ containing $\mathcal M_{\alpha_0}$ such that, for every $\delta > 0$, there is some $\alpha \in [0,1]$ with $|\alpha-\alpha_0| < \delta$ and $\mathcal M_\alpha \not\subseteq U$. For each $n \geq 1$, take $\delta = 1/n$ and let $\alpha_n$ be a corresponding divergence order. Choose $\psi_n \in \mathcal M_{\alpha_n} \setminus U$. Then, $\alpha_n \to \alpha_0$ and $(\alpha_n,\psi_n) \in \Gamma$ for every $n$. Since $\Gamma$ is compact, there exists a convergent subsequence such that
    \begin{equation*}
        (\alpha_{n_k},\psi_{n_k}) \to (\alpha_0,\psi_*) \in \Gamma.
    \end{equation*}
    Thus, $\psi_* \in \mathcal M_{\alpha_0} \subseteq U$. On the other hand, each $\psi_{n_k}$ lies in $\Psi \setminus U$, which is closed in $\Psi$. It follows that $\psi_* \in \Psi \setminus U$, a contradiction. Hence, $\alpha \mapsto \mathcal M_\alpha$ is upper hemicontinuous.

    Finally, fix $\varepsilon \in (0,1)$. For every $\alpha \in [\varepsilon,1]$, we have $F_\alpha(\psi) = \alpha H_\alpha(\psi)$ with $\alpha > 0$, so
    \begin{equation*}
        \argmin_{\psi \in \Psi} F_\alpha(\psi) = \mathcal M_\alpha, \qquad \min_{\psi \in \Psi} F_\alpha(\psi) = \alpha v(\alpha).
    \end{equation*}
    The first equality gives existence of minimizers and upper hemicontinuity on $[\varepsilon,1]$. Their graph is $\Gamma \cap ([\varepsilon,1] \times K)$, which is a closed subset of $\Gamma$ and is therefore compact. The second equality gives continuity of the minimum value, since $\alpha \mapsto \alpha v(\alpha)$ is continuous.
\end{proof}

\subsection{Proof of Lemma~\ref{lem:stationary-curvature}}\label{app:stationary-curvature-proof}
\begin{lemma}\label{lem:stationary-curvature}
    Let $P$ be a probability distribution on $\R$ with density $p$. For $\alpha \in (0,1]$ and $(m,s) \in \Psi$, let
    \begin{equation*}
        F_\alpha^p(m,s) = D_\alpha(Q_{m,s} \| P),
    \end{equation*}
    so that $F_\alpha^{p_{w,\mu}} = F_\alpha$. Fix $\alpha \in (0,1]$. If $\alpha = 1$, suppose further that for some $C > 0$ and $k \geq 0$, we can choose $p$ so that $|\log p(x)| \leq C(1+|x|^k)$ for all $x \in \R$. Then, at any joint stationary point $(m,s)$ of $F_\alpha^p$,
    \begin{equation*}
        \frac{\partial^2 F_\alpha^p}{\partial m^2}(m,s) = \frac{\alpha}{s^2} > 0.
    \end{equation*}
\end{lemma}

\begin{remark}
    Consider first $\alpha = 1$, $w = 1/2$ and $p = p_\mu$. Writing $X = m+sZ$, where $Z \sim \mathcal N(0,1)$, we have
    \begin{equation*}
        F_1(m,s) = -\log(s\sqrt{2\pi e})-\E[\log p_\mu(m+sZ)].
    \end{equation*}
    Since $|(\log p_\mu)'(x)| \leq |x|+\mu$ and
    \begin{equation*}
        (\log p_\mu)''(x) = -1+\frac{\mu^2}{\cosh^2(\mu x)}
    \end{equation*}
    is bounded, we can differentiate twice with respect to $m$ under the expectation. Thus, at a joint stationary point, by Lemma~\ref{lem:stationary-curvature},
    \begin{equation*}
        \frac{1}{s^2} = \frac{\partial^2 F_1}{\partial m^2}(m,s)
        = -\E_{Q_{m,s}}[(\log p_\mu)''(X)].
    \end{equation*}
    This is the univariate case of the stationarity condition $\Sigma^{-1} = -\E_Q[\nabla^2\log p(X)]$ for a Gaussian variational approximation $Q$ with covariance matrix $\Sigma$ under the reverse KL divergence \citep{opperVariationalGaussianApproximation2009}.

    Now, suppose that $0 < \alpha < 1$ and let $R$ have density proportional to $q_{m,s}^\alpha p^{1-\alpha}$. As shown in Appendix~\ref{app:stationary-curvature-proof}, $(m,s)$ is a joint stationary point of $F_\alpha^p$ if and only if $\E_R[X] = m$ and $\Var_R(X) = s^2$. In particular, it is the equality of the variances of $R$ and $Q_{m,s}$ that gives the expression for the second partial derivative in Lemma~\ref{lem:stationary-curvature}.
\end{remark}

\begin{proof}
    Throughout the proof, we write $F_\alpha = F_\alpha^p$. Fix $0<\alpha<1$. Write $p$ for the target density and let
    \begin{equation*}
        I_\alpha(m,s) = \int q_{m,s}(x)^\alpha p(x)^{1-\alpha}\,dx, \qquad F_\alpha(m,s) = \frac{1}{\alpha-1}\log I_\alpha(m,s).
    \end{equation*}
    Since $q_{m,s}$ is strictly positive and $p$ is a probability density, $I_\alpha(m,s)>0$. Let $R$ denote the distribution with density
    \begin{equation*}
        r(x) = \frac{q_{m,s}(x)^\alpha p(x)^{1-\alpha}}{I_\alpha(m,s)}.
    \end{equation*}
    Although $R$ depends on $(\alpha,m,s)$, we omit this dependence from the notation for simplicity.

    For our Gaussian mixture target, the bounds in the proof of Lemma~\ref{lem:kl-endpoints} justify differentiation under the integral. For a general target density, fix a compact rectangle in $\R\times(0,\infty)$. On this rectangle, $q_{m,s}^\alpha$, its parameter derivatives through order two, and $x\,\partial_m q_{m,s}^\alpha$ are bounded in absolute value by $C(1+|x|^4)e^{-cx^2}$ for some $C,c>0$. Since $p^{1-\alpha}\leq 1+p$, multiplying this bound by $p^{1-\alpha}$ gives an integrable upper bound. Indeed, $(1+|x|^4)e^{-cx^2}$ is both integrable and bounded, and $\int p(x)\,dx=1$.

    Differentiating the Gaussian density gives
    \begin{equation*}
        \partial_m \log q_{m,s}(x) = \frac{x-m}{s^2}, \qquad \partial_s \log q_{m,s}(x) = \frac{(x-m)^2-s^2}{s^3}.
    \end{equation*}
    Using $\partial_m q_{m,s}^\alpha = \alpha q_{m,s}^\alpha\,\partial_m\log q_{m,s}$ and the corresponding identity for $\partial_s q_{m,s}^\alpha$, we obtain
    \begin{align*}
        \partial_m F_\alpha(m,s) &= \frac{\alpha}{(\alpha-1)s^2}\big(\E_R[X]-m\big), \\
        \partial_s F_\alpha(m,s) &= \frac{\alpha}{(\alpha-1)s^3}\big(\E_R[(X-m)^2]-s^2\big).
    \end{align*}
    Thus, at a joint stationary point, $\E_R[X]=m$ and $\E_R[(X-m)^2]=s^2$, so $\Var_R(X)=s^2$.

    To compute $\partial_{mm}F_\alpha$, notice that $\E_R[X]$ itself depends on $m$. Differentiating its numerator and denominator gives
    \begin{align*}
        \partial_m \E_R[X] &= \partial_m\left(\frac{\int x q_{m,s}(x)^\alpha p(x)^{1-\alpha}\,dx}{I_\alpha(m,s)}\right) \\
        &= \frac{\alpha}{s^2}\big(\E_R[X(X-m)]-\E_R[X]\E_R[X-m]\big) \\
        &= \frac{\alpha}{s^2}\Var_R(X).
    \end{align*}
    Differentiating the expression for $\partial_m F_\alpha$ with $s$ held fixed, we have
    \begin{equation*}
        \partial_{mm}F_\alpha(m,s) = \frac{\alpha}{(\alpha-1)s^2}\left(\frac{\alpha}{s^2}\Var_R(X)-1\right).
    \end{equation*}
    At a joint stationary point, substituting $\Var_R(X)=s^2$ gives $\partial_{mm}F_\alpha(m,s)=\alpha/s^2$.

    Now suppose that $\alpha=1$. Since $F_1(m,s)=D_{\mathrm{KL}}(Q_{m,s}\|P)$, where $P$ has density $p$, the Gaussian entropy formula gives
    \begin{equation*}
        F_1(m,s) = -\log(s\sqrt{2\pi e}) - \int q_{m,s}(x)\log p(x)\,dx. 
    \end{equation*}
    The bound on $|\log p(x)|$ and the Gaussian tails justify the following derivatives under the integral. For the mixture $p=p_\mu$, this bound holds with $k=2$ by the estimates in the proof of Lemma~\ref{lem:kl-endpoints}. We have
    \begin{equation*}
        \partial_s q_{m,s}(x) = \left(\frac{(x-m)^2}{s^3}-\frac{1}{s}\right)q_{m,s}(x) = s\,\partial_{mm}q_{m,s}(x).
    \end{equation*}
    Since the entropy term is constant in $m$, it follows that
    \begin{align*}
        \partial_s F_1(m,s) &= -\frac{1}{s} - \int \partial_s q_{m,s}(x)\log p(x)\,dx \\
        &= -\frac{1}{s} - s\int \partial_{mm}q_{m,s}(x)\log p(x)\,dx \\
        &= -\frac{1}{s} + s\,\partial_{mm}F_1(m,s).
    \end{align*}
    At a joint stationary point, $\partial_s F_1(m,s)=0$, so $\partial_{mm}F_1(m,s)=1/s^2$, as required.
\end{proof}

\subsection{Proof of Lemma~\ref{lem:no-merging}}\label{app:no-merging-proof}
\begin{lemma}\label{lem:no-merging}
    Fix $\mu > 0$ and $w = 1/2$, and consider the symmetric mixture $P_\mu$. Let $\alpha_n \in (0,1]$ with $\alpha_n \to \alpha_* \in (0,1]$. For each $n$, let $(m_n,s_n)$ be a joint stationary point of $F_{\alpha_n}$ with $m_n \neq 0$. Then, $(m_n,s_n)$ cannot converge to $(0,s_*)$ for any $s_* > 0$.
\end{lemma}

\begin{proof}
    Suppose for contradiction that $(m_n,s_n) \to (0,s_*)$ for some $s_* > 0$. We first show that $(0,s_*)$ is a joint stationary point of $F_{\alpha_*}$. By Lemma~\ref{lem:kl-endpoints}(ii) and the identity $F_\alpha = \alpha H_\alpha$, the first and second partial derivatives of $F_\alpha$ in $(m,s)$ are jointly continuous in $(\alpha,m,s)$ on $(0,1] \times \Psi$. Since $(m_n,s_n)$ is a joint stationary point of $F_{\alpha_n}$ for each $n$, taking limits gives
    \begin{align*}
        \partial_m F_{\alpha_*}(0,s_*) &= \lim_{n \to \infty} \partial_m F_{\alpha_n}(m_n,s_n) = 0,\\
        \partial_s F_{\alpha_*}(0,s_*) &= \lim_{n \to \infty} \partial_s F_{\alpha_n}(m_n,s_n) = 0.
    \end{align*}
    Thus, by Lemma~\ref{lem:stationary-curvature},
    \begin{equation*}
        \partial_{mm}F_{\alpha_*}(0,s_*) = \frac{\alpha_*}{s_*^2} > 0.
    \end{equation*}

    Now fix $n$ and let $g_n(m) = \partial_m F_{\alpha_n}(m,s_n)$. Since $p_\mu(-x) = p_\mu(x)$ and $q_{m,s_n}(-x) = q_{-m,s_n}(x)$, the change of variables $x \mapsto -x$ in the integral defining the divergence gives
    \begin{equation*}
        F_{\alpha_n}(m,s_n) = F_{\alpha_n}(-m,s_n)
    \end{equation*}
    for every $m \in \R$. Thus, $F_{\alpha_n}(m,s_n)$ is even in $m$, so $g_n(0) = 0$. By stationarity, $g_n(m_n) = 0$ as well. Since $m_n \neq 0$ and $g_n$ is continuously differentiable, Rolle's theorem gives some $\xi_n$ strictly between $0$ and $m_n$ such that
    \begin{equation*}
        0 = g_n'(\xi_n) = \partial_{mm}F_{\alpha_n}(\xi_n,s_n).
    \end{equation*}
    Since $|\xi_n| \leq |m_n|$ and $m_n \to 0$, we have $\xi_n \to 0$. By joint continuity of the second partial derivative,
    \begin{equation*}
        \partial_{mm}F_{\alpha_*}(0,s_*) = \lim_{n \to \infty} \partial_{mm}F_{\alpha_n}(\xi_n,s_n) = 0.
    \end{equation*}
    This contradicts $\partial_{mm}F_{\alpha_*}(0,s_*) = \alpha_*/s_*^2 > 0$.
\end{proof}

\subsection{Proof of Lemma~\ref{lem:endpoint-comparison}}\label{app:endpoint-comparison-proof}
\begin{lemma}\label{lem:endpoint-comparison}
    If $w = 1/2$ and $\mu \geq 3$, then
    \begin{equation*}
        \inf_{s>0} F_1(0,s) > \log 2 > F_1(\mu,1).
    \end{equation*}
\end{lemma}

\begin{proof}
    Let $\varphi$ denote the standard Gaussian density, so $Q_{\mu,1}$ has density $\varphi(x-\mu)$ on $\R$. By the definition of $P_\mu$, we have
    \begin{equation*}
        p_\mu(x) = \frac{1}{2}\varphi(x+\mu) + \frac{1}{2}\varphi(x-\mu) > \frac{1}{2}\varphi(x-\mu),
    \end{equation*}
    since $\varphi(x+\mu)>0$ for every $x \in \R$. Thus, $\varphi(x-\mu)/p_\mu(x)<2$ for every $x \in \R$, which gives
    \begin{equation*}
        F_1(\mu,1) = \int \varphi(x-\mu)\log\frac{\varphi(x-\mu)}{p_\mu(x)}\,dx < \log 2 \int \varphi(x-\mu)\,dx = \log 2.
    \end{equation*}

    To show that $\inf_{s>0}F_1(0,s)>\log 2$, consider
    \begin{equation}\label{eq:f1(0,s)}
        F_1(0,s) = \int \frac{1}{s}\varphi(x/s)\log\frac{s^{-1}\varphi(x/s)}{p_\mu(x)}\,dx.
    \end{equation}
    Notice that
    \begin{align*}
        \varphi(x-\mu) &= \frac{1}{\sqrt{2\pi}}\exp\left(-\frac{(x-\mu)^2}{2}\right) \\
        &= \varphi(x)\exp\left(\mu x-\frac{\mu^2}{2}\right),
    \end{align*}
    and similarly, $\varphi(x+\mu)=\varphi(x)\exp(-\mu x-\mu^2/2)$. It follows that
    \begin{equation*}
        p_\mu(x) = \varphi(x)\exp\left(-\frac{\mu^2}{2}\right)\frac{\exp(\mu x)+\exp(-\mu x)}{2} = \varphi(x)\exp\left(-\frac{\mu^2}{2}\right)\cosh(\mu x).
    \end{equation*}
    Hence,
    \begin{align*}
        \log\frac{s^{-1}\varphi(x/s)}{p_\mu(x)} &= -\log s + \log\frac{\varphi(x/s)}{\varphi(x)} + \frac{\mu^2}{2} - \log\cosh(\mu x) \\
        &= -\log s + \frac{x^2}{2} - \frac{x^2}{2s^2} + \frac{\mu^2}{2} - \log\cosh(\mu x).
    \end{align*}
    Substituting this expression into \eqref{eq:f1(0,s)} and taking $z=x/s$, we obtain
    \begin{align}
        F_1(0,s) &= \int \varphi(z)\left[-\log s + \frac{s^2z^2}{2} - \frac{z^2}{2} + \frac{\mu^2}{2} - \log\cosh(\mu sz)\right]\,dz \nonumber\\
        &= \frac{1}{2}\left(s^2+\mu^2-1-\log s^2\right) - \E[\log\cosh(\mu sZ)], \label{eq:lb-bound-f1(0s)-1}
    \end{align}
    where $Z \sim \mathcal N(0,1)$ and $\E[Z^2]=1$.

    Since $\log\cosh(y)\leq |y|$ for every $y \in \R$ and $\E[|Z|]=\sqrt{2/\pi}$, \eqref{eq:lb-bound-f1(0s)-1} gives
    \begin{equation}\label{eq:lb-bound-f1(0s)-2}
        F_1(0,s) \geq \frac{1}{2}\left(s^2+\mu^2-1-\log s^2\right) - \mu s\sqrt{\frac{2}{\pi}}.
    \end{equation}
    First, suppose that $0<s\leq 1$. Since $s^2-1-\log s^2\geq 0$ and $s\sqrt{2/\pi}\leq 1$, it follows that
    \begin{equation*}
        F_1(0,s) \geq \frac{\mu^2}{2}-\mu \geq \frac{3}{2} > \log 2,
    \end{equation*}
    where the second inequality uses $\mu\geq 3$.

    Now suppose that $s>1$. Using
    \begin{equation*}
        \cosh(y) = \frac{\exp(|y|)}{2}\big(1+\exp(-2|y|)\big),
    \end{equation*}
    we have $\log\cosh(y)=|y|-\log 2+\log(1+\exp(-2|y|))$. Substituting this into \eqref{eq:lb-bound-f1(0s)-1} gives
    \begin{equation*}
        F_1(0,s)-\log 2 = \frac{1}{2}\left(s^2+\mu^2-1-\log s^2\right) - \mu s\sqrt{\frac{2}{\pi}} - \E\left[\log\big(1+\exp(-2\mu s|Z|)\big)\right].
    \end{equation*}
    Since $\log(1+t)\leq t$ for $t\geq 0$ and $|Z|$ has density $\sqrt{2/\pi}\exp(-z^2/2)$ on $z\geq 0$, we obtain
    \begin{align*}
        \E\left[\log\big(1+\exp(-2\mu s|Z|)\big)\right] &\leq \sqrt{\frac{2}{\pi}}\int_0^\infty \exp(-2\mu sz)\exp\left(-\frac{z^2}{2}\right)\,dz \\
        &\leq \sqrt{\frac{2}{\pi}}\int_0^\infty \exp(-2\mu sz)\,dz \\
        &= \frac{1}{2\mu s}\sqrt{\frac{2}{\pi}} \leq \frac{1}{6}\sqrt{\frac{2}{\pi}},
    \end{align*}
    where the last inequality follows from $s>1$ and $\mu\geq 3$. Thus,
    \begin{equation}\label{eq:lb-bound-f1(0s)-3}
        F_1(0,s)-\log 2 \geq \frac{1}{2}\left(s^2+\mu^2-1-\log s^2\right) - \mu s\sqrt{\frac{2}{\pi}} - \frac{1}{6}\sqrt{\frac{2}{\pi}}.
    \end{equation}

    To obtain a bound that is uniform in $s$, notice that for any $a>1$,
    \begin{equation*}
        \log s^2 = \log a + \log\frac{s^2}{a} \leq \log a + \frac{s^2}{a}-1.
    \end{equation*}
    Hence, $s^2-1-\log s^2 \geq \frac{a-1}{a}s^2-\log a$. Completing the square gives
    \begin{align*}
        \frac{a-1}{2a}s^2-\mu s\sqrt{\frac{2}{\pi}} &= \frac{a-1}{2a}\left(s-\frac{a\mu\sqrt{2/\pi}}{a-1}\right)^2 - \frac{a\mu^2}{(a-1)\pi} \\
        &\geq -\frac{a\mu^2}{(a-1)\pi}.
    \end{align*}
    Applying these two bounds to \eqref{eq:lb-bound-f1(0s)-3}, we obtain
    \begin{equation*}
        F_1(0,s)-\log 2 \geq \frac{1}{2}\left[\mu^2\left(1-\frac{2a}{(a-1)\pi}\right)-\log a\right] - \frac{1}{6}\sqrt{\frac{2}{\pi}}.
    \end{equation*}
    Taking $a=8$ and using $\mu\geq 3$ gives
    \begin{equation*}
        F_1(0,s)-\log 2 \geq \frac{1}{2}\left[9\left(1-\frac{16}{7\pi}\right)-\log 8\right] - \frac{1}{6}\sqrt{\frac{2}{\pi}}.
    \end{equation*}
    Since $\pi>25/8$, $\log 8<21/10$, and $\sqrt{2/\pi}<4/5$, the right-hand side is greater than
    \begin{equation*}
        \frac{1}{2}\left(9\cdot\frac{47}{175}-\frac{21}{10}\right)-\frac{2}{15} = \frac{53}{2100} > 0.
    \end{equation*}
    Combining the two cases, we conclude that
    \begin{equation*}
        \inf_{s>0}F_1(0,s)-\log 2 \geq \min\left\{\frac{3}{2}-\log 2,\frac{53}{2100}\right\} > 0,
    \end{equation*}
    as required.
\end{proof}

\subsection{Proof of Theorem~\ref{thm:main-symmetric}}\label{app:main-theorem-symmetric-proof}
\begin{proof}
    We first note that every global minimizer at a positive order is a joint stationary point. Fix $\alpha \in (0,1]$ and $\psi \in \mathcal M_\alpha$. Since $F_\alpha = \alpha H_\alpha$ with $\alpha > 0$, $\psi$ is also a global minimizer of $F_\alpha$, and $F_\alpha$ is continuously differentiable on $\Psi$ by Lemma~\ref{lem:kl-endpoints}(ii). Since $\Psi = \R \times \R_+$ is open, $\psi$ is an interior minimizer, so $\partial_m F_\alpha(\psi) = \partial_s F_\alpha(\psi) = 0$. In particular, Lemma~\ref{lem:no-merging} applies to any sequence of off-center global minimizers at orders converging to a positive limit.

    To show (i), we note that this is a restatement of Lemma~\ref{lem:general-small-order-minimizer} for $w = 1/2$, with $\delta > 0$ chosen such that the conclusion of the lemma holds for all $\alpha \in (0, \delta]$. 

    To show (ii), by Lemma~\ref{lem:endpoint-comparison}, 
    \begin{equation*}
        F_1(0,s) \geq \inf_{s'>0} F_1(0,s') > \log 2 > F_1(\mu,1)
    \end{equation*}
    for every $s > 0$. Thus, every centred Gaussian has a strictly larger reverse KL divergence than $Q_{\mu,1}$, so no point of the form $(0,s)$ belongs to $\mathcal M_1$. By Lemma~\ref{lem:stability-minimizers}(i), since $H_1 = F_1$, $\mathcal M_1$ must be nonempty, thus any $(m, s) \in \mathcal M_1$ satisfies $m \neq 0$. 

    To show (iii), let 
    \begin{equation*}
        \mathcal J = \{\alpha \in (0, 1] : \exists (m, s) \in \mathcal M_\alpha \st m \neq 0\}. 
    \end{equation*}
    By (ii), $1 \in \mathcal J$, and by (i), $\mathcal J \cap (0, \delta] = \emptyset$. So, $\alpha_c \coloneqq \inf \mathcal J$ satisfies
    \begin{equation*}
        \delta \leq \alpha_c \leq 1.
    \end{equation*}

    We claim that $\mathcal M_{\alpha_c}$ contains some $(m, s)$ with $m \neq 0$. Consider some sequence $(\alpha_n)_{n=1}^\infty \subseteq \mathcal J$ such that $\alpha_n \to \alpha_c$, and for each $n$, choose a point
    \begin{equation*}
        \psi_n = (m_n, s_n) \in \mathcal M_{\alpha_n} \quad \text{with } m_n \neq 0.
    \end{equation*}
    Since $(\alpha_n, \psi_n) \in \Gamma$ and $\Gamma$ is compact by Lemma~\ref{lem:stability-minimizers}(i), there exists some convergent subsequence
    \begin{equation*}
        (\alpha_{n_k}, \psi_{n_k})_{k=1}^\infty
    \end{equation*}
    such that
    \begin{equation*}
        (\alpha_{n_k}, \psi_{n_k}) \to (\alpha_c, \psi_*)
    \end{equation*}
    for some $\psi_* = (m_*, s_*) \in \mathcal M_{\alpha_c}$. Since $0 < \delta \leq \alpha_c$, $s_* > 0$ as $\psi_* \in \Psi$, and each $\psi_{n_k}$ is a joint stationary point of $F_{\alpha_{n_k}}$, Lemma~\ref{lem:no-merging} gives $m_* \neq 0$. Thus, $\alpha_c \in \mathcal J$. 

    Next, we claim that $\mathcal M_{\alpha_c}$ also contains some $(0, s)$. Since $\alpha_c \in \mathcal J$ and $\mathcal J \cap (0, \delta] = \emptyset$, we have $\alpha_c > \delta$. For all $\alpha \in (0, \alpha_c)$, the definition of $\alpha_c$ implies $\alpha \notin \mathcal J$, so for all $(m, s) \in \mathcal M_\alpha$, $m$ must equal $0$. Consider a sequence
    \begin{equation*}
        (\alpha_n)_{n=1}^\infty \subseteq (0, \alpha_c) \quad \text{such that } \alpha_n \to \alpha_c.
    \end{equation*}
    For each $n$, choose $(0, s_n) \in \mathcal M_{\alpha_n}$, which is a valid choice since $\mathcal M_{\alpha_n}$ is nonempty by Lemma~\ref{lem:stability-minimizers}(i). By compactness of $\Gamma$, there exists a subsequence of
    \begin{equation*}
        (\alpha_n, (0, s_n))_{n=1}^\infty
    \end{equation*}
    that converges to some
    \begin{equation*}
        (\alpha_c, (0, s)) \in \Gamma,
    \end{equation*}
    and thus $(0, s) \in \mathcal M_{\alpha_c}$. 

    By (ii), every $(m,s) \in \mathcal M_1$ satisfies $m \neq 0$. Since $\mathcal M_{\alpha_c}$ contains a point with zero mean, it follows that $\alpha_c \neq 1$. Thus, $\delta < \alpha_c < 1$. Notice that $\mathcal J$, and hence $\alpha_c = \inf\mathcal J$, does not depend on our choice of $\delta$. Therefore, the above argument gives $\alpha_c > \delta$ for every $\delta$ satisfying (i).

    To show (iv), suppose that there exists a continuous selection $\alpha \mapsto \tilde\psi_\alpha = (\tilde m_\alpha,\tilde s_\alpha)$ of optimal parameters on $(0,1]$. By (i), $\tilde\psi_\alpha = (0,s_\alpha)$ for all $\alpha \in (0,\delta]$, whereas by (ii), $\tilde m_1 \neq 0$. Let
    \begin{equation*}
        \mathcal Z = \{\alpha \in (0,1] : \tilde m_\alpha = 0\}
        \quad\text{and}\quad
        \beta = \sup \mathcal Z.
    \end{equation*}
    Since $(0,\delta] \subseteq \mathcal Z$, $\beta \geq \delta > 0$. Moreover, by continuity of $\alpha \mapsto \tilde m_\alpha$, $\mathcal Z$ is closed in $(0,1]$, which implies that $\beta \in \mathcal Z$. Since $1 \notin \mathcal Z$, we have that $\beta < 1$.

    Now, let $(\alpha_n)_{n=1}^\infty$ be a sequence in $(\beta,1]$ converging to $\beta$. By the definition of $\beta$, $\tilde m_{\alpha_n} \neq 0$ for all $n$. Since $\tilde\psi_{\alpha_n}$ minimizes $F_{\alpha_n}$ over the open set $\Psi$ and $F_{\alpha_n}$ is differentiable, it is a joint stationary point of $F_{\alpha_n}$. However, by continuity,
    \begin{equation*}
        \tilde\psi_{\alpha_n} \to \tilde\psi_\beta = (0,\tilde s_\beta),
    \end{equation*}
    where $\tilde s_\beta > 0$. Since $\beta > 0$, this contradicts Lemma~\ref{lem:no-merging}, which proves (iv).
\end{proof}

\begin{remark}\label{rem:symmetric-threshold}
    Notice that we only used the assumption that $\mu \geq 3$ in the proof of Theorem~\ref{thm:main-symmetric} to show that, at $\alpha = 1$, every optimal Gaussian approximation has nonzero mean. In particular, the remainder of the proof applies for any $\mu > 0$ for which
    \begin{equation*}
        \inf_{s > 0} F_1(0,s) > \min_{(m,s) \in \Psi} F_1(m,s),
    \end{equation*}
    even if both quantities are less than $\log 2$ (see Lemma~\ref{lem:endpoint-comparison}).

    For $w = 1/2$, the smallest value of $\mu$ on our grid for which we detected a discontinuity was $\mu = 2.9$, with $\alpha_c \approx 0.94$. For $\mu = 2.8$, we did not detect a discontinuity, and our numerical results suggest that a centred Gaussian is still optimal at $\alpha = 1$ (see Section~\ref{sec:discontinuity-regimes} and Figure~\ref{fig:discontinuity-regimes}). If this is the case, then we cannot decrease the bound on $\mu$ in Theorem~\ref{thm:main-symmetric} to $2.8$ without changing the conclusion of part (ii).
\end{remark}

\subsection{Proof of Lemma~\ref{lem:general-small-order-minimizer}}\label{app:general-small-order-minimizer-proof}
\begin{lemma}\label{lem:general-small-order-minimizer}
    Let $\mu > 0$ and $w \in [1/2, 1)$. Define 
    \begin{equation*}
        M = (2w - 1) \mu, \qquad V = 1 + 4w(1 - w)\mu^2. 
    \end{equation*}
    The unique global minimizer of $H_0$ is $\psi_0 = (M, \sqrt V)$. For all sufficiently small $\alpha > 0$, there exists some $\psi_\alpha \in \Psi$ such that 
    \begin{equation*}
        \mathcal M_\alpha = \{\psi_\alpha\},
    \end{equation*}
    and furthermore, $\psi_\alpha \to \psi_0$ as $\alpha \to 0^+$. If $w = 1/2$, then for all sufficiently small $\alpha > 0$, there is some $s_\alpha > 0$ such that $\psi_\alpha = (0,s_\alpha)$.
\end{lemma}

\begin{proof}
    Let $X \sim P_{w,\mu}$. Since each mixture component has variance one and mean either $\mu$ or $-\mu$, we have
    \begin{equation*}
        \E[X] = w\mu - (1-w)\mu = (2w-1)\mu = M, \qquad \E[X^2] = 1+\mu^2.
    \end{equation*}
    Thus,
    \begin{equation*}
        \Var(X) = 1+\mu^2 - (2w-1)^2\mu^2 = 1+4w(1-w)\mu^2 = V,
    \end{equation*}
    so that
    \begin{equation*}
        \E[(X-m)^2] = \Var(X) + (\E[X]-m)^2 = V + (m-M)^2.
    \end{equation*}
    Substituting the Gaussian log density into the forward KL divergence gives
    \begin{equation*}
        H_0(m,s) = D_{\mathrm{KL}}(P_{w,\mu} \| Q_{m,s}) = C + \log s + \frac{V+(m-M)^2}{2s^2},
    \end{equation*}
    where $C$ is independent of $m$ and $s$. For each $s > 0$, this expression is uniquely minimized in $m$ at $m = M$. At $m = M$, we have
    \begin{equation*}
        \frac{d}{ds}H_0(M,s) = \frac{1}{s} - \frac{V}{s^3} = \frac{s^2-V}{s^3}.
    \end{equation*}
    The derivative is negative for $0 < s < \sqrt{V}$ and positive for $s > \sqrt{V}$. Hence, $\psi_0 = (M,\sqrt{V})$ is the unique global minimizer of $H_0$.

    We now show that the global minimizer of $H_\alpha$ is unique for all sufficiently small $\alpha > 0$. Differentiating $H_0$ twice gives
    \begin{equation*}
        \partial_{mm}H_0 = \frac{1}{s^2}, \qquad
        \partial_{ms}H_0 = -\frac{2(m-M)}{s^3}, \qquad
        \partial_{ss}H_0 = -\frac{1}{s^2} + \frac{3(V+(m-M)^2)}{s^4}.
    \end{equation*}
    At $\psi_0 = (M,\sqrt{V})$, the Hessian is therefore
    \begin{equation*}
        \nabla^2 H_0(\psi_0) =
        \begin{pmatrix}
            1/V & 0 \\
            0 & 2/V
        \end{pmatrix}.
    \end{equation*}
    Its smallest eigenvalue is $1/V > 0$.

    By Lemma~\ref{lem:kl-endpoints}(ii), the Hessian is jointly continuous in $(\alpha,\psi)$. Since its smallest eigenvalue is continuous in the entries of the Hessian, there is some open ball $B \subseteq \Psi$ about $\psi_0$ on which $\nabla^2 H_\alpha$ is positive definite for all sufficiently small $\alpha > 0$. Hence, $H_\alpha$ is strictly convex on $B$.

    Since $\mathcal M_0 = \{\psi_0\}$, Lemma~\ref{lem:stability-minimizers}(iii) gives $\mathcal M_\alpha \subseteq B$ for all sufficiently small $\alpha > 0$. By part (i) of the same lemma, $\mathcal M_\alpha$ is nonempty. If $\mathcal M_\alpha$ contained two distinct minimizers, their midpoint would also lie in $B$ and, by strict convexity, would have a strictly smaller objective value. Thus, the global minimizer is unique. Write $\mathcal M_\alpha = \{\psi_\alpha\}$.

    Finally, let $U \subseteq \Psi$ be any open neighbourhood of $\psi_0$. Since $\mathcal M_0 = \{\psi_0\} \subseteq U$, another application of Lemma~\ref{lem:stability-minimizers}(iii) gives $\psi_\alpha \in U$ for all sufficiently small $\alpha > 0$. Since $U$ was arbitrary,
    \begin{equation*}
        \psi_\alpha \to \psi_0 \qquad \text{as } \alpha \to 0^+.
    \end{equation*}

    Now suppose that $w = 1/2$. To identify the mean of $Q_{\psi_\alpha}$, notice that $p_{w,\mu}(-x) = p_{w,\mu}(x)$ and $q_{m,s}(-x) = q_{-m,s}(x)$. The change of variables $x \mapsto -x$ in the integral defining $H_\alpha$ gives $H_\alpha(m,s) = H_\alpha(-m,s)$. Hence, if $(m,s)$ is the unique minimizer, then $(m,s) = (-m,s)$, so $m = 0$. Write the minimizer as $\psi_\alpha = (0,s_\alpha)$, as required.
\end{proof}

\subsection{Proof of Lemma~\ref{lem:excluded-scale}}\label{app:excluded-scale-proof}
\begin{lemma}\label{lem:excluded-scale}
    Fix $\mu > 0$ and $w \in [1/2, 1)$, and let $V$ be as in Lemma~\ref{lem:general-small-order-minimizer}. Suppose there exists some $r > 0$ such that the following hold.
    \begin{enumerate}
        \item[(a)] $\sqrt V > r$.
        \item[(b)] Every $(m,s) \in \mathcal M_1$ satisfies $s < r$.
        \item[(c)] For every $\alpha \in (0,1]$, no $(m,s) \in \mathcal M_\alpha$ satisfies $s = r$.
    \end{enumerate}
    Then, there exists $\alpha_c \in (0,1)$ such that $\mathcal M_{\alpha_c}$ contains both a point $(m,s)$ with $s > r$ and a point $(m',s')$ with $s' < r$. Moreover, there is no continuous selection of optimal parameters on $(0,1]$.
\end{lemma}

\begin{proof}
    By Lemma~\ref{lem:stability-minimizers}(i), $\mathcal M_\alpha$ is nonempty for every $\alpha \in [0,1]$ and the graph $\Gamma$ is compact.

    We first show that for all sufficiently small $\alpha > 0$, every $(m,s) \in \mathcal M_\alpha$ satisfies $s > r$. Let
    \begin{equation*}
        U = \{(m,s) \in \Psi : s > r\}.
    \end{equation*}
    Notice that $U$ is open in $\Psi$ since the map $(m,s) \mapsto s$ is continuous. Moreover, by (a), $\sqrt{V} > r$, so $\psi_0 = (M,\sqrt{V}) \in U$. By Lemma~\ref{lem:general-small-order-minimizer}, there exists some $\delta_0 > 0$ such that for every $\alpha \in (0,\delta_0]$, $\mathcal M_\alpha = \{\psi_\alpha\}$ for some $\psi_\alpha \in \Psi$. Since $\psi_\alpha \to \psi_0$ as $\alpha \to 0^+$ and $U$ is an open neighbourhood of $\psi_0$, there exists some $\delta \in (0,\delta_0]$ such that $\psi_\alpha \in U$ for every $\alpha \in (0,\delta]$. Thus,
    \begin{equation}\label{eq:excluded-scale-small-order}
        s > r \quad \text{for every } \alpha \in (0,\delta] \text{ and every } (m,s) \in \mathcal M_\alpha.
    \end{equation}

    To show the existence of $\alpha_c$, let
    \begin{equation*}
        \mathcal J = \{\alpha \in (0,1] : \exists (m,s) \in \mathcal M_\alpha \st s > r\}.
    \end{equation*}
    By \eqref{eq:excluded-scale-small-order}, $(0,\delta] \subseteq \mathcal J$, and by (b), $1 \notin \mathcal J$. So, $\alpha_c \coloneqq \sup \mathcal J$ satisfies
    \begin{equation*}
        \delta \leq \alpha_c \leq 1.
    \end{equation*}

    We claim that $\mathcal M_{\alpha_c}$ contains some $(m,s)$ with $s > r$. By the definition of the supremum, for each $n \geq 1$, we can choose $\alpha_n \in \mathcal J$ such that
    \begin{equation*}
        \alpha_c - \frac{1}{n} < \alpha_n \leq \alpha_c.
    \end{equation*}
    Thus, $\alpha_n \to \alpha_c$. Since $\alpha_n \in \mathcal J$ for every $n$, we can choose
    \begin{equation*}
        \psi_n = (m_n,s_n) \in \mathcal M_{\alpha_n} \quad \text{with } s_n > r.
    \end{equation*}
    Since $(\alpha_n,\psi_n) \in \Gamma$ for every $n$ and $\Gamma$ is compact, there exists a convergent subsequence $(\alpha_{n_k},\psi_{n_k})_{k=1}^\infty$ such that
    \begin{equation*}
        (\alpha_{n_k},\psi_{n_k}) \to (\alpha_c,\psi_*) \in \Gamma
    \end{equation*}
    for some $\psi_* = (m_*,s_*) \in \mathcal M_{\alpha_c}$. Since $s_{n_k} > r$ for every $k$, taking limits gives $s_* \geq r$. Moreover, since $\alpha_c \geq \delta > 0$, we can apply (c) at $\alpha_c$ to obtain $s_* \neq r$. Thus, $s_* > r$, so $\alpha_c \in \mathcal J$. Since $1 \notin \mathcal J$, it follows that $\alpha_c \neq 1$, and hence
    \begin{equation*}
        \alpha_c \in [\delta,1) \subseteq (0,1).
    \end{equation*}

    Next, we claim that $\mathcal M_{\alpha_c}$ also contains some $(m',s')$ with $s' < r$. Fix any $\alpha \in (\alpha_c,1]$ and let $(m,s) \in \mathcal M_\alpha$. By the definition of $\alpha_c$, we have $\alpha \notin \mathcal J$, so $s \leq r$. By (c), $s \neq r$, and thus $s < r$.

    For each $n \geq 1$, let
    \begin{equation*}
        \alpha_n' = \alpha_c + \frac{1-\alpha_c}{n}.
    \end{equation*}
    Since $\alpha_c < 1$, we have $\alpha_n' \in (\alpha_c,1]$ for every $n$ and $\alpha_n' \to \alpha_c$. Since $\mathcal M_{\alpha_n'}$ is nonempty for every $n$, we can choose
    \begin{equation*}
        \psi_n' = (m_n',s_n') \in \mathcal M_{\alpha_n'}.
    \end{equation*}
    By the preceding argument, $s_n' < r$ for every $n$. Again, by compactness of $\Gamma$, there exists a convergent subsequence $(\alpha_{n_j}',\psi_{n_j}')_{j=1}^\infty$ such that
    \begin{equation*}
        (\alpha_{n_j}',\psi_{n_j}') \to (\alpha_c,(m',s')) \in \Gamma,
    \end{equation*}
    and thus $(m',s') \in \mathcal M_{\alpha_c}$. Since $s_{n_j}' < r$ for every $j$, taking limits gives $s' \leq r$. By (c), $s' \neq r$, so $s' < r$. We have thus shown that
    \begin{equation*}
        (m_*,s_*), (m',s') \in \mathcal M_{\alpha_c}, \qquad s' < r < s_*.
    \end{equation*}

    Finally, suppose for contradiction that $\alpha \mapsto (m_\alpha,s_\alpha)$ is a continuous selection of optimal parameters on $(0,1]$, so that $(m_\alpha,s_\alpha) \in \mathcal M_\alpha$ for every $\alpha \in (0,1]$. Then, $\alpha \mapsto s_\alpha$ is continuous on $(0,1]$. By \eqref{eq:excluded-scale-small-order}, $s_\delta > r$, and by (b), $s_1 < r$. Since $0 < \delta \leq \alpha_c < 1$, applying the intermediate value theorem to $\alpha \mapsto s_\alpha$ on $[\delta,1]$ gives some $\beta \in (\delta,1)$ such that $s_\beta = r$. Thus,
    \begin{equation*}
        (m_\beta,r) \in \mathcal M_\beta,
    \end{equation*}
    which contradicts (c). Hence, no continuous selection of optimal parameters exists on $(0,1]$.
\end{proof}

\subsection{Proof of Lemma~\ref{lem:single-order-exclusion}}\label{app:single-order-exclusion-proof}
To verify (c) of Lemma~\ref{lem:excluded-scale}, we must show that $(m,r) \notin \mathcal M_\alpha$ for every $m \in \R$ and every $\alpha \in (0,1]$. Depending on $\alpha$, we will compare $Q_{m,r}$ with either $Q_{\mu,1}$, a component of $P_{w,\mu}$ with weight $w$, or $Q_{\psi_0}$, the Gaussian with the same mean and variance as $P_{w,\mu}$.

Let $V$ be as in Lemma~\ref{lem:general-small-order-minimizer} and $\bar\alpha$ be as in \eqref{eq:alpha-bar}. Since $w < 1$ and $V > 1$, we have $\bar\alpha \in (0,1)$. The following lemma shows that to verify (c), it suffices to show that $F_{\bar\alpha}(m,r) > \log(1/w)$ for every $m \in \R$.

\begin{lemma}\label{lem:single-order-exclusion}
    Fix $\mu > 0$ and $w \in [1/2,1)$, and let $\bar\alpha$ be as in \eqref{eq:alpha-bar}. If $\psi \in \Psi$ satisfies $F_{\bar\alpha}(\psi) > \log(1/w)$, then $\psi \notin \mathcal M_\alpha$ for every $\alpha \in (0,1]$.
\end{lemma}

\begin{proof}
    Write $p = p_{w,\mu}$ for the density of $P_{w,\mu}$, and let $\varphi$ denote the standard Gaussian density. Recall from \citet{vanervenRenyiDivergenceKullbackLeibler2014} that for any two probability distributions $P$ and $Q$, the map $\alpha \mapsto D_\alpha(P \| Q)$ is nondecreasing on $(0,1]$, where $D_1(P \| Q) = D_{\mathrm{KL}}(P \| Q)$. Moreover, by the skew symmetry of the \smash{R\'enyi} divergence, for every $\alpha \in (0,1)$, we have
    \begin{equation*}
        D_\alpha(Q \| P) = \frac{\alpha}{1-\alpha}D_{1-\alpha}(P \| Q).
    \end{equation*}
    We will also use the fact that the KL divergence is jointly convex, and hence convex in its first argument.

    We first obtain an upper bound on $F_\alpha(\mu,1)$ for every $\alpha \in (0,1]$. Notice that since $q_{\mu,1}(x) = \varphi(x-\mu)$, we have
    \begin{equation*}
        p(x) = w\varphi(x-\mu) + (1-w)\varphi(x+\mu) \geq w q_{\mu,1}(x)
    \end{equation*}
    for every $x \in \R$. Thus, for $\alpha \in (0,1)$,
    \begin{align*}
        \int q_{\mu,1}(x)^\alpha p(x)^{1-\alpha}\,dx
        \geq \int q_{\mu,1}(x)^\alpha \left(w q_{\mu,1}(x)\right)^{1-\alpha}\,dx= w^{1-\alpha}\int q_{\mu,1}(x)\,dx = w^{1-\alpha}.
    \end{align*}
    Taking logarithms and dividing by $\alpha-1 < 0$ gives
    \begin{equation*}
        F_\alpha(\mu,1) \leq \frac{1-\alpha}{\alpha-1}\log w = \log(1/w).
    \end{equation*}
    For $\alpha = 1$, since $q_{\mu,1}(x)/p(x) \leq 1/w$ for every $x \in \R$, we have
    \begin{equation*}
        F_1(\mu,1) = \int q_{\mu,1}(x)\log\frac{q_{\mu,1}(x)}{p(x)}\,dx \leq \log(1/w)\int q_{\mu,1}(x)\,dx = \log(1/w).
    \end{equation*}
    Combining the two cases, we obtain
    \begin{equation}\label{eq:heavy-component-bound}
        F_\alpha(\mu,1) \leq \log(1/w) \qquad \text{for every } \alpha \in (0,1].
    \end{equation}

    We next obtain an upper bound on $H_0(\psi_0) = D_{\mathrm{KL}}(P_{w,\mu} \| Q_{\psi_0})$. Recall from Lemma~\ref{lem:general-small-order-minimizer} that $\psi_0 = (M,\sqrt{V})$ is the unique global minimizer of $H_0$, where
    \begin{equation*}
        M = (2w-1)\mu, \qquad V = 1 + 4w(1-w)\mu^2.
    \end{equation*}
    Since $P_{w,\mu} = wQ_{\mu,1} + (1-w)Q_{-\mu,1}$, by convexity of the KL divergence in its first argument,
    \begin{equation*}
        D_{\mathrm{KL}}(P_{w,\mu} \| Q_{\psi_0}) \leq wD_{\mathrm{KL}}(Q_{\mu,1} \| Q_{\psi_0}) + (1-w)D_{\mathrm{KL}}(Q_{-\mu,1} \| Q_{\psi_0}).
    \end{equation*}
    Since $Q_{\psi_0} = \mathcal N(M,V)$, the formula for the KL divergence between two Gaussians gives
    \begin{equation*}
        D_{\mathrm{KL}}(Q_{a,1} \| Q_{\psi_0}) = \frac{1}{2}\left(\log V + \frac{1+(a-M)^2}{V} - 1\right)
    \end{equation*}
    for every $a \in \R$. Notice that $\mu-M = 2(1-w)\mu$ and $-\mu-M = -2w\mu$, so
    \begin{align*}
        w(\mu-M)^2 + (1-w)(-\mu-M)^2 &= 4w(1-w)^2\mu^2 + 4w^2(1-w)\mu^2\\
        &= 4w(1-w)\mu^2 = V-1.
    \end{align*}
    Thus, taking $a = \mu$ and $a = -\mu$ in the formula above, we obtain
    \begin{equation}\label{eq:moment-matching-bound}
        D_{\mathrm{KL}}(P_{w,\mu} \| Q_{\psi_0}) \leq \frac{1}{2}\left(\log V + \frac{1+(V-1)}{V} - 1\right) = \frac{1}{2}\log V.
    \end{equation}

    Now let $\psi \in \Psi$ be such that $F_{\bar\alpha}(\psi) > \log(1/w)$. To show that $\psi \notin \mathcal M_\alpha$ for every $\alpha \in (0,1]$, we consider two cases.

    First, suppose that $\alpha \in [\bar\alpha,1]$. Since the \smash{R\'enyi} divergence is nondecreasing in its order, by \eqref{eq:heavy-component-bound}, we have
    \begin{equation*}
        F_\alpha(\psi) \geq F_{\bar\alpha}(\psi) > \log(1/w) \geq F_\alpha(\mu,1).
    \end{equation*}
    Dividing by $\alpha > 0$ gives $H_\alpha(\psi) > H_\alpha(\mu,1)$, so $\psi \notin \mathcal M_\alpha$.

    Now suppose that $\alpha \in (0,\bar\alpha)$. By the skew symmetry of the \smash{R\'enyi} divergence,
    \begin{equation*}
        H_\alpha(\psi) = \frac{F_\alpha(\psi)}{\alpha} = \frac{1}{1-\alpha}D_{1-\alpha}(P_{w,\mu} \| Q_\psi).
    \end{equation*}
    Moreover, by the definition of $\bar\alpha$ in \eqref{eq:alpha-bar},
    \begin{equation*}
        \frac{1-\bar\alpha}{\bar\alpha}\log(1/w) = \frac{1}{2}\log V.
    \end{equation*}
    Since $1-\alpha > 1-\bar\alpha$, applying monotonicity and skew symmetry gives
    \begin{equation*}
        D_{1-\alpha}(P_{w,\mu} \| Q_\psi) \geq D_{1-\bar\alpha}(P_{w,\mu} \| Q_\psi) = \frac{1-\bar\alpha}{\bar\alpha}F_{\bar\alpha}(\psi) > \frac{1-\bar\alpha}{\bar\alpha}\log(1/w) = \frac{1}{2}\log V.
    \end{equation*}
    On the other hand, since $1-\alpha < 1$, by \eqref{eq:moment-matching-bound},
    \begin{equation*}
        D_{1-\alpha}(P_{w,\mu} \| Q_{\psi_0}) \leq D_{\mathrm{KL}}(P_{w,\mu} \| Q_{\psi_0}) \leq \frac{1}{2}\log V.
    \end{equation*}
    Combining the two inequalities, we have
    \begin{equation*}
        H_\alpha(\psi) = \frac{1}{1-\alpha}D_{1-\alpha}(P_{w,\mu} \| Q_\psi) > \frac{1}{1-\alpha}D_{1-\alpha}(P_{w,\mu} \| Q_{\psi_0}) = H_\alpha(\psi_0).
    \end{equation*}
    Thus, $\psi \notin \mathcal M_\alpha$ for every $\alpha \in (0,\bar\alpha)$ as well.
\end{proof}

\subsection{Proof of Theorem~\ref{thm:large-separation}}\label{app:large-separation-proof}
\begin{proof}
    Fix $w \in [1/2,1)$. Write $p = p_{w,\mu}$ and let $\varphi$ denote the standard Gaussian density. Recall from Lemma~\ref{lem:general-small-order-minimizer} and \eqref{eq:alpha-bar} that
    \begin{equation*}
        V = 1 + 4w(1-w)\mu^2, \qquad \bar\alpha = \frac{\log(1/w)}{\log(1/w) + \frac{1}{2}\log V}.
    \end{equation*}
    In particular, both $V$ and $\bar\alpha$ depend on $\mu$. As in Appendix~\ref{app:kl-endpoints-proof}, let
    \begin{equation*}
        I(\alpha,\psi) = \int q_\psi(x)^\alpha p(x)^{1-\alpha}\,dx,
    \end{equation*}
    so that $F_\alpha(\psi) = \log I(\alpha,\psi)/(\alpha-1)$ for $\alpha \in (0,1)$. By Lemma~\ref{lem:excluded-scale}, it suffices to show that (a), (b) and (c) hold with $r = 8$ for all sufficiently large $\mu$.

    We first show that there exists some $\mu_0 \geq 1$, depending only on $w$, such that for every $\mu \geq \mu_0$,
    \begin{equation}\label{eq:large-separation-conditions}
        4w(1-w)\mu^2 \geq 64, \qquad V \geq w^{-6}, \qquad \frac{3\bar\alpha\mu^2}{512} > \log\frac{1}{\bar\alpha}.
    \end{equation}
    Since $w \in [1/2,1)$ is fixed, both $4w(1-w)\mu^2$ and $V$ tend to infinity as $\mu \to \infty$. Thus, the first two inequalities hold for all sufficiently large $\mu$.

    To show the third inequality, notice that since $\bar\alpha > 0$, it is equivalent to showing that
    \begin{equation*}
        \frac{3\mu^2}{512} > \frac{1}{\bar\alpha}\log\frac{1}{\bar\alpha}.
    \end{equation*}
    Since $\log t < t$ for every $t \geq 1$ and $1/\bar\alpha > 1$, we have
    \begin{equation*}
        \frac{1}{\bar\alpha}\log\frac{1}{\bar\alpha} < \frac{1}{\bar\alpha^2}.
    \end{equation*}
    Thus, it suffices to show that $\mu \geq 14/\bar\alpha$, since in this case
    \begin{equation*}
        \frac{3\mu^2}{512} \geq \frac{3 \cdot 14^2}{512\bar\alpha^2} > \frac{1}{\bar\alpha^2}.
    \end{equation*}
    By \eqref{eq:alpha-bar},
    \begin{equation*}
        \frac{1}{\bar\alpha} = 1 + \frac{\log V}{2\log(1/w)}.
    \end{equation*}
    Notice that since $4w(1-w) \leq 1$, for every $\mu \geq 1$, we have $V \leq 1+\mu^2 \leq 2\mu^2$. Hence,
    \begin{equation*}
        0 < \frac{14}{\mu\bar\alpha} \leq \frac{14}{\mu} + \frac{7\log(2\mu^2)}{\mu\log(1/w)} \to 0 \qquad \text{as } \mu \to \infty.
    \end{equation*}
    Thus, $\mu \geq 14/\bar\alpha$ for all sufficiently large $\mu$, so we can choose $\mu_0$ such that all three inequalities in \eqref{eq:large-separation-conditions} hold for every $\mu \geq \mu_0$.

    Now fix $\mu \geq \mu_0$. To show (a), by the first inequality in \eqref{eq:large-separation-conditions}, we have
    \begin{equation*}
        V = 1 + 4w(1-w)\mu^2 \geq 65 > 64,
    \end{equation*}
    so $\sqrt{V} > 8$.

    To show (b), fix any $(m,s) \in \Psi$ with $s \geq 8$. Recall from Lemma~\ref{lem:unif-lb-compact} that the Hellinger affinity between $P_{w,\mu}$ and $Q_{m,s}$ is
    \begin{equation*}
        A(m,s) = \int \sqrt{p(x)q_{m,s}(x)}\,dx.
    \end{equation*}
    Since both exponential terms in \eqref{eq:general-affinity-bound} are at most one and $1-w \leq w$, we have
    \begin{equation*}
        A(m,s) \leq \sqrt{\frac{2s}{1+s^2}}\left(\sqrt{w} + \sqrt{1-w}\right) \leq 2\sqrt{w}\sqrt{\frac{2s}{1+s^2}}.
    \end{equation*}
    Notice that
    \begin{equation*}
        \frac{d}{ds}\left(\frac{2s}{1+s^2}\right) = \frac{2(1-s^2)}{(1+s^2)^2} < 0 \qquad \text{for } s > 1.
    \end{equation*}
    Thus, for every $s \geq 8$, we have $2s/(1+s^2) \leq 16/65$, so
    \begin{equation*}
        A(m,s) \leq 2\sqrt{w}\sqrt{\frac{16}{65}} = \frac{8}{\sqrt{65}}\sqrt{w} < \sqrt{w}.
    \end{equation*}
    It follows that
    \begin{equation*}
        F_{1/2}(m,s) = -2\log A(m,s) > -2\log\sqrt{w} = \log(1/w).
    \end{equation*}
    By monotonicity of the \smash{R\'enyi} divergence in its order and \eqref{eq:heavy-component-bound},
    \begin{equation*}
        F_1(m,s) \geq F_{1/2}(m,s) > \log(1/w) \geq F_1(\mu,1).
    \end{equation*}
    Since $H_1 = F_1$, we have $(m,s) \notin \mathcal M_1$. Thus, every $(m,s) \in \mathcal M_1$ satisfies $s < 8$. Notice that we have not used any of the inequalities in \eqref{eq:large-separation-conditions} to show (b), so (b) holds for every $\mu > 0$.

    To show (c), fix any $m \in \R$. By Lemma~\ref{lem:single-order-exclusion}, it suffices to show that $F_{\bar\alpha}(m,8) > \log(1/w)$. Since $\bar\alpha-1 < 0$, we have
    \begin{align*}
        F_{\bar\alpha}(m,8) > \log(1/w)
        &\iff \log I(\bar\alpha,(m,8)) < (\bar\alpha-1)\log(1/w)\\
        &\iff \log I(\bar\alpha,(m,8)) < (1-\bar\alpha)\log w.
    \end{align*}
    Thus, we want to show that
    \begin{equation}\label{eq:large-separation-goal}
        I(\bar\alpha,(m,8)) < w^{1-\bar\alpha}.
    \end{equation}

    We first obtain an upper bound on $p(x)^{1-\bar\alpha}$. Notice that for any $\beta \in (0,1]$ and $u,v \geq 0$, we have
    \begin{equation*}
        (u+v)^\beta \leq u^\beta + v^\beta.
    \end{equation*}
    To see this, if $u+v = 0$, both sides are zero. Otherwise, since $t^\beta \geq t$ for every $t \in [0,1]$, we have
    \begin{equation*}
        \left(\frac{u}{u+v}\right)^\beta + \left(\frac{v}{u+v}\right)^\beta \geq \frac{u}{u+v} + \frac{v}{u+v} = 1.
    \end{equation*}
    Multiplying both sides by $(u+v)^\beta$ gives the desired inequality. Taking $\beta = 1-\bar\alpha$ and using the fact that $1-w \leq w$, we obtain
    \begin{align*}
        p(x)^{1-\bar\alpha} &= \left(w\varphi(x-\mu) + (1-w)\varphi(x+\mu)\right)^{1-\bar\alpha}\\
        &\leq w^{1-\bar\alpha}\varphi(x-\mu)^{1-\bar\alpha} + (1-w)^{1-\bar\alpha}\varphi(x+\mu)^{1-\bar\alpha}\\
        &\leq w^{1-\bar\alpha}\left(\varphi(x-\mu)^{1-\bar\alpha} + \varphi(x+\mu)^{1-\bar\alpha}\right).
    \end{align*}
    Multiplying both sides by $q_{m,8}(x)^{\bar\alpha}$ and integrating gives
    \begin{equation}\label{eq:large-separation-split}
        I(\bar\alpha,(m,8)) \leq w^{1-\bar\alpha}\sum_{a \in \{\pm\mu\}}\int q_{m,8}(x)^{\bar\alpha}\varphi(x-a)^{1-\bar\alpha}\,dx.
    \end{equation}

    We now evaluate the two integrals in \eqref{eq:large-separation-split}. For any $a \in \R$, $\alpha \in (0,1)$ and $r > 0$, we have
    \begin{equation*}
        q_{m,r}(x)^\alpha \varphi(x-a)^{1-\alpha} = \frac{r^{-\alpha}}{\sqrt{2\pi}}\exp\left(-\frac{1}{2}\left(\frac{\alpha}{r^2}(x-m)^2 + (1-\alpha)(x-a)^2\right)\right).
    \end{equation*}
    Completing the square in $x$ gives
    \begin{align*}
        \frac{\alpha}{r^2}(x-m)^2 + (1-\alpha)(x-a)^2 = \frac{\alpha+(1-\alpha)r^2}{r^2}\left(x-\frac{\alpha m+(1-\alpha)r^2a}{\alpha+(1-\alpha)r^2}\right)^2 + \frac{\alpha(1-\alpha)(m-a)^2}{\alpha+(1-\alpha)r^2}.
    \end{align*}
    Thus, taking
    \begin{equation*}
        z = \frac{\sqrt{\alpha+(1-\alpha)r^2}}{r}\left(x-\frac{\alpha m+(1-\alpha)r^2a}{\alpha+(1-\alpha)r^2}\right),
    \end{equation*}
    we obtain
    \begin{align*}
        &\int q_{m,r}(x)^\alpha \varphi(x-a)^{1-\alpha}\,dx  = \frac{r^{1-\alpha}}{\sqrt{\alpha+(1-\alpha)r^2}}\exp\left(-\frac{\alpha(1-\alpha)(m-a)^2}{2(\alpha+(1-\alpha)r^2)}\right)\underbrace{\int \varphi(z)\,dz}_{=1}.
    \end{align*}
    Taking $r = 8$ and $\alpha = \bar\alpha$ gives $\bar\alpha + (1-\bar\alpha)8^2 = 64-63\bar\alpha$, so
    \begin{equation*}
        \frac{8^{1-\bar\alpha}}{\sqrt{64-63\bar\alpha}} = \frac{8^{-\bar\alpha}}{\sqrt{1-63\bar\alpha/64}}.
    \end{equation*}
    Moreover, by the triangle inequality,
    \begin{equation*}
        |m-\mu| + |m+\mu| \geq |(m-\mu)-(m+\mu)| = 2\mu.
    \end{equation*}
    Thus, at least one of $|m-\mu|$ and $|m+\mu|$ is greater than or equal to $\mu$. For the corresponding value of $a \in \{\pm\mu\}$, we have $(m-a)^2 \geq \mu^2$. For the other value of $a$, we bound the exponential term by one. Substituting into \eqref{eq:large-separation-split} gives
    \begin{equation}\label{eq:large-separation-overlap-bound}
        I(\bar\alpha,(m,8)) \leq w^{1-\bar\alpha}\frac{8^{-\bar\alpha}}{\sqrt{1-63\bar\alpha/64}}\left(1+\exp\left(-\frac{\bar\alpha(1-\bar\alpha)\mu^2}{2(64-63\bar\alpha)}\right)\right).
    \end{equation}

    It remains to show that the right-hand side of \eqref{eq:large-separation-overlap-bound} is strictly less than $w^{1-\bar\alpha}$. Notice that by \eqref{eq:alpha-bar},
    \begin{equation*}
        \bar\alpha \leq \frac{1}{4} \iff 3\log(1/w) \leq \frac{1}{2}\log V \iff V \geq w^{-6}.
    \end{equation*}
    Thus, by the second inequality in \eqref{eq:large-separation-conditions}, $\bar\alpha \leq 1/4$.

    Now, for any $t \in [0,1)$, we have
    \begin{equation*}
        -\log(1-t) = \int_0^t \frac{1}{1-u}\,du \leq \frac{t}{1-t}.
    \end{equation*}
    Taking $t = 63\bar\alpha/64$ and using $t \leq \bar\alpha \leq 1/4$ gives
    \begin{equation*}
        -\frac{1}{2}\log\left(1-\frac{63\bar\alpha}{64}\right) \leq \frac{\bar\alpha}{2(1-\bar\alpha)} \leq \frac{2}{3}\bar\alpha.
    \end{equation*}
    Since $\log 8 > 2$, it follows that
    \begin{equation*}
        \log\left(\frac{8^{-\bar\alpha}}{\sqrt{1-63\bar\alpha/64}}\right) = -\bar\alpha\log 8 - \frac{1}{2}\log\left(1-\frac{63\bar\alpha}{64}\right) \leq -\bar\alpha\log 8 + \frac{2}{3}\bar\alpha \leq -\bar\alpha.
    \end{equation*}
    Thus,
    \begin{equation*}
        \frac{8^{-\bar\alpha}}{\sqrt{1-63\bar\alpha/64}} \leq e^{-\bar\alpha}.
    \end{equation*}

    Finally, since $1-\bar\alpha \geq 3/4$ and $64-63\bar\alpha \leq 64$, by the third inequality in \eqref{eq:large-separation-conditions}, we have
    \begin{equation*}
        \exp\left(-\frac{\bar\alpha(1-\bar\alpha)\mu^2}{2(64-63\bar\alpha)}\right) \leq \exp\left(-\frac{3\bar\alpha\mu^2}{512}\right) < \exp\left(-\log\frac{1}{\bar\alpha}\right) = \bar\alpha.
    \end{equation*}
    Substituting both bounds into \eqref{eq:large-separation-overlap-bound} gives
    \begin{equation*}
        I(\bar\alpha,(m,8)) < w^{1-\bar\alpha}e^{-\bar\alpha}(1+\bar\alpha) < w^{1-\bar\alpha},
    \end{equation*}
    where the last inequality follows since $1+\bar\alpha < e^{\bar\alpha}$. This proves \eqref{eq:large-separation-goal}. Since $m \in \R$ was arbitrary, we have $F_{\bar\alpha}(m,8) > \log(1/w)$ for every $m \in \R$. Thus, by Lemma~\ref{lem:single-order-exclusion},
    \begin{equation*}
        (m,8) \notin \mathcal M_\alpha \qquad \text{for every } m \in \R \text{ and every } \alpha \in (0,1],
    \end{equation*}
    which proves (c).

    Since (a), (b) and (c) hold with $r = 8$ for every $\mu \geq \mu_0$, both (i) and (ii) follow from Lemma~\ref{lem:excluded-scale}, as required.
\end{proof}

\begin{remark}\label{rem:large-separation-threshold}
    To verify condition~(a) of Lemma~\ref{lem:excluded-scale} with $r = 8$, we required
    \begin{equation*}
        \mu > \sqrt{\frac{63}{4w(1-w)}} \geq \sqrt{63},
    \end{equation*}
    since $4w(1-w) \leq 1$. However, the values of $\mu$ required to verify condition~(c) in our proof are considerably larger.

    For instance, let $w = 0.8$. Then, the above bound on $\mu$ is approximately $9.92$. To verify (c), we also required that
    \begin{equation*}
        \frac{3\bar\alpha\mu^2}{512} > \log\frac{1}{\bar\alpha}
    \end{equation*}
    (see \eqref{eq:large-separation-conditions}). Substituting the expression for $\bar\alpha$ given in the proof of Theorem~\ref{thm:large-separation}, we obtain that the smallest positive integer value of $\mu$ satisfying this inequality is $104$. For $w = 0.55$ and $w = 0.95$, the corresponding values are $52$ and $270$, respectively.

    For $\mu = 3$, we observed a discontinuity for every $w \leq 0.85$ on our grid (see Section~\ref{sec:numerical-experiments} and Table~\ref{tab:critical-orders}). Our numerical results suggest that the bound on $\mu$ obtained in the proof of Theorem~\ref{thm:large-separation} can be improved considerably.
\end{remark}

\subsection{Proof of Theorem~\ref{thm:separated-mixtures}}\label{app:separated-mixtures-proof}
\begin{proof}
    Fix $\mu > 0$. Write $P_i = \mathcal N(\mu a_i,\Sigma_i)$, and let $p_i$, $p$, and $q_\psi$ denote the densities of $P_i$, $P_{\mathbf w,\mu}$, and $Q_\psi$, respectively. For $\alpha \in (0,1)$ and $\psi = (m,C) \in \Psi$, write $u = 1-\alpha$ and define
    \begin{equation*}
        I(\alpha,\psi) = \int q_\psi(x)^\alpha p(x)^u\,dx, \qquad
        A_i(\alpha,\psi) = \int q_\psi(x)^\alpha p_i(x)^u\,dx,
    \end{equation*}
    so that $F_\alpha(\psi) = -\log I(\alpha,\psi)/u$.

    We first establish an upper bound on $I(\alpha,\psi)$ in terms of the component affinities $A_i(\alpha,\psi)$. As in the proof of Theorem~\ref{thm:large-separation} in Appendix~\ref{app:large-separation-proof}, since $u \in (0,1)$, we have
    \begin{equation*}
        p(x)^u = \left(\sum_{i=1}^K w_i p_i(x)\right)^u \leq \sum_{i=1}^K w_i^u p_i(x)^u.
    \end{equation*}
    Multiplying both sides by $q_\psi(x)^\alpha$ and integrating gives
    \begin{equation}\label{eq:mixture-affinity-bound}
        I(\alpha,\psi) \leq \sum_{i=1}^K w_i^u A_i(\alpha,\psi).
    \end{equation}

    We now evaluate $A_i(\alpha,\psi)$. For any positive definite matrix $V \in \R^{d \times d}$, let $\varphi_V$ denote the density of $\mathcal N(0,V)$ and write $|V|$ for its determinant. Notice that for any $s > 0$,
    \begin{equation*}
        \varphi_V(x)^s = \frac{(2\pi)^{(1-s)d/2}|V|^{(1-s)/2}}{s^{d/2}}\varphi_{V/s}(x).
    \end{equation*}
    Writing $z_i = m-\mu a_i$, we obtain
    \begin{align*}
        A_i(\alpha,\psi)
        &= \frac{(2\pi)^{d/2}|C|^{u/2}|\Sigma_i|^{\alpha/2}}{(\alpha u)^{d/2}}
        \int \varphi_{C/\alpha}(x-m)\varphi_{\Sigma_i/u}(x-\mu a_i)\,dx \\
        &= \frac{(2\pi)^{d/2}|C|^{u/2}|\Sigma_i|^{\alpha/2}}{(\alpha u)^{d/2}}
        \varphi_{C/\alpha+\Sigma_i/u}(z_i),
    \end{align*}
    where the second equality follows by convolution of the two Gaussian densities. Since $C/\alpha+\Sigma_i/u = (uC+\alpha\Sigma_i)/(\alpha u)$, it follows that
    \begin{equation}\label{eq:component-affinity}
        A_i(\alpha,\psi) = \frac{|C|^{u/2}|\Sigma_i|^{\alpha/2}}{|uC+\alpha\Sigma_i|^{1/2}}
        \exp\left(-\frac{\alpha u}{2}z_i^\top(uC+\alpha\Sigma_i)^{-1}z_i\right).
    \end{equation}
    In particular, taking $m = \mu a_i$ in \eqref{eq:component-affinity} and applying H\"older's inequality gives
    \begin{equation*}
        \frac{|C|^{u/2}|\Sigma_i|^{\alpha/2}}{|uC+\alpha\Sigma_i|^{1/2}}
        = \int q_{(\mu a_i,C)}(x)^\alpha p_i(x)^u\,dx \leq 1.
    \end{equation*}

    We can also bound $A_i(\alpha,\psi)$ by projecting onto a lower-dimensional subspace. Let $U \in \R^{d \times r}$ have orthonormal columns, where $1 \leq r \leq d$, and let $q_{\psi,U}$ and $p_{i,U}$ denote the densities of
    \begin{equation*}
        Q_{\psi,U} = \mathcal N(U^\top m,U^\top C U), \qquad
        P_{i,U} = \mathcal N(\mu U^\top a_i,U^\top\Sigma_i U),
    \end{equation*}
    respectively. As in Appendix~\ref{app:multivariate}, applying the data processing inequality \citep[Theorem~9]{vanervenRenyiDivergenceKullbackLeibler2014} to the map $x \mapsto U^\top x$ gives
    \begin{equation*}
        D_\alpha(Q_\psi \| P_i) \geq D_\alpha(Q_{\psi,U} \| P_{i,U}).
    \end{equation*}
    Since $\alpha-1 < 0$, this gives
    \begin{equation}\label{eq:projected-affinity-bound}
        A_i(\alpha,\psi) \leq \int_{\R^r} q_{\psi,U}(y)^\alpha p_{i,U}(y)^u\,dy.
    \end{equation}
    We can then apply \eqref{eq:component-affinity} with $U^\top C U$, $U^\top\Sigma_i U$, and $U^\top z_i$ in place of $C$, $\Sigma_i$, and $z_i$, respectively, to evaluate the right-hand side of \eqref{eq:projected-affinity-bound}.

    We next show that $(\alpha,\psi) \mapsto F_\alpha(\psi)$ is jointly continuous on $(0,1] \times \Psi$ and that $\mathcal M_\alpha$ is nonempty for every $\alpha \in (0,1]$. Fix a compact neighbourhood of any $\psi_0 \in \Psi$. On this neighbourhood, $\|m\|$ is bounded and the eigenvalues of $C$ are bounded above and away from zero. Since $p$ is bounded above and $p \geq w_1 p_1$, there exist $c_1,c_2,c_3 > 0$ such that
    \begin{equation*}
        q_\psi(x) \leq c_1 e^{-c_2\|x\|^2}, \qquad
        |\log q_\psi(x)| + |\log p(x)| \leq c_3(1+\|x\|^2).
    \end{equation*}
    Since $q_\psi^\alpha p^{1-\alpha} \leq q_\psi+p$, we have
    \begin{equation*}
        \left|\partial_\alpha\left(q_\psi(x)^\alpha p(x)^{1-\alpha}\right)\right|
        \leq c_3(1+\|x\|^2)\left(c_1 e^{-c_2\|x\|^2}+p(x)\right).
    \end{equation*}
    The right-hand side is integrable because $P_{\mathbf w,\mu}$ has finite second moments. By the dominated convergence theorem, $I$ and $\partial_\alpha I$ are jointly continuous on $(0,1] \times \Psi$, where $I(1,\psi) = 1$ and the derivative at $\alpha = 1$ is taken from the left. As in the proof of Lemma~\ref{lem:kl-endpoints}(i), applying the fundamental theorem of calculus to $\log I(\alpha,\psi)$ gives joint continuity of $(\alpha,\psi) \mapsto F_\alpha(\psi)$ on $(0,1] \times \Psi$.

    Now fix $\varepsilon \in (0,1)$ and $M \geq 0$, and consider the sublevel set $\mathcal K_M = \{\psi \in \Psi : F_\varepsilon(\psi) \leq M\}$. For every $\psi \in \mathcal K_M$, \eqref{eq:mixture-affinity-bound} gives
    \begin{equation*}
        e^{-(1-\varepsilon)M} \leq I(\varepsilon,\psi) \leq \sum_{i=1}^K w_i^{1-\varepsilon} A_i(\varepsilon,\psi).
    \end{equation*}
    Let $\lambda$ be any eigenvalue of $C$ with corresponding unit eigenvector $v$, and write $\sigma_i^2 = v^\top\Sigma_i v$. Taking $U = v$ in \eqref{eq:projected-affinity-bound} and bounding the exponential term in \eqref{eq:component-affinity} by one gives
    \begin{equation*}
        A_i(\varepsilon,\psi) \leq \frac{\lambda^{(1-\varepsilon)/2}\sigma_i^\varepsilon}{\sqrt{(1-\varepsilon)\lambda+\varepsilon\sigma_i^2}}.
    \end{equation*}
    Since each $\Sigma_i$ is fixed and positive definite, $\sigma_i^2$ is bounded above and away from zero uniformly in $i$ and $v$. Thus, the right-hand side tends to zero both as $\lambda \to 0^+$ and as $\lambda \to \infty$, uniformly in $i$ and $v$. By the lower bound on $I(\varepsilon,\psi)$, the eigenvalues of $C$ are bounded above and away from zero on $\mathcal K_M$.

    Choose $b > 0$ such that $(1-\varepsilon)C+\varepsilon\Sigma_i \preceq bI_d$ for every $\psi \in \mathcal K_M$ and every $i$. By \eqref{eq:component-affinity},
    \begin{equation*}
        A_i(\varepsilon,\psi) \leq \exp\left(-\frac{\varepsilon(1-\varepsilon)}{2b}\|m-\mu a_i\|^2\right).
    \end{equation*}
    Since $\mu$ is fixed, the right-hand side tends to zero as $\|m\| \to \infty$ for every $i$. So, by the same argument, $\|m\|$ is bounded on $\mathcal K_M$. Together with the continuity of $F_\varepsilon$ and the bounds on the eigenvalues of $C$, this shows that $\mathcal K_M$ is compact.

    Fix any $\bar\psi \in \Psi$ and set $M = F_1(\bar\psi)$. By monotonicity of the \smash{R\'enyi} divergence in its order, $\bar\psi \in \mathcal K_M$, and for every $\alpha \in [\varepsilon,1]$ and $\psi \notin \mathcal K_M$,
    \begin{equation*}
        F_\alpha(\psi) \geq F_\varepsilon(\psi) > M \geq F_\alpha(\bar\psi).
    \end{equation*}
    Thus, by the extreme value theorem, $\emptyset \neq \mathcal M_\alpha \subseteq \mathcal K_M$ for every $\alpha \in [\varepsilon,1]$. As in the proof of Lemma~\ref{lem:stability-minimizers}(i), joint continuity implies that
    \begin{equation*}
        \Gamma_\varepsilon = \{(\alpha,\psi) \in [\varepsilon,1] \times \Psi : \psi \in \mathcal M_\alpha\}
    \end{equation*}
    is a closed subset of $[\varepsilon,1] \times \mathcal K_M$, and is therefore compact. Since $\varepsilon \in (0,1)$ was arbitrary, $\mathcal M_\alpha$ is nonempty for every $\alpha \in (0,1]$.

    To show (i), write $L = \log\mu$ and $t = \alpha L$, and fix a compact interval $\mathcal I \subseteq (0,\infty)$. We first obtain an upper bound on the minimum divergence by extending the argument in Appendix~\ref{app:several-components}.

    Fix a nonempty set $\mathcal C \subseteq \{1,\ldots,K\}$. Write $\pi_i = w_i/w_{\mathcal C}$ for $i \in \mathcal C$ and let
    \begin{equation*}
        P_{\mathcal C} = \sum_{i \in \mathcal C}\pi_i P_i, \qquad \bar a_{\mathcal C} = \sum_{i \in \mathcal C}\pi_i a_i.
    \end{equation*}
    For $X \sim P_{\mathcal C}$, write $V_{\mathcal C} = \Cov(X)$ and let $C_{\mathcal C}$ be the block diagonal matrix with $(C_{\mathcal C})_{BB} = (V_{\mathcal C})_{BB}$ for every $B \in \mathcal B$. Since $V_{\mathcal C}$ is positive definite, so is $C_{\mathcal C}$. Thus, $Q_{\mathcal C} = \mathcal N(\mu\bar a_{\mathcal C},C_{\mathcal C})$ belongs to our variational family. As in the proof of \eqref{eq:component-set-bound} in Appendix~\ref{app:several-components}, since $p \geq w_{\mathcal C}p_{\mathcal C}$, where $p_{\mathcal C}$ is the density of $P_{\mathcal C}$, we have
    \begin{equation*}
        D_\alpha(Q_{\mathcal C} \| P_{\mathbf w,\mu}) \leq \log\frac{1}{w_{\mathcal C}} + \frac{\alpha}{1-\alpha}D_{\mathrm{KL}}(P_{\mathcal C} \| Q_{\mathcal C}).
    \end{equation*}

    Notice that the differential entropy of $P_{\mathcal C}$ equals the weighted average of the component entropies plus the mutual information between $X$ and its component label. The weighted average of the component entropies does not depend on $\mu$, and the mutual information is at most $\log|\mathcal C|$. Moreover, since $C_{\mathcal C}^{-1}$ is block diagonal,
    \begin{equation*}
        \tr(C_{\mathcal C}^{-1}V_{\mathcal C}) = \sum_{B \in \mathcal B} \tr\left((C_{\mathcal C})_{BB}^{-1}(V_{\mathcal C})_{BB}\right) = \sum_{B \in \mathcal B}|B| = d.
    \end{equation*}
    Since $\E[X] = \mu\bar a_{\mathcal C}$, writing $q_{\mathcal C}$ for the density of $Q_{\mathcal C}$ gives
    \begin{equation*}
        D_{\mathrm{KL}}(P_{\mathcal C} \| Q_{\mathcal C}) = -\E[\log q_{\mathcal C}(X)] + O(1) = \frac{1}{2}\log\det C_{\mathcal C} + O(1).
    \end{equation*}

    Fix $B \in \mathcal B$. By the law of total covariance, $(C_{\mathcal C})_{BB} = S + \mu^2 T_{\mathcal C,B}$, where
    \begin{equation*}
        S = \sum_{i \in \mathcal C}\pi_i(\Sigma_i)_{BB}, \qquad
        T_{\mathcal C,B} = \sum_{i \in \mathcal C}\pi_i(a_{i,B}-\bar a_{\mathcal C,B})(a_{i,B}-\bar a_{\mathcal C,B})^\top.
    \end{equation*}
    Since every $\pi_i > 0$, the range of $T_{\mathcal C,B}$ is the span of the vectors $a_{i,B}-\bar a_{\mathcal C,B}$ for $i \in \mathcal C$. Thus,
    \begin{equation}\label{eq:centre-covariance-rank}
        \rank(T_{\mathcal C,B}) = \dim\operatorname{aff}\{a_{i,B} : i \in \mathcal C\}.
    \end{equation}
    Since $S$ is positive definite, $S^{-1/2}T_{\mathcal C,B}S^{-1/2}$ has the same rank $r$ as $T_{\mathcal C,B}$. Denoting its positive eigenvalues by $\lambda_1,\ldots,\lambda_r$, we have
    \begin{equation*}
        \frac{1}{2}\log\det (C_{\mathcal C})_{BB} = \frac{1}{2}\log\det S + \frac{1}{2}\sum_{j=1}^r \log(1+\mu^2\lambda_j) = rL + O(1).
    \end{equation*}
    Summing over $B \in \mathcal B$ and using \eqref{eq:centre-covariance-rank} gives
    \begin{equation}\label{eq:submixture-kl}
        D_{\mathrm{KL}}(P_{\mathcal C} \| Q_{\mathcal C}) = d_{\mathcal C}L + O(1).
    \end{equation}
    Taking $\alpha = t/L$, we obtain
    \begin{equation*}
        D_{t/L}(Q_{\mathcal C} \| P_{\mathbf w,\mu}) \leq \log\frac{1}{w_{\mathcal C}} + \frac{t}{L-t}\left(d_{\mathcal C}L + O(1)\right)
        = \log\frac{1}{w_{\mathcal C}} + d_{\mathcal C}t + O(1/L),
    \end{equation*}
    uniformly for $t \in \mathcal I$. Since there are only finitely many sets $\mathcal C$, taking the minimum over $\mathcal C$ gives
    \begin{equation}\label{eq:separated-upper-bound}
        \min_{\psi \in \Psi} F_{t/L}(\psi) \leq f(t) + O(1/L).
    \end{equation}

    For $t > 0$ and $k \in \{0,\ldots,d_*\}$, let
    \begin{equation*}
        W_k = \max_{\mathcal C\,:\,d_{\mathcal C} \leq k} w_{\mathcal C}, \qquad
        \ell_k(t) = kt + \log\frac{1}{W_k}.
    \end{equation*}
    Then $f(t) = \min_{0 \leq k \leq d_*} \ell_k(t)$, and the minimizing indices are precisely the slopes of the lines attaining $f(t)$. Indeed, for every $\mathcal C$, we have $\ell_{d_{\mathcal C}}(t) \leq d_{\mathcal C}t + \log(1/w_{\mathcal C})$. Conversely, if $\mathcal C$ attains $W_k$, then
    \begin{equation*}
        f(t) \leq d_{\mathcal C}t + \log(1/w_{\mathcal C}) \leq \ell_k(t),
    \end{equation*}
    where the last inequality is strict if $d_{\mathcal C} < k$ since $t > 0$.

    We now obtain a matching lower bound on the divergence. We first show that there exists some $\eta > 0$ such that for every nonempty set $\mathcal C \subseteq \{1,\ldots,K\}$ and every product $E = \prod_{B \in \mathcal B} E_B$ of affine subspaces $E_B \subseteq \R^{|B|}$,
    \begin{equation}\label{eq:affine-dimension-bound}
        \max_{i \in \mathcal C} \operatorname{dist}(a_i,E) \leq \eta
        \quad \Longrightarrow \quad d_{\mathcal C} \leq \dim E.
    \end{equation}
    Let $\lambda_*$ be the smallest strictly positive eigenvalue among the matrices $T_{\mathcal C,B}$ over all nonempty $\mathcal C$ and all $B \in \mathcal B$. There are only finitely many such matrices. Since $a_1 \neq a_2$, there is some $B \in \mathcal B$ with $a_{1,B} \neq a_{2,B}$, so $T_{\{1,2\},B}$ has rank one by \eqref{eq:centre-covariance-rank}. Choose $\eta > 0$ such that $\eta^2 < \lambda_*$.

    Suppose that $\operatorname{dist}(a_i,E) \leq \eta$ for every $i \in \mathcal C$. Fix $B \in \mathcal B$ and write $E_B = b_B + L_B$, where $L_B$ is a linear subspace of $\R^{|B|}$. Suppose for contradiction that $\rank(T_{\mathcal C,B}) > \dim L_B$. Then,
    \begin{equation*}
        \dim\left(\operatorname{range}(T_{\mathcal C,B}) \cap L_B^\perp\right) \geq \rank(T_{\mathcal C,B}) - \dim L_B > 0,
    \end{equation*}
    so there exists a unit vector $v$ in the range of $T_{\mathcal C,B}$ orthogonal to $L_B$. Since $v^\top y = v^\top b_B$ for every $y \in E_B$, the Cauchy-Schwarz inequality gives
    \begin{equation*}
        |v^\top(a_{i,B}-b_B)| \leq \operatorname{dist}(a_{i,B},E_B) \leq \operatorname{dist}(a_i,E) \leq \eta
    \end{equation*}
    for every $i \in \mathcal C$. However, since $v$ lies in the span of the eigenvectors of $T_{\mathcal C,B}$ corresponding to its strictly positive eigenvalues, we have
    \begin{equation*}
        \lambda_* \leq v^\top T_{\mathcal C,B}v
        = \min_{c \in \R} \sum_{i \in \mathcal C} \pi_i (v^\top a_{i,B}-c)^2 \leq \sum_{i \in \mathcal C} \pi_i \left(v^\top(a_{i,B}-b_B)\right)^2
        \leq \eta^2 < \lambda_*,
    \end{equation*}
    a contradiction. Thus, $\rank(T_{\mathcal C,B}) \leq \dim E_B$. Summing over $B \in \mathcal B$ and using \eqref{eq:centre-covariance-rank} gives \eqref{eq:affine-dimension-bound}.

    Write $\mathcal I = [a,b]$, $\delta_L = (\log L)/L$, and $M = \max_i \lambda_{\max}(\Sigma_i)$. Take $\mu$ sufficiently large that $u = 1-t/L \geq 1/2$ for every $t \in \mathcal I$ and $r_\mu^2 \geq M$. All bounds below hold uniformly over $t \in \mathcal I$ and $\psi \in \Psi$.

    Fix $\psi = (m,C) \in \Psi$. Diagonalizing each block of $C$ separately, let $v_1,\ldots,v_d$ be an orthonormal basis of eigenvectors of $C$ with corresponding eigenvalues $s_1^2,\ldots,s_d^2$, where $s_j > 0$. Write
    \begin{equation*}
        k = k(\psi) = \#\{j : s_j > r_\mu\}, \qquad k' = \#\{j : s_j \geq r_\mu\},
    \end{equation*}
    and set
    \begin{equation*}
        V = \spanset\{v_j : s_j > r_\mu\}, \qquad E = m/\mu + V, \qquad
        \mathcal C = \{i : \operatorname{dist}(a_i,E) \leq \eta\}.
    \end{equation*}
    By our choice of eigenvectors, $E$ is a product of affine subspaces with $\dim E = k$. So, if $\mathcal C$ is nonempty, \eqref{eq:affine-dimension-bound} gives $d_{\mathcal C} \leq k \leq k'$.

    Suppose first that $k' > 0$, and let $U$ be the matrix whose columns are the $v_j$ with $s_j \geq r_\mu$. Write $C' = U^\top C U$ and $\Sigma_i' = U^\top\Sigma_i U$. Since $C' \succeq r_\mu^2 I_{k'}$, $\Sigma_i' \preceq M I_{k'}$, and $uC' + \alpha\Sigma_i' \succeq uC'$, by \eqref{eq:projected-affinity-bound} and \eqref{eq:component-affinity},
    \begin{equation*}
        A_i(\alpha,\psi)
        \leq \frac{|C'|^{u/2}|\Sigma_i'|^{\alpha/2}}{|uC' + \alpha\Sigma_i'|^{1/2}}
        \leq u^{-k'/2} M^{\alpha k'/2} r_\mu^{-\alpha k'} = \exp\left(-k't + O(\delta_L)\right),
    \end{equation*}
    where the last equality follows since $\log r_\mu = L - 2\log L$, $-\log u = O(1/L)$, and $k' \leq d$. If $k' = 0$, the same bound follows from H\"older's inequality.

    For $i \notin \mathcal C$, let $y_i$ be the orthogonal projection of $a_i$ onto $E$ and set $v = (a_i-y_i)/\|a_i-y_i\|$. Since $v \in V^\perp$ and $y_i-m/\mu \in V$, we have
    \begin{equation*}
        |v^\top z_i| = \mu\|a_i-y_i\| > \mu\eta, \qquad
        v^\top C v \leq r_\mu^2, \qquad v^\top\Sigma_i v \leq M \leq r_\mu^2.
    \end{equation*}
    Taking $U = v$ in \eqref{eq:projected-affinity-bound} and bounding the prefactor in \eqref{eq:component-affinity} by one gives
    \begin{equation*}
        A_i(\alpha,\psi) \leq \exp\left(-\frac{\alpha u (v^\top z_i)^2}{2(uv^\top C v + \alpha v^\top\Sigma_i v)}\right)
        \leq \exp\left(-\frac{\alpha u\mu^2\eta^2}{2r_\mu^2}\right)
        \leq e^{-cL^3},
    \end{equation*}
    where $c = a\eta^2/4$, since $\alpha \geq a/L$, $u \geq 1/2$, and $\mu^2/r_\mu^2 = L^4$.

    Since $w_i^u = w_i\exp(O(1/L))$, combining the two bounds in \eqref{eq:mixture-affinity-bound} gives
    \begin{equation}\label{eq:separated-affinity-bound}
        I(t/L,\psi) \leq w_{\mathcal C}\exp\left(-k't + O(\delta_L)\right) + Ke^{-cL^3},
    \end{equation}
    where we set $w_\emptyset = 0$. By H\"older's inequality, $I(t/L,\psi) \leq 1$, so $F_{t/L}(\psi) \geq -\log I(t/L,\psi)$. If $\mathcal C$ is empty, then $F_{t/L}(\psi) \geq cL^3 - \log K$. Since $f(t) \leq \ell_0(t) = \log(1/W_0)$, it follows from \eqref{eq:separated-upper-bound} that no such $\psi$ is optimal for sufficiently large $\mu$.

    Otherwise, $w_{\mathcal C}e^{-k't} \geq (\min_i w_i)e^{-db} > 0$, so the term $Ke^{-cL^3}$ in \eqref{eq:separated-affinity-bound} is absorbed into the $O(\delta_L)$ error in the exponent. Thus,
    \begin{equation}\label{eq:separated-lower-bound}
        F_{t/L}(\psi) \geq k't + \log\frac{1}{w_{\mathcal C}} - O(\delta_L) \geq f(t) + (k'-d_{\mathcal C})t - O(\delta_L),
    \end{equation}
    where the second inequality follows from the definition of $f(t)$.

    Now let $t \in \mathcal I$ and $\psi \in \mathcal M_{t/L}$. For sufficiently large $\mu$, $\mathcal C$ is nonempty and $d_{\mathcal C} \leq k \leq k'$. Combining \eqref{eq:separated-upper-bound} and \eqref{eq:separated-lower-bound} gives
    \begin{equation*}
        \min_{\psi \in \Psi} F_{t/L}(\psi) = f(t) + O(\delta_L)
    \end{equation*}
    uniformly for $t \in \mathcal I$. Moreover, by the same bounds, there exists some $c_1 > 0$ such that for all sufficiently large $\mu$, every $t \in \mathcal I$, and every $\psi \in \mathcal M_{t/L}$,
    \begin{equation*}
        (k'-d_{\mathcal C})t + \log\frac{W_{d_{\mathcal C}}}{w_{\mathcal C}} + \left(\ell_{d_{\mathcal C}}(t)-f(t)\right) = k't + \log\frac{1}{w_{\mathcal C}} - f(t) \leq c_1\delta_L.
    \end{equation*}
    Notice that each of the three terms on the left-hand side is nonnegative. Since $t \geq a > 0$ and $k'-d_{\mathcal C}$ is an integer, taking $\mu$ sufficiently large that $c_1\delta_L < a$ gives $k' = k = d_{\mathcal C}$. In particular, no principal standard deviation of $Q_\psi$ equals $r_\mu$. Also, since there are only finitely many nonempty sets $\mathcal C$ and the weights are fixed, $\log(W_{d_{\mathcal C}}/w_{\mathcal C})$ takes only finitely many values. So, for all sufficiently large $\mu$, this term must vanish as well, giving $w_{\mathcal C} = W_k$. We are left with
    \begin{equation}\label{eq:separated-optimal-line}
        0 \leq \ell_k(t)-f(t) \leq c_1\delta_L.
    \end{equation}

    Suppose that $k_0$ is the unique minimizer of $\ell_j(t)$ over $j \in \{0,\ldots,d_*\}$ for every $t \in \mathcal I$. By continuity of the $\ell_j$ and compactness of $\mathcal I$,
    \begin{equation*}
        \min_{t \in \mathcal I}\min_{j \neq k_0} \left\{\ell_j(t)-\ell_{k_0}(t)\right\} > 0.
    \end{equation*}
    Since $\delta_L \to 0$, \eqref{eq:separated-optimal-line} gives $k(\psi) = k_0$ for all sufficiently large $\mu$, every $t \in \mathcal I$, and every $\psi \in \mathcal M_{t/L}$. This proves (i).

    We next show that for all sufficiently large $\mu$, if $t_1,t_2 \in \mathcal I$ with $t_1 < t_2$ and $\psi_i \in \mathcal M_{t_i/L}$ for $i = 1,2$, then $k(\psi_1) \geq k(\psi_2)$. Let $\rho = a/2$ and $\mathcal J = [a-\rho,b+\rho]$, and take $\mu$ sufficiently large that $L > b+\rho$ and the preceding bounds hold on $\mathcal J$.

    Fix such $t_1,t_2$ and $\psi_1,\psi_2$. For $i = 1,2$, write $k_i = k(\psi_i)$ and define $g_i(t) = \log I(t/L,\psi_i)$ for $t \in \mathcal J$. By the same application of H\"older's inequality as in the proof of Lemma~\ref{lem:unif-lb-compact}(i) in Appendix~\ref{app:unif-lb-compact-proof}, $g_i$ is convex in $t$. Since $\psi_i$ is optimal at $t_i/L$, its associated set $\mathcal C_i$ satisfies $w_{\mathcal C_i} = W_{k_i}$ and its two counts coincide. Because $\mathcal C_i$ and both counts do not depend on $t$ for fixed $\psi_i$ and $\mu$, taking logarithms in \eqref{eq:separated-affinity-bound} gives
    \begin{equation*}
        g_i(t) \leq \log W_{k_i} - k_i t + \varepsilon_L = -\ell_{k_i}(t) + \varepsilon_L
    \end{equation*}
    for every $t \in \mathcal J$, where $\varepsilon_L = c_{\mathcal J}\delta_L$ for some $c_{\mathcal J} > 0$ independent of $\mu$, $t_1,t_2$, and $\psi_1,\psi_2$. By nonnegativity of the divergence and \eqref{eq:separated-upper-bound}, we can choose $c_{\mathcal J}$ large enough that
    \begin{equation*}
        g_i(t_i) \geq -F_{t_i/L}(\psi_i) \geq -f(t_i) - \varepsilon_L \geq -\ell_{k_i}(t_i) - \varepsilon_L.
    \end{equation*}

    For $x,y \in \mathcal J$ with $x < y$, write $S_i(x,y) = (g_i(y)-g_i(x))/(y-x)$. Since minimizing $F_{t/L}(\psi)$ is equivalent to maximizing $\log I(t/L,\psi)$, we have $g_1(t_1) \geq g_2(t_1)$ and $g_2(t_2) \geq g_1(t_2)$, so $S_1(t_1,t_2) \leq S_2(t_1,t_2)$. By convexity of $g_1$ and $g_2$ and the bounds above,
    \begin{align*}
        -k_1 - \frac{2\varepsilon_L}{\rho} &\leq S_1(t_1-\rho,t_1) \leq S_1(t_1,t_2) \\
        &\leq S_2(t_1,t_2) \leq S_2(t_2,t_2+\rho) \leq -k_2 + \frac{2\varepsilon_L}{\rho},
    \end{align*}
    where the first and last inequalities use that $\ell_{k_i}$ has slope $k_i$. Since $\rho > 0$ is fixed, $k_2-k_1 \leq 4\varepsilon_L/\rho < 1$ for all sufficiently large $\mu$, uniformly over all such $t_1,t_2$ and $\psi_1,\psi_2$. Since $k_2-k_1$ is an integer, we have $k_1 \geq k_2$.

    To complete the proof of (ii) and show (iii), we consider small and large values of $\alpha L$. In both cases, we apply \eqref{eq:separated-affinity-bound} and \eqref{eq:separated-lower-bound} at fixed values of $t$, so the constants in these bounds do not depend on the order $\alpha$ at which $\psi$ is optimal.

    Write $\mathcal C_* = \{1,\ldots,K\}$, $Q_* = Q_{\mathcal C_*}$, and $w_{\min} = \min_i w_i$. Choose $A > 0$ such that
    \begin{equation*}
        d_* A < \log\frac{1}{1-w_{\min}}.
    \end{equation*}
    Take $\mu$ sufficiently large that $L > A$, and suppose that $0 < \alpha \leq A/L$ and $\psi \in \mathcal M_\alpha$. By skew symmetry, $\psi$ also minimizes $D_{1-\alpha}(P_{\mathbf w,\mu} \| Q_\psi)$ over $\Psi$. By monotonicity of the \smash{R\'enyi} divergence in its order and \eqref{eq:submixture-kl},
    \begin{align*}
        F_{A/L}(\psi)
        &= \frac{A}{L-A} D_{1-A/L}(P_{\mathbf w,\mu} \| Q_\psi) \\
        &\leq \frac{A}{L-A} D_{1-\alpha}(P_{\mathbf w,\mu} \| Q_\psi)
        \leq \frac{A}{L-A} D_{1-\alpha}(P_{\mathbf w,\mu} \| Q_*) \\
        &\leq \frac{A}{L-A} D_{\mathrm{KL}}(P_{\mathbf w,\mu} \| Q_*)
        = d_* A + O(1/L).
    \end{align*}
    Applying \eqref{eq:separated-affinity-bound} at $t = A$ rules out $\mathcal C = \emptyset$ for sufficiently large $\mu$, since otherwise $F_{A/L}(\psi) \geq cL^3-\log K$. If $\mathcal C$ is a proper subset of $\mathcal C_*$, then $w_{\mathcal C} \leq 1-w_{\min}$, so \eqref{eq:separated-lower-bound} gives
    \begin{equation*}
        d_* A + O(1/L) \geq F_{A/L}(\psi) \geq \log\frac{1}{1-w_{\min}} - O(\delta_L),
    \end{equation*}
    which contradicts our choice of $A$ for sufficiently large $\mu$. Thus, $\mathcal C = \mathcal C_*$ and $d_* \leq k \leq k'$. Applying \eqref{eq:separated-lower-bound} again gives $(k'-d_*)A \leq O(\delta_L)$, so $k' = k = d_*$ for sufficiently large $\mu$.

    Now let $Q^0 = \mathcal N(\mu a_1,I_d)$, which belongs to our variational family for any partition $\mathcal B$. Since $p \geq w_1 p_1$,
    \begin{equation*}
        D_{\mathrm{KL}}(Q^0 \| P_{\mathbf w,\mu}) \leq \log\frac{1}{w_1} + D_{\mathrm{KL}}(Q^0 \| P_1) =: H,
    \end{equation*}
    where $H$ is independent of $\mu$ because $Q^0$ and $P_1$ have the same mean and fixed covariance matrices. Choose $B > \max\{A,H\}$ and take $\mu$ sufficiently large that $L > B$. For every $\alpha \in [B/L,1]$ and $\psi \in \mathcal M_\alpha$, monotonicity and optimality give
    \begin{equation*}
        F_{B/L}(\psi) \leq F_\alpha(\psi) \leq D_\alpha(Q^0 \| P_{\mathbf w,\mu}) \leq H.
    \end{equation*}
    As before, this rules out $\mathcal C = \emptyset$ for sufficiently large $\mu$. By \eqref{eq:separated-lower-bound} at $t = B$, we have $k'B \leq H + O(\delta_L)$. Since $B > H$, it follows that $k' = k = 0$ for sufficiently large $\mu$. This proves (iii).

    In both regimes, $k' = k$, so no principal standard deviation equals $r_\mu$. Applying the exclusion and monotonicity arguments above on $\mathcal I = [A,B]$, together with (iii) at both endpoints, proves (ii).

    We now show that there is no continuous selection of optimal parameters on $(0,1]$. Take $\mu$ sufficiently large that $L > B$ and that (ii) and the bounds in (iii) hold. Suppose for contradiction that $\alpha \mapsto \psi_\alpha$ is a continuous selection of optimal parameters on $(0,1]$. Let $s_{\max}(\psi)$ denote the largest principal standard deviation of $Q_\psi$, and notice that $\alpha \mapsto s_{\max}(\psi_\alpha)$ is continuous on $(0,1]$. Since the $a_i$ are distinct, we have $d_* \geq 1$. By (iii), $k(\psi_{A/L}) = d_* \geq 1$ and $k(\psi_1) = 0$, so $s_{\max}(\psi_{A/L}) > r_\mu \geq s_{\max}(\psi_1)$. Applying the intermediate value theorem to $\alpha \mapsto s_{\max}(\psi_\alpha)$ on $[A/L,1]$ gives some $\beta \in (A/L,1]$ such that $s_{\max}(\psi_\beta) = r_\mu$, which contradicts (ii).

    To show (iv), suppose that the lines attaining $f(t_0)$ have exactly two distinct slopes $k_1 > k_2$. Since $\ell_{k_1}(t_0) = \ell_{k_2}(t_0)$, we have
    \begin{equation}\label{eq:separated-line-difference}
        \ell_{k_1}(t)-\ell_{k_2}(t) = (k_1-k_2)(t-t_0).
    \end{equation}
    By continuity of $f$ and the $\ell_j$ and finiteness of the index set, we can choose $\epsilon \in (0,t_0)$ and $\gamma > 0$ such that $\ell_j(t)-f(t) \geq \gamma$ for every $t \in \mathcal I = [t_0-\epsilon,t_0+\epsilon]$ and $j \notin \{k_1,k_2\}$. Thus, by \eqref{eq:separated-optimal-line}, for all sufficiently large $\mu$, every $t \in \mathcal I$, and every $\psi \in \mathcal M_{t/L}$, we have $k(\psi) \in \{k_1,k_2\}$. Write
    \begin{equation*}
        \alpha_- = \frac{t_0-\epsilon}{L}, \qquad \alpha_+ = \frac{t_0+\epsilon}{L}.
    \end{equation*}
    By \eqref{eq:separated-line-difference}, the unique minimizing indices at $t_0-\epsilon$ and $t_0+\epsilon$ are $k_1$ and $k_2$, respectively. Hence, by (i), for all sufficiently large $\mu$, every $\psi \in \mathcal M_{\alpha_-}$ satisfies $k(\psi) = k_1$ and every $\psi \in \mathcal M_{\alpha_+}$ satisfies $k(\psi) = k_2$.

    Fix such a $\mu$ with $\alpha_+ < 1$. As in Appendix~\ref{app:critical-order-proof}, let
    \begin{align*}
        S &= \{\alpha \in [\alpha_-,\alpha_+] : k(\psi) = k_1 \text{ for some } \psi \in \mathcal M_\alpha\}, \\
        T &= \{\alpha \in [\alpha_-,\alpha_+] : k(\psi) = k_2 \text{ for some } \psi \in \mathcal M_\alpha\}.
    \end{align*}
    Write $s_{(1)}(\psi) \geq \cdots \geq s_{(d)}(\psi)$ for the ordered principal standard deviations of $Q_\psi$, and set $s(\psi) = s_{(k_2+1)}(\psi)$. Since the ordered eigenvalues of $C$ are continuous in $C$, $s$ is continuous in $\psi$. Moreover, by (ii), for $\alpha \in [\alpha_-,\alpha_+]$ and $\psi \in \mathcal M_\alpha$, we have $s(\psi) > r_\mu$ if $k(\psi) = k_1$ and $s(\psi) < r_\mu$ if $k(\psi) = k_2$.

    The set $\Gamma = \{(\alpha,\psi) \in [\alpha_-,\alpha_+] \times \Psi : \psi \in \mathcal M_\alpha\}$ is a closed subset of $\Gamma_{\alpha_-}$, and is therefore compact. Since $s$ is continuous, the subsets $\{(\alpha,\psi) \in \Gamma : s(\psi) \geq r_\mu\}$ and $\{(\alpha,\psi) \in \Gamma : s(\psi) \leq r_\mu\}$ are closed in $\Gamma$, hence compact. Because $S$ and $T$ are their projections onto the first coordinate, both $S$ and $T$ are compact as well. Since $S$ and $T$ are nonempty and $S \cup T = [\alpha_-,\alpha_+]$, connectedness of $[\alpha_-,\alpha_+]$ gives $S \cap T \neq \emptyset$. Choose $\alpha_c \in S \cap T$. Since $\alpha_- \notin T$ and $\alpha_+ \notin S$, we have $|\alpha_c L-t_0| < \epsilon$.

    By (ii), since $\alpha_c \in S$, every $\psi \in \mathcal M_\alpha$ with $\alpha \in [\alpha_-,\alpha_c)$ satisfies $k(\psi) \geq k_1$, so $k(\psi) = k_1$. Similarly, since $\alpha_c \in T$, every $\psi \in \mathcal M_\alpha$ with $\alpha \in (\alpha_c,\alpha_+]$ satisfies $k(\psi) = k_2$. In particular, $S \cap T = \{\alpha_c\}$.

    Suppose for contradiction that $\alpha \mapsto \psi_\alpha$ is a continuous selection of optimal parameters on some interval $\mathcal A \subseteq (0,1]$ containing $\alpha_c$ in its interior. By continuity,
    \begin{equation*}
        s(\psi_{\alpha_c}) = \lim_{\alpha \to \alpha_c^-} s(\psi_\alpha) \geq r_\mu, \qquad
        s(\psi_{\alpha_c}) = \lim_{\alpha \to \alpha_c^+} s(\psi_\alpha) \leq r_\mu.
    \end{equation*}
    Thus, $s(\psi_{\alpha_c}) = r_\mu$, which contradicts (ii).

    Finally, write $t_c = \alpha_c L$. Since $\alpha_c \in S \cap T$, there exist $\psi_1,\psi_2 \in \mathcal M_{\alpha_c}$ with $k(\psi_i) = k_i$ for $i = 1,2$. Applying \eqref{eq:separated-optimal-line} to both optimizers at $t_c \in \mathcal I$ gives
    \begin{equation*}
        0 \leq \ell_{k_i}(t_c)-f(t_c) \leq c_1\delta_L, \qquad i = 1,2.
    \end{equation*}
    Thus, by \eqref{eq:separated-line-difference},
    \begin{equation*}
        (k_1-k_2)|t_c-t_0| = |\ell_{k_1}(t_c)-\ell_{k_2}(t_c)| \leq c_1\delta_L.
    \end{equation*}
    Since $k_1-k_2 \geq 1$ and $\delta_L = (\log L)/L$, it follows that
    \begin{equation*}
        \alpha_c\log\mu = t_0 + O\left(\frac{\log\log\mu}{\log\mu}\right)
    \end{equation*}
    as $\mu \to \infty$, as required.
\end{proof}

\subsection{Proof of Corollary~\ref{thm:critical-order}}\label{app:critical-order-proof}
\begin{proof}
    Since the $a_i$ are distinct, $d_{\mathcal C} = 0$ for singletons and $1$ otherwise. The full set has weight one, so $f(t) = \min\{t,\log(1/w_*)\}$. At $t_0 = \log(1/w_*)$, the minimizing slopes are $1$ and $0$. Theorem~\ref{thm:separated-mixtures}(iv) gives coexistence at $\alpha_c$, (iii) and the stated rate. Part (ii) of the theorem excludes $s = r_\mu$. Comparing with the broad optimum at $\alpha_c$ forces $k(\psi) = 1$ for every optimum below $\alpha_c$. Similarly, comparison with the narrow optimum forces $k(\psi) = 0$ above $\alpha_c$.
\end{proof}

\paragraph{Explicit separation bounds for two components.}
For $P_{w,\mu}$, we now give sufficient conditions on $\mu$ for (i) - (iii) of Corollary~\ref{thm:critical-order} to hold. Let $V = 1 + 4w(1-w)\mu^2$ and let $\bar\alpha$ be as in \eqref{eq:alpha-bar}. We show that (i) - (iii) hold for every $\mu > 1$ such that
\begin{equation}\label{eq:explicit-separation-conditions}
\begin{gathered}
    r_\mu \geq 8, \qquad \sqrt V > r_\mu, \qquad \frac{2}{\sqrt{r_\mu}} < w, \qquad \bar\alpha < \frac{1}{2},\\
    \frac{1}{\bar\alpha}\exp\left(-\frac{\bar\alpha(1-\bar\alpha/2)(\log\mu)^4}{4}\right) < \frac{1}{2}\log\frac{1}{w}.
\end{gathered}
\end{equation}
In the proof, we also show that these conditions hold for all sufficiently large $\mu$. We use them to obtain the bounds in Table~\ref{tab:large-separation-orders}.

\begin{proof}
    Let
    \begin{align*}
        T &= \{\alpha \in (0, 1] : \exists (m, s) \in \mathcal M_\alpha \st s \leq r_\mu\},\\
        S &= \{\alpha \in (0, 1] : \exists (m, s) \in \mathcal M_\alpha \st s \geq r_\mu\}.
    \end{align*}
    By Lemma~\ref{lem:stability-minimizers}(i), $\mathcal M_\alpha \neq \emptyset$ for all $\alpha \in (0, 1]$. Thus, $S \cup T = (0, 1]$. Also, recall that $F_\alpha = \alpha H_\alpha$ for $\alpha > 0$, so $F_\alpha$ and $H_\alpha$ have the same global minimizers.

    Recall from Appendix~\ref{app:large-separation-proof} that if $s \geq 8$, then $F_{1/2}(m, s) > \log(1/w)$. Since $r_\mu \to \infty$ as $\mu \to \infty$, take $\mu$ large enough such that $r_\mu \geq 8$. Thus, for every $\alpha \in [1/2, 1]$ and every $(m, s)$ such that $s \geq r_\mu$, by monotonicity of the \smash{R\'enyi} divergence and \eqref{eq:heavy-component-bound},
    \begin{equation*}
        F_\alpha(m, s) \geq F_{1/2}(m, s) > \log(1/w) \geq F_\alpha(\mu, 1).
    \end{equation*}
    So, $S \subseteq (0, 1/2)$ and $[1/2, 1] \subseteq T$. In particular, $T$ is nonempty.

    Recall from Lemma~\ref{lem:general-small-order-minimizer} that $M = (2w - 1)\mu$ and $V = 1 + 4w(1 - w)\mu^2$. Since
    \begin{equation*}
        \frac{\sqrt V}{r_\mu} = (\log \mu)^2 \sqrt{\mu^{-2} + 4w(1 - w)} \to \infty
    \end{equation*}
    as $\mu \to \infty$, take $\mu$ large enough such that $\sqrt V > r_\mu$. Thus, by the proof of Lemma~\ref{lem:excluded-scale}, taking $r = r_\mu$, for all sufficiently small $\alpha > 0$, every $(m, s) \in \mathcal M_\alpha$ satisfies $s > r_\mu$. Notice that only (a) of Lemma~\ref{lem:excluded-scale} was used to show this. So, for all sufficiently small $\alpha > 0$, $\alpha \in S$ and $\alpha \notin T$. This implies that $S$ is nonempty and $\inf T > 0$.

    Let $\alpha_c = \inf T$. If $\alpha \in (0, \alpha_c)$, then $\alpha \notin T$, so every $(m, s) \in \mathcal M_\alpha$ satisfies $s > r_\mu$. Similarly, if $\alpha \in (\sup S, 1]$, then $\alpha \notin S$, so every $(m, s) \in \mathcal M_\alpha$ satisfies $s < r_\mu$. Thus, to show (i), it suffices to show that $\alpha_c = \sup S$.

    Suppose $\sup S < \alpha_c$. Pick $\alpha$ such that $\sup S < \alpha < \alpha_c$, so $\alpha \notin S$ and $\alpha \notin T$. However, $\alpha \in (0, 1)$, which contradicts $S \cup T = (0, 1]$. Thus, $\alpha_c \leq \sup S$.

    To show the reverse inequality, we first obtain bounds on $h(\alpha, \psi)$ depending on whether $s \leq r_\mu$ or $s \geq r_\mu$. Recall from Appendix~\ref{app:unif-lb-compact-proof} that for every $\psi \in \Psi$, $h(\alpha, \psi) = \log I(\alpha, \psi)$ is convex in $\alpha$ on $[0, 1]$ and $h(0, \psi) = h(1, \psi) = 0$.

    Fix $\alpha \in (0, 1)$ and let $\psi = (m, s) \in \Psi$. First suppose that $s \leq r_\mu$. Following the proof in Appendix~\ref{app:large-separation-proof}, with $\alpha$ and $s$ in place of $\bar\alpha$ and $8$, respectively, we have
    \begin{align*}
        I(\alpha, \psi)
        &\leq w^{1 - \alpha} \sum_{a \in \{\pm\mu\}} \int q_\psi(x)^\alpha \varphi(x - a)^{1 - \alpha} \, dx\\
        &\leq \frac{w^{1 - \alpha}s^{1 - \alpha}}{\sqrt{\alpha + (1 - \alpha)s^2}}
        \left(1 + \exp\left(-\frac{\alpha(1 - \alpha)\mu^2}{2(\alpha + (1 - \alpha)s^2)}\right)\right).
    \end{align*}
    By the weighted AM-GM inequality and since $s \leq r_\mu$ and $r_\mu \geq 8$,
    \begin{equation*}
        s^{2(1 - \alpha)} \leq \alpha + (1 - \alpha)s^2 \leq r_\mu^2.
    \end{equation*}
    Thus,
    \begin{align*}
        I(\alpha, \psi)
        &\leq w^{1 - \alpha}\left(1 + \exp\left(-\frac{\alpha(1 - \alpha)\mu^2}{2r_\mu^2}\right)\right)\\
        &= w^{1 - \alpha}\left(1 + \exp\left(-\frac{\alpha(1 - \alpha)(\log \mu)^4}{2}\right)\right).
    \end{align*}
    Taking logarithms and using $\log(1 + x) \leq x$ for $x \geq 0$ gives
    \begin{equation*}
        h(\alpha, \psi) \leq (1 - \alpha) \log w + \exp\left(-\frac{\alpha(1 - \alpha)(\log \mu)^4}{2}\right).
    \end{equation*}

    Now suppose that $s \geq r_\mu$. Again following Appendix~\ref{app:large-separation-proof}, retaining the coefficients $w^{1 - \alpha}$ and $(1 - w)^{1 - \alpha}$ and bounding both exponential terms by one gives
    \begin{align*}
        I(\alpha, \psi)
        &\leq \left(w^{1 - \alpha} + (1 - w)^{1 - \alpha}\right)
        \frac{s^{1 - \alpha}}{\sqrt{\alpha + (1 - \alpha)s^2}}\\
        &\leq \left(w^{1 - \alpha} + (1 - w)^{1 - \alpha}\right)
        \frac{s^{-\alpha}}{\sqrt{1 - \alpha}}\\
        &\leq \left(w^{1 - \alpha} + (1 - w)^{1 - \alpha}\right)
        \frac{r_\mu^{-\alpha}}{\sqrt{1 - \alpha}}.
    \end{align*}
    Since $x \mapsto x^{1 - \alpha}$ is concave, by Jensen's inequality,
    \begin{equation*}
        \frac{w^{1 - \alpha} + (1 - w)^{1 - \alpha}}{2}
        \leq \left(\frac{w + 1 - w}{2}\right)^{1 - \alpha}
        = 2^{\alpha - 1},
    \end{equation*}
    so
    \begin{equation*}
        I(\alpha, \psi) \leq \frac{(r_\mu/2)^{-\alpha}}{\sqrt{1 - \alpha}}.
    \end{equation*}
    Taking logarithms gives
    \begin{equation*}
        h(\alpha, \psi) \leq -\alpha \log(r_\mu/2) - \frac 12 \log(1 - \alpha).
    \end{equation*}

    On the other hand, suppose $\psi \in \mathcal M_\alpha$. Since $F_\alpha(\psi) = h(\alpha, \psi)/(\alpha - 1)$ and $\alpha - 1 < 0$, by optimality and \eqref{eq:heavy-component-bound},
    \begin{equation*}
        h(\alpha, \psi) \geq h(\alpha, (\mu, 1)) \geq (1 - \alpha) \log w.
    \end{equation*}
    Similarly, by optimality and the argument in Appendix~\ref{app:single-order-exclusion-proof}, using skew symmetry, monotonicity of the \smash{R\'enyi} divergence and \eqref{eq:moment-matching-bound},
    \begin{equation*}
        h(\alpha, \psi) \geq h(\alpha, (M, \sqrt V))
        = -\alpha D_{1 - \alpha}(P_{w,\mu} \| Q_{M, \sqrt V})
        \geq -\frac{\alpha}{2} \log V.
    \end{equation*}
    Recall from \eqref{eq:alpha-bar} that
    \begin{equation*}
        (1 - \bar\alpha) \log w = -\frac{\bar\alpha}{2} \log V.
    \end{equation*}
    Since $(1 - \alpha) \log w$ is increasing in $\alpha$ and $-\frac{\alpha}{2} \log V$ is decreasing in $\alpha$, we have
    \begin{equation*}
        h(\alpha, \psi) \geq \max\left\{(1 - \alpha) \log w, -\frac{\alpha}{2} \log V\right\}
        \geq (1 - \bar\alpha) \log w.
    \end{equation*}

    We now want to show that $T \subseteq (\bar\alpha/2, 1]$. First, fix any $\psi = (m, s)$ such that $s \leq r_\mu$. Taking $\alpha = \bar\alpha/2$ in the upper bound on $h(\alpha, \psi)$ gives
    \begin{equation*}
        h(\bar\alpha/2, \psi) \leq (1 - \bar\alpha/2) \log w
        + \exp\left(-\frac{\bar\alpha(1 - \bar\alpha/2)(\log \mu)^4}{4}\right).
    \end{equation*}
    To show that the right-hand side is less than $(1 - \bar\alpha) \log w$, it suffices to show that
    \begin{equation*}
        \frac{1}{\bar\alpha} \exp\left(-\frac{\bar\alpha(1 - \bar\alpha/2)(\log \mu)^4}{4}\right)
        < \frac 12 \log(1/w).
    \end{equation*}
    Since $V = 1 + 4w(1 - w)\mu^2$,
    \begin{equation*}
        \frac{\log V}{2 \log \mu}
        = 1 + \frac{\log(\mu^{-2} + 4w(1 - w))}{2 \log \mu} \to 1
    \end{equation*}
    as $\mu \to \infty$, so by \eqref{eq:alpha-bar},
    \begin{equation*}
        \bar\alpha \log \mu \to \log(1/w) > 0.
    \end{equation*}
    In particular, $\bar\alpha \to 0$ as $\mu \to \infty$. Since $\exp(x) \geq x$ for $x > 0$,
    \begin{equation*}
        \frac{1}{\bar\alpha} \exp\left(-\frac{\bar\alpha(1 - \bar\alpha/2)(\log \mu)^4}{4}\right)
        \leq \frac{4}{\bar\alpha^2(1 - \bar\alpha/2)(\log \mu)^4} \to 0.
    \end{equation*}
    Thus, for all sufficiently large $\mu$ and every $\psi = (m, s)$ such that $s \leq r_\mu$,
    \begin{equation*}
        h(\bar\alpha/2, \psi) < (1 - \bar\alpha) \log w.
    \end{equation*}

    Similarly, if $s \geq r_\mu$, taking $\alpha = 1/2$ in the corresponding upper bound on $h(\alpha, \psi)$ gives
    \begin{equation*}
        h(1/2, \psi) \leq \log\left(\frac{2}{\sqrt{r_\mu}}\right).
    \end{equation*}
    Since $r_\mu \to \infty$, take $\mu$ large enough such that $2/\sqrt{r_\mu} < w$, so
    \begin{equation*}
        h(1/2, \psi) < \log w.
    \end{equation*}

    Since $w$ is fixed, we can choose some $\mu_0 > 1$, depending only on $w$, such that all the conditions on $\mu$ above hold for every $\mu \geq \mu_0$. Moreover, since $\bar\alpha \to 0$ as $\mu \to \infty$, we can take $\mu_0$ large enough such that $\bar\alpha < 1/2$ for every $\mu \geq \mu_0$.

    Now fix $\mu \geq \mu_0$. Suppose $\alpha \in T$ and $\alpha \leq \bar\alpha/2$. Let $\psi = (m, s) \in \mathcal M_\alpha$ be such that $s \leq r_\mu$. Since $h(0, \psi) = 0$, by convexity,
    \begin{align*}
        h(\alpha, \psi) \leq \frac{2\alpha}{\bar\alpha} h(\bar\alpha/2, \psi) < \frac{2\alpha}{\bar\alpha}(1 - \bar\alpha) \log w = -\alpha \log V,
    \end{align*}
    where the last equality follows from \eqref{eq:alpha-bar}. However, since $\psi \in \mathcal M_\alpha$,
    \begin{equation*}
        h(\alpha, \psi) \geq -\frac{\alpha}{2} \log V > -\alpha \log V,
    \end{equation*}
    which is a contradiction. Thus, $T \subseteq (\bar\alpha/2, 1]$.

    Suppose then that $\alpha_c < \sup S$. Since $\alpha_c = \inf T$, we can pick $\alpha_1 \in T$ such that $\alpha_1 < \sup S$, and then $\alpha_2 \in S$ such that $\alpha_1 < \alpha_2$. Since $T \subseteq (\bar\alpha/2, 1]$ and $S \subseteq (0, 1/2)$,
    \begin{equation*}
        \bar\alpha/2 < \alpha_1 < \alpha_2 < 1/2.
    \end{equation*}
    By definition of $T$ and $S$, we can pick $\psi_1 = (m_1, s_1) \in \mathcal M_{\alpha_1}$ such that $s_1 \leq r_\mu$ and $\psi_2 = (m_2, s_2) \in \mathcal M_{\alpha_2}$ such that $s_2 \geq r_\mu$. By optimality,
    \begin{equation*}
        h(\alpha_1, \psi_1) \geq h(\alpha_1, \psi_2), \qquad
        h(\alpha_2, \psi_2) \geq h(\alpha_2, \psi_1).
    \end{equation*}

    Since $s_1 \leq r_\mu$ and $\psi_1 \in \mathcal M_{\alpha_1}$,
    \begin{equation*}
        h(\bar\alpha/2, \psi_1) < (1 - \bar\alpha) \log w \leq h(\alpha_1, \psi_1).
    \end{equation*}
    Since $\bar\alpha/2 < \alpha_1 < \alpha_2$, by convexity,
    \begin{equation*}
        0 < \frac{h(\alpha_1, \psi_1) - h(\bar\alpha/2, \psi_1)}{\alpha_1 - \bar\alpha/2}
        \leq \frac{h(\alpha_2, \psi_1) - h(\alpha_1, \psi_1)}{\alpha_2 - \alpha_1},
    \end{equation*}
    so $h(\alpha_1, \psi_1) < h(\alpha_2, \psi_1)$.

    Similarly, since $s_2 \geq r_\mu$ and $\psi_2 \in \mathcal M_{\alpha_2}$,
    \begin{equation*}
        h(1/2, \psi_2) < \log w < (1 - \alpha_2) \log w \leq h(\alpha_2, \psi_2).
    \end{equation*}
    Since $\alpha_1 < \alpha_2 < 1/2$, by convexity,
    \begin{equation*}
        \frac{h(\alpha_2, \psi_2) - h(\alpha_1, \psi_2)}{\alpha_2 - \alpha_1}
        \leq \frac{h(1/2, \psi_2) - h(\alpha_2, \psi_2)}{1/2 - \alpha_2} < 0,
    \end{equation*}
    so $h(\alpha_2, \psi_2) < h(\alpha_1, \psi_2)$.

    Combining these inequalities gives
    \begin{align*}
        h(\alpha_2, \psi_2)
        &< h(\alpha_1, \psi_2)
        \leq h(\alpha_1, \psi_1)\\
        &< h(\alpha_2, \psi_1)
        \leq h(\alpha_2, \psi_2),
    \end{align*}
    which is a contradiction. Thus, $\alpha_c = \inf T = \sup S$, so
    \begin{equation*}
        0 < \bar\alpha/2 \leq \alpha_c \leq 1/2 < 1.
    \end{equation*}
    This proves (i).

    To show (ii), we first verify (c) of Lemma~\ref{lem:excluded-scale} with $r = r_\mu$. By Lemma~\ref{lem:single-order-exclusion}, it suffices to show that
    \begin{equation*}
        F_{\bar\alpha}(m, r_\mu) > \log(1/w)
    \end{equation*}
    for every $m \in \mathbb R$. Since $\bar\alpha - 1 < 0$, this is equivalent to showing that
    \begin{equation*}
        h(\bar\alpha, (m, r_\mu)) < (1 - \bar\alpha) \log w.
    \end{equation*}

    Fix any $m \in \mathbb R$. Since both upper bounds from (i) hold when $s = r_\mu$, we have
    \begin{equation*}
        h(\bar\alpha/2, (m, r_\mu)) < (1 - \bar\alpha) \log w
    \end{equation*}
    and
    \begin{equation*}
        h(1/2, (m, r_\mu)) < \log w < (1 - \bar\alpha) \log w.
    \end{equation*}
    Thus, since $\bar\alpha/2 < \bar\alpha < 1/2$, by convexity,
    \begin{align*}
        h(\bar\alpha, (m, r_\mu)) \leq \max\{h(\bar\alpha/2, (m, r_\mu)), h(1/2, (m, r_\mu))\}< (1 - \bar\alpha) \log w.
    \end{align*}
    Thus, by Lemma~\ref{lem:single-order-exclusion}, $(m, r_\mu) \notin \mathcal M_\alpha$ for every $\alpha \in (0, 1]$. Since $m$ was arbitrary, this shows (c) of Lemma~\ref{lem:excluded-scale} with $r = r_\mu$.

    Recall from (i) that $\sqrt V > r_\mu$ and that $1 \notin S$, so every $(m, s) \in \mathcal M_1$ satisfies $s < r_\mu$. Thus, (a) and (b) of Lemma~\ref{lem:excluded-scale} hold as well. By Lemma~\ref{lem:excluded-scale}, there exists some $\alpha \in (0, 1)$ such that $\mathcal M_\alpha$ contains both a point $(m, s)$ with $s > r_\mu$ and a point $(m', s')$ with $s' < r_\mu$.

    By definition of $S$ and $T$, $\alpha \in S \cap T$, so
    \begin{equation*}
        \inf T \leq \alpha \leq \sup S.
    \end{equation*}
    Since $\inf T = \sup S = \alpha_c$ by (i), we have $\alpha = \alpha_c$. Moreover, no $(m, s) \in \mathcal M_{\alpha_c}$ satisfies $s = r_\mu$, which proves (ii).

    To show (iii), let $\mathcal A \subseteq (0, 1]$ be any interval containing $\alpha_c$ in its interior. Suppose there exists a continuous selection of optimal parameters on $\mathcal A$. By Definition~\ref{def:continuous-selection}, there exists a continuous map $\alpha \mapsto (m_\alpha, s_\alpha)$ such that $(m_\alpha, s_\alpha) \in \mathcal M_\alpha$ for every $\alpha \in \mathcal A$. In particular, $\alpha \mapsto s_\alpha$ is continuous on $\mathcal A$.

    Since $\alpha_c$ is in the interior of $\mathcal A$, by (i) and continuity,
    \begin{equation*}
        s_{\alpha_c} = \lim_{\alpha \to \alpha_c^-} s_\alpha \geq r_\mu, \qquad
        s_{\alpha_c} = \lim_{\alpha \to \alpha_c^+} s_\alpha \leq r_\mu.
    \end{equation*}
    Thus, $s_{\alpha_c} = r_\mu$, so $(m_{\alpha_c}, r_\mu) \in \mathcal M_{\alpha_c}$, which contradicts (ii). This proves (iii).
\end{proof}

\subsection{Proof of Theorem~\ref{thm:imbalanced-continuity}}\label{app:imbalanced-continuity-proof}
\begin{proof}
    Let $\mu = 3$ and $1 - 10^{-5} \leq w < 1$. Write $p = p_{w,3}$ for the density of $P_{w,3}$, so that
    \begin{equation*}
        p(x) = w\varphi(x-3) + (1-w)\varphi(x+3),
    \end{equation*}
    where $\varphi$ denotes the standard Gaussian density. In particular, $q_{3,1}(x) = \varphi(x-3)$.

    To show (i), fix $\alpha \in (0, 1]$. Lemmas~\ref{lem:kl-endpoints}, \ref{lem:unif-lb-compact} and~\ref{lem:stability-minimizers} hold for $P_{w,3}$. Thus, $\mathcal M_\alpha$ is nonempty. Moreover, as in Appendix~\ref{app:main-theorem-symmetric-proof}, since $\Psi$ is open and $F_\alpha$ is continuously differentiable on $\Psi$, every $(m,s) \in \mathcal M_\alpha$ is a joint stationary point of $F_\alpha$.

    Throughout the proof of (i), write $\tau = s^2$ for the variance of $Q_{m,s}$ and let
    \begin{equation*}
        B = \{(m,\tau) \in \R \times (0, \infty) : |m - 3| \leq 0.05, \ 0.9 \leq \tau \leq 1.1\}.
    \end{equation*}
    We first show that every $(m,s) \in \mathcal M_\alpha$ satisfies $(m,s^2) \in B$. It then suffices to show that there is at most one joint stationary point $(m,s)$ of $F_\alpha$ with $(m,s^2) \in B$.

    \medskip
    \noindent\textit{Step 1.} We first obtain an upper bound on $H_\alpha(3,1)$. By convexity of the KL divergence in its first argument,
    \begin{equation*}
        D_{\mathrm{KL}}(P_{w,3} \| Q_{3,1}) \leq (1-w)D_{\mathrm{KL}}(Q_{-3,1} \| Q_{3,1}) = 18(1-w).
    \end{equation*}
    By \eqref{eq:heavy-component-bound} with $\mu = 3$, and since $\log t \leq t - 1$ for every $t > 0$, we also have
    \begin{equation*}
        D_{\mathrm{KL}}(Q_{3,1} \| P_{w,3}) = F_1(3,1) \leq \log(1/w) \leq \frac{1-w}{w} \leq 2(1-w).
    \end{equation*}
    For $\alpha \in (0, 1/2]$, by the skew symmetry of the \smash{R\'enyi} divergence and its monotonicity in the divergence order,
    \begin{equation*}
        H_\alpha(3,1) = \frac{D_{1-\alpha}(P_{w,3} \| Q_{3,1})}{1-\alpha} \leq 2D_{\mathrm{KL}}(P_{w,3} \| Q_{3,1}) \leq 36(1-w).
    \end{equation*}
    For $\alpha \in (1/2, 1]$, monotonicity in the divergence order gives
    \begin{equation*}
        H_\alpha(3,1) = \frac{F_\alpha(3,1)}{\alpha} \leq 2F_1(3,1) \leq 4(1-w).
    \end{equation*}
    Thus, $H_\alpha(3,1) \leq 36(1-w)$ for every $\alpha \in (0, 1]$.

    Now let $(m,s) \in \mathcal M_\alpha$ and write $q = q_{m,s}$. By Lemma~\ref{lem:unif-lb-compact}(i) and the definition of $\mathcal M_\alpha$,
    \begin{equation*}
        D_{1/2}(Q_{m,s} \| P_{w,3}) \leq H_\alpha(m,s) \leq H_\alpha(3,1) \leq 36(1-w).
    \end{equation*}
    For a square-integrable function $h$ on $\R$, write $\|h\|_2 = (\int h(x)^2\,dx)^{1/2}$. Let $f$ and $g$ be two strictly positive probability densities. Since $1 - t \leq -\log t$ for every $t > 0$, we have
    \begin{equation*}
        \|\sqrt f - \sqrt g\|_2^2 = 2 - 2\int \sqrt{f(x)g(x)}\,dx \leq -2\log\int \sqrt{f(x)g(x)}\,dx.
    \end{equation*}
    The right-hand side is the \smash{R\'enyi} divergence of order $1/2$ between the corresponding distributions. Taking $f = q$ and $g = p$ gives $\|\sqrt q - \sqrt p\|_2 \leq 6\sqrt{1-w}$. Moreover, since $(\sqrt a - \sqrt b)^2 \leq |a-b|$ for $a,b \geq 0$ and $p(x) - q_{3,1}(x) = (1-w)(\varphi(x+3) - \varphi(x-3))$, we have
    \begin{equation*}
        \|\sqrt p - \sqrt{q_{3,1}}\|_2^2 \leq \int |p(x) - q_{3,1}(x)|\,dx \leq 2(1-w).
    \end{equation*}
    Thus, by the triangle inequality,
    \begin{equation*}
        \|\sqrt q - \sqrt{q_{3,1}}\|_2 \leq \|\sqrt q - \sqrt p\|_2 + \|\sqrt p - \sqrt{q_{3,1}}\|_2 \leq (6 + \sqrt 2)\sqrt{1-w}.
    \end{equation*}
    Since $(6 + \sqrt 2)^2 < 55$ and $1-w \leq 10^{-5}$, it follows that
    \begin{equation*}
        \int \sqrt{q(x)q_{3,1}(x)}\,dx = 1 - \frac{1}{2}\|\sqrt q - \sqrt{q_{3,1}}\|_2^2 \geq 1 - 2.75 \times 10^{-4}.
    \end{equation*}
    Using $-\log(1-t) \leq t/(1-t)$ for $t \in [0, 1)$, we obtain
    \begin{equation*}
        D_{1/2}(Q_{m,s} \| Q_{3,1}) \leq -2\log(1 - 2.75 \times 10^{-4}) < 5.6 \times 10^{-4}.
    \end{equation*}

    By the formula for the Hellinger affinity between two Gaussians in Appendix~\ref{app:unif-lb-compact-proof},
    \begin{equation*}
        D_{1/2}(Q_{m,s} \| Q_{3,1}) = \log\frac{1+\tau}{2\sqrt \tau} + \frac{(m-3)^2}{2(1+\tau)}.
    \end{equation*}
    Notice that both terms are nonnegative since $(1+\tau)/2 \geq \sqrt \tau$. The derivative of the first term with respect to $\tau$ is $(\tau-1)/(2\tau(1+\tau))$, so this term is decreasing for $0 < \tau < 1$ and increasing for $\tau > 1$. At both $\tau = 0.9$ and $\tau = 1.1$, the first term exceeds $10^{-3}$. Thus, $0.9 < \tau < 1.1$. The second term then gives
    \begin{equation*}
        (m-3)^2 < 2(1+\tau) \times 5.6 \times 10^{-4} < 2.5 \times 10^{-3},
    \end{equation*}
    so $|m - 3| < 0.05$. Hence, $(m,s^2) \in B$.

    \medskip
    \noindent\textit{Step 2.} We now derive two equations satisfied by every joint stationary point of $F_\alpha$. Let
    \begin{equation*}
        \gamma(x) = \frac{(1-w)\varphi(x+3)}{p(x)}.
    \end{equation*}
    For $X \sim P_{w,3}$, $\gamma(x)$ is the conditional probability that $X$ was drawn from the $\mathcal N(-3, 1)$ component given that $X = x$. Since $w\varphi(x-3)/p(x) = 1 - \gamma(x)$, we have
    \begin{equation*}
        (\log p)'(x) = -(x-3)(1-\gamma(x)) - (x+3)\gamma(x) = 3 - x - 6\gamma(x).
    \end{equation*}

    Let $(m,s)$ be a joint stationary point of $F_\alpha$. As in the proof of Lemma~\ref{lem:stationary-curvature}, let $R$ be the distribution with density
    \begin{equation*}
        r(x) = \frac{q_{m,s}(x)^\alpha p(x)^{1-\alpha}}{I(\alpha,(m,s))}, \qquad I(\alpha,(m,s)) = \int q_{m,s}(x)^\alpha p(x)^{1-\alpha}\,dx.
    \end{equation*}
    For $\alpha \in (0, 1)$, Appendix~\ref{app:stationary-curvature-proof} gives $\E_R[X] = m$ and $\E_R[(X-m)^2] = s^2$. For $\alpha = 1$, both equalities hold since $R = Q_{m,s}$. We claim that
    \begin{equation}\label{eq:imbalanced-score-identities}
        \E_R[(\log p)'(X)] = 0, \qquad \E_R[(X-m)(\log p)'(X)] = -1.
    \end{equation}

    First, suppose that $\alpha \in (0, 1)$. Differentiating $r$ gives
    \begin{equation*}
        r'(x) = r(x)\left(-\frac{\alpha(x-m)}{s^2} + (1-\alpha)(\log p)'(x)\right).
    \end{equation*}
    Since $p$ is a mixture of two Gaussian densities and $q_{m,s}$ is Gaussian, both $r(x)$ and $(x-m)r(x)$ tend to zero as $|x| \to \infty$. Thus, integrating by parts gives
    \begin{equation*}
        \int r'(x)\,dx = 0, \qquad \int (x-m)r'(x)\,dx = -\int r(x)\,dx = -1.
    \end{equation*}
    Substituting the expression for $r'(x)$ and using $\E_R[X-m] = 0$ and $\E_R[(X-m)^2] = s^2$, we obtain
    \begin{equation*}
        (1-\alpha)\E_R[(\log p)'(X)] = 0, \qquad -\alpha + (1-\alpha)\E_R[(X-m)(\log p)'(X)] = -1.
    \end{equation*}
    Since $\alpha < 1$, this gives \eqref{eq:imbalanced-score-identities}.

    Now suppose that $\alpha = 1$ and write $X = m + sZ$, where $Z \sim \mathcal N(0, 1)$. As in Appendix~\ref{app:stationary-curvature-proof},
    \begin{equation*}
        F_1(m,s) = -\log(s\sqrt{2\pi e}) - \E[\log p(m+sZ)].
    \end{equation*}
    Since $0 \leq \gamma(x) \leq 1$, we have $|(\log p)'(x)| \leq |x| + 3$. Thus, differentiating under the expectation gives
    \begin{equation*}
        \partial_m F_1(m,s) = -\E[(\log p)'(X)], \qquad \partial_s F_1(m,s) = -\frac{1}{s} - \E[Z(\log p)'(X)].
    \end{equation*}
    Both partial derivatives equal zero by stationarity. Multiplying the second equality by $s$ and using $sZ = X-m$ gives \eqref{eq:imbalanced-score-identities} for $\alpha = 1$ as well.

    Finally, since $\E_R[X-m] = 0$, we have $\E_R[(X-m)(X-3)] = \E_R[(X-m)^2] = s^2$. Substituting $(\log p)'(x) = 3 - x - 6\gamma(x)$ into \eqref{eq:imbalanced-score-identities} gives
    \begin{equation}\label{eq:imbalanced-fixed-point}
        m = 3 - 6\E_R[\gamma(X)], \qquad s^2 = 1 - 6\E_R[(X-m)\gamma(X)].
    \end{equation}

    \medskip
    \noindent\textit{Step 3.} We now bound the expectations that arise when differentiating the right-hand sides of \eqref{eq:imbalanced-fixed-point} with respect to $m$ and $\tau$. Let $(m,\tau) \in B$, write $\psi = (m,\sqrt \tau)$ and $q = q_{m,\sqrt \tau}$, and let $R$ be as in Step 2 with $s = \sqrt \tau$. The following bounds hold for every $(m,\tau) \in B$, whether or not $\psi$ is a joint stationary point of $F_\alpha$.

    We first show that
    \begin{equation}\label{eq:imbalanced-I-bound}
        I(\alpha,\psi) \geq 0.99.
    \end{equation}
    For $\alpha = 1$, we have $I(1,\psi) = 1$. For $\alpha \in (0, 1)$, since $p(x) \geq wq_{3,1}(x)$ for every $x \in \R$ and $w^{1-\alpha} \geq w$, applying Jensen's inequality to the exponential function gives
    \begin{equation*}
        I(\alpha,\psi) \geq w\int q_{3,1}(x)\left(\frac{q(x)}{q_{3,1}(x)}\right)^\alpha\,dx \geq w\exp\left(-\alpha D_{\mathrm{KL}}(Q_{3,1} \| Q_\psi)\right).
    \end{equation*}
    Since $Q_\psi = \mathcal N(m,\tau)$, we have
    \begin{equation*}
        D_{\mathrm{KL}}(Q_{3,1} \| Q_\psi) = \frac{1}{2}\left(\log \tau + \frac{1+(m-3)^2}{\tau} - 1\right).
    \end{equation*}
    For fixed $m$, the derivative with respect to $\tau$ is $(\tau - 1 - (m-3)^2)/(2\tau^2)$. Thus, the maximum over $\tau \in [0.9, 1.1]$ is attained at either $\tau = 0.9$ or $\tau = 1.1$. Since $(m-3)^2 \leq 0.0025$, the KL divergence is less than $0.005$ at both endpoints. Hence,
    \begin{equation*}
        I(\alpha,\psi) \geq (1 - 10^{-5})e^{-0.005} > 0.99.
    \end{equation*}

    We next show that
    \begin{equation}\label{eq:imbalanced-gamma-bound}
        \E_R[|X-m|^k\gamma(X)] \leq 10^{-4} \cdot 8^k, \qquad k \in \{0, 1, 2, 3\}.
    \end{equation}
    Notice that $z^\alpha \leq 1 + z$ for every $z \geq 0$. Since $p(x) \geq w\varphi(x-3)$ and $\varphi(x+3)/\varphi(x-3) = e^{-6x}$, we have
    \begin{equation*}
        \gamma(x)q(x)^\alpha p(x)^{1-\alpha} = (1-w)\varphi(x+3)\left(\frac{q(x)}{p(x)}\right)^\alpha \leq (1-w)\varphi(x+3) + \frac{1-w}{w}q(x)e^{-6x}.
    \end{equation*}
    Completing the square gives
    \begin{equation*}
        q(x)e^{-6x} = e^{-6m+18\tau}q_{m-6\tau,\sqrt \tau}(x).
    \end{equation*}
    Substituting this expression into the preceding inequality, we multiply both sides by $|x-m|^k$ and integrate. Dividing by $I(\alpha,\psi)$ and applying \eqref{eq:imbalanced-I-bound} gives
    \begin{equation*}
        \E_R[|X-m|^k\gamma(X)] \leq \frac{1-w}{0.99}\left(\E_{Q_{-3,1}}[|X-m|^k] + \frac{e^{-6m+18\tau}}{w}\E_{Q_{m-6\tau,\sqrt \tau}}[|X-m|^k]\right).
    \end{equation*}
    Since $(m,\tau) \in B$, we have $-6m + 18\tau = -6(m-3) + 18(\tau-1) \leq 2.1$, so $e^{-6m+18\tau} < 8.2$.

    We now bound the two expectations on the right-hand side. Let $Z \sim \mathcal N(0, 1)$, so that $(\E[|Z|^3])^{1/3} = (2\sqrt{2/\pi})^{1/3} < 1.17$. If $X \sim Q_{-3,1}$, we can write $X-m = -3-m+Z$. Thus, by Minkowski's inequality,
    \begin{equation*}
        \left(\E_{Q_{-3,1}}[|X-m|^3]\right)^{1/3} \leq |3+m| + \left(\E[|Z|^3]\right)^{1/3} < 6.05 + 1.17 < 8.
    \end{equation*}
    Similarly, if $X \sim Q_{m-6\tau,\sqrt \tau}$, we can write $X-m = -6\tau + \sqrt \tau Z$, so
    \begin{equation*}
        \left(\E_{Q_{m-6\tau,\sqrt \tau}}[|X-m|^3]\right)^{1/3} \leq 6\tau + \sqrt \tau\left(\E[|Z|^3]\right)^{1/3} < 6.6 + \sqrt{1.1} \times 1.17 < 8.
    \end{equation*}
    By Lyapunov's inequality, $(\E[|X-m|^k])^{1/k} \leq (\E[|X-m|^3])^{1/3}$ for $k \in \{1, 2, 3\}$. Thus, under either distribution, $\E[|X-m|^k] \leq 8^k$ for $k \in \{1, 2, 3\}$. For $k = 0$, both expectations equal one. Hence,
    \begin{equation*}
        \E_R[|X-m|^k\gamma(X)] \leq \frac{1-w}{0.99}\left(1 + \frac{8.2}{w}\right)8^k \leq 9.3(1-w)8^k \leq 10^{-4} \cdot 8^k,
    \end{equation*}
    as required.

    Finally, we show that
    \begin{equation}\label{eq:imbalanced-moment-bound}
        \E_R[|X-m|^j] \leq 2, \qquad j \in \{1, 2\}.
    \end{equation}
    Suppose first that $\alpha \in (0, 1)$. By the weighted arithmetic-geometric mean inequality,
    \begin{equation*}
        q(x)^\alpha p(x)^{1-\alpha} \leq \alpha q(x) + (1-\alpha)p(x), \qquad x \in \R.
    \end{equation*}
    Thus, by \eqref{eq:imbalanced-I-bound},
    \begin{equation*}
        \E_R[(X-m)^2] \leq \frac{\alpha \tau + (1-\alpha)\E_{P_{w,3}}[(X-m)^2]}{0.99}.
    \end{equation*}
    Since $|m - 3| \leq 0.05$ and $1-w \leq 10^{-5}$, we have
    \begin{equation*}
        \E_{P_{w,3}}[(X-m)^2] = w(1+(3-m)^2) + (1-w)(1+(3+m)^2) \leq 1.0025 + 10^{-5} \times 37.61 < 1.1.
    \end{equation*}
    Since $\tau \leq 1.1$, it follows that $\E_R[(X-m)^2] \leq 1.1/0.99 < 2$. For $\alpha = 1$, we have $R = Q_{m,\sqrt \tau}$, so $\E_R[(X-m)^2] = \tau \leq 1.1$. In both cases, by the Cauchy-Schwarz inequality, $\E_R[|X-m|] \leq (\E_R[(X-m)^2])^{1/2} < 2$, which gives \eqref{eq:imbalanced-moment-bound}.

    \medskip
    \noindent\textit{Step 4.} We now show that \eqref{eq:imbalanced-fixed-point} has at most one solution with $(m,s^2) \in B$. For $(m,\tau) \in B$, let $R$ be as in Step 3 and define
    \begin{equation*}
        T_1(m,\tau) = 3 - 6\E_R[\gamma(X)], \qquad T_2(m,\tau) = 1 - 6\E_R[(X-m)\gamma(X)].
    \end{equation*}
    By Step 2, if $(m,s)$ is a joint stationary point of $F_\alpha$ with $(m,s^2) \in B$, then $T_1(m,s^2) = m$ and $T_2(m,s^2) = s^2$.

    Notice that $R$ depends on both $m$ and $\tau$ through $q_{m,\sqrt \tau}$ and the normalizing constant $I(\alpha,\psi)$. We have
    \begin{equation*}
        \partial_m \log q_{m,\sqrt \tau}(x) = \frac{x-m}{\tau}, \qquad \partial_\tau \log q_{m,\sqrt \tau}(x) = \frac{(x-m)^2 - \tau}{2\tau^2}.
    \end{equation*}
    Let $f(x;m,\tau)$ be either $\gamma(x)$ or $(x-m)\gamma(x)$. Since $0 \leq \gamma(x) \leq 1$, both $f$ and its first partial derivatives in $(m,\tau)$ are bounded in absolute value by a polynomial in $|x|$ on any compact neighbourhood of $B$ in $\R \times (0, \infty)$. Thus, as in Appendix~\ref{app:kl-endpoints-proof}, we can differentiate under the integral. Write $f(X) = f(X;m,\tau)$. Applying the quotient rule gives
    \begin{equation*}
        \partial_m \E_R[f(X)] = \E_R[\partial_m f(X)] + \frac{\alpha}{\tau}\Cov_R(f(X), X-m)
    \end{equation*}
    and
    \begin{equation*}
        \partial_\tau \E_R[f(X)] = \E_R[\partial_\tau f(X)] + \frac{\alpha}{2\tau^2}\Cov_R(f(X), (X-m)^2).
    \end{equation*}
    Applying these identities to $T_1$ and $T_2$, we obtain
    \begin{align*}
        \partial_m T_1 &= -\frac{6\alpha}{\tau}\Cov_R(\gamma(X), X-m),\\
        \partial_\tau T_1 &= -\frac{3\alpha}{\tau^2}\Cov_R(\gamma(X), (X-m)^2),\\
        \partial_m T_2 &= 6\E_R[\gamma(X)] - \frac{6\alpha}{\tau}\Cov_R((X-m)\gamma(X), X-m),\\
        \partial_\tau T_2 &= -\frac{3\alpha}{\tau^2}\Cov_R((X-m)\gamma(X), (X-m)^2).
    \end{align*}
    To bound each covariance, we use $|\Cov_R(f,g)| \leq \E_R[|fg|] + \E_R[|f|]\E_R[|g|]$. For example, by \eqref{eq:imbalanced-gamma-bound} and \eqref{eq:imbalanced-moment-bound},
    \begin{equation*}
        |\Cov_R((X-m)\gamma(X), (X-m)^2)| \leq (8^3 + 8 \cdot 2) \times 10^{-4}.
    \end{equation*}
    Applying the same argument to the remaining covariances and using $\alpha \leq 1$, $\tau \geq 0.9$ and $\tau^2 \geq 0.81$, we have
    \begin{equation*}
        |\partial_m T_1| \leq \frac{6}{0.9}(8+2) \times 10^{-4} < 0.007, \qquad |\partial_\tau T_1| \leq \frac{3}{0.81}(64+2) \times 10^{-4} < 0.025.
    \end{equation*}
    Similarly, for $T_2$, we have
    \begin{equation*}
        |\partial_m T_2| \leq 6 \times 10^{-4} + \frac{6}{0.9}(64+16) \times 10^{-4} < 0.055, \qquad |\partial_\tau T_2| \leq \frac{3}{0.81}(512+16) \times 10^{-4} < 0.2.
    \end{equation*}
    Thus, for every $(m,\tau) \in B$ and $j \in \{1, 2\}$,
    \begin{equation*}
        |\partial_m T_j(m,\tau)| + |\partial_\tau T_j(m,\tau)| < 0.3.
    \end{equation*}

    Now suppose that $(m_1,\tau_1), (m_2,\tau_2) \in B$ satisfy $T_1(m_i,\tau_i) = m_i$ and $T_2(m_i,\tau_i) = \tau_i$ for $i \in \{1, 2\}$. Let
    \begin{equation*}
        d = \max\{|m_1 - m_2|, |\tau_1 - \tau_2|\}.
    \end{equation*}
    Since $B$ is convex, the line segment joining $(m_1,\tau_1)$ and $(m_2,\tau_2)$ lies entirely in $B$. Fix $j \in \{1, 2\}$ and apply the mean value theorem to the function
    \begin{equation*}
        t \mapsto T_j((1-t)m_2 + tm_1, (1-t)\tau_2 + t\tau_1), \qquad t \in [0, 1].
    \end{equation*}
    There exists some $(\tilde m,\tilde \tau)$ on this line segment such that
    \begin{equation*}
        T_j(m_1,\tau_1) - T_j(m_2,\tau_2) = \partial_m T_j(\tilde m,\tilde \tau)(m_1-m_2) + \partial_\tau T_j(\tilde m,\tilde \tau)(\tau_1-\tau_2).
    \end{equation*}
    Thus, by the definition of $d$,
    \begin{equation*}
        |T_j(m_1,\tau_1) - T_j(m_2,\tau_2)| \leq \left(|\partial_m T_j(\tilde m,\tilde \tau)| + |\partial_\tau T_j(\tilde m,\tilde \tau)|\right)d \leq 0.3d.
    \end{equation*}
    Taking $j = 1$ and $j = 2$ gives $|m_1 - m_2| \leq 0.3d$ and $|\tau_1 - \tau_2| \leq 0.3d$, respectively. Hence, $d \leq 0.3d$, so $d = 0$ and $(m_1,\tau_1) = (m_2,\tau_2)$.

    By Steps 1 and 2, every $(m,s) \in \mathcal M_\alpha$ satisfies $(m,s^2) \in B$ and \eqref{eq:imbalanced-fixed-point}. By Step 4, any two global minimizers must therefore have the same mean and variance. Since $s > 0$, they also have the same standard deviation. Thus, $\mathcal M_\alpha$ contains at most one point. By Lemma~\ref{lem:stability-minimizers}(i), $\mathcal M_\alpha$ is nonempty, so $\mathcal M_\alpha = \{\psi_\alpha\}$ for some $\psi_\alpha \in \Psi$. Since $\alpha \in (0, 1]$ was arbitrary, this proves (i).

    \medskip
    \noindent To show (ii), fix $\alpha_0 \in (0, 1]$ and let $U \subseteq \Psi$ be any open set containing $\psi_{\alpha_0}$. Since $\mathcal M_{\alpha_0} = \{\psi_{\alpha_0}\} \subseteq U$, Lemma~\ref{lem:stability-minimizers}(iii) gives some $\delta > 0$ such that
    \begin{equation*}
        \mathcal M_\alpha \subseteq U \qquad \text{whenever } \alpha \in (0, 1] \text{ and } |\alpha - \alpha_0| < \delta.
    \end{equation*}
    By (i), $\mathcal M_\alpha = \{\psi_\alpha\}$, so $\psi_\alpha \in U$ for every such $\alpha$. Thus, $\alpha \mapsto \psi_\alpha$ is continuous at $\alpha_0$. Since $\alpha_0$ was arbitrary, the map is continuous on $(0, 1]$. Moreover, by (i), every selection of optimal parameters must equal $\psi_\alpha$ at each $\alpha \in (0, 1]$, so this is the unique continuous selection on $(0, 1]$.

    \medskip
    \noindent Finally, to show (iii), let $w = 1 - 10^{-5}$. Differentiating $p$ gives
    \begin{equation*}
        p'(x) = -w(x-3)\varphi(x-3) - (1-w)(x+3)\varphi(x+3).
    \end{equation*}
    Notice that $p'(-3) = 6w\varphi(6) > 0$ and $p'(4) = -w\varphi(1) - 7(1-w)\varphi(7) < 0$. At $x = -2.5$, we have
    \begin{equation*}
        p'(-2.5) = 5.5w\varphi(5.5) - 0.5(1-w)\varphi(0.5).
    \end{equation*}
    Since $\varphi(5.5)/\varphi(0.5) = e^{-15}$, we have $p'(-2.5) < 0$ if and only if $(1-w)/w > 11e^{-15}$. This holds since $(1-w)/w > 10^{-5}$ and $11e^{-15} < 4 \times 10^{-6}$. Moreover, since $5(1-w) < w$ and $\varphi(5) < \varphi(1)$,
    \begin{equation*}
        p'(2) = w\varphi(1) - 5(1-w)\varphi(5) > 0.
    \end{equation*}
    Since $p'(-3) > 0$ and $p'(-2.5) < 0$, the maximum of $p$ on $[-3, -2.5]$ cannot be attained at either endpoint. Thus, $p$ has a local maximum in $(-3, -2.5)$. Applying the same argument on $[2, 4]$ gives a second local maximum in $(2, 4)$. Similarly, since $p'(-2.5) < 0$ and $p'(2) > 0$, $p$ has a local minimum in $(-2.5, 2)$.

    It remains to show that $p$ has no other local maxima. Notice that $p'(x) > 0$ for $x \leq -3$ and $p'(x) < 0$ for $x \geq 3$, so every stationary point of $p$ lies in $(-3, 3)$. For $x \in (-3, 3)$, we have $p'(x) = 0$ if and only if
    \begin{equation*}
        w(3-x)\varphi(x-3) = (1-w)(3+x)\varphi(x+3).
    \end{equation*}
    Since both sides are strictly positive, taking logarithms and using $(x+3)^2 - (x-3)^2 = 12x$ gives
    \begin{equation*}
        \log\frac{3+x}{3-x} = 6x + \log\frac{w}{1-w}.
    \end{equation*}
    Let $g(x) = \log((3+x)/(3-x)) - 6x - \log(w/(1-w))$ for $x \in (-3, 3)$. Then
    \begin{equation*}
        g'(x) = \frac{6}{9-x^2} - 6,
    \end{equation*}
    which equals zero only at $x = \pm\sqrt 8$. If $g$ had four distinct zeros in $(-3, 3)$, Rolle's theorem would give at least three distinct zeros of $g'$, a contradiction. Thus, $p$ has at most three stationary points. Since we have already shown that $p$ has two local maxima and a local minimum in three disjoint intervals, $p$ has exactly two local maxima, as required.
\end{proof}

\section{Proofs in Section~\ref{sec:amortization}}\label{app:amortization-proofs}
\subsection{Proof of Lemma~\ref{lem:barrier}}\label{app:barrier-proof}
\begin{lemma}\label{lem:barrier}
    Fix $\mu > 0$ and consider either $P_{w,\mu}$ with $w \in [1/2,1)$ or $P_{\mathbf w,\mu}$ as in Section~\ref{sec:separated-mixtures}, with the corresponding variational family. Let $\delta \in (0,1)$, let $g : \Psi \to \R$ be continuous and let $t \in \R$. Suppose that the following hold.
    \begin{enumerate}
        \item[(a)] Either $g(\psi) < t$ for every $\psi \in \mathcal M_\delta$ and $g(\psi) > t$ for every $\psi \in \mathcal M_1$, or both inequalities hold in the reverse direction.
        \item[(b)] For every $\alpha \in [\delta, 1]$ and every $\psi \in \mathcal M_\alpha$, $g(\psi) \neq t$.
    \end{enumerate}
    Then, there exists $\eta > 0$ such that every continuous function $f : [\delta, 1] \to \Psi$ satisfies
    \begin{equation*}
        \max_{\alpha \in [\delta, 1]} \mathfrak G_{\mathrm{amort}}^\alpha(f) \geq \eta.
    \end{equation*}
\end{lemma}

\begin{proof}
    Recall from Appendix~\ref{app:separated-mixtures-proof} that $(\alpha,\psi) \mapsto F_\alpha(\psi)$ is continuous on $(0,1] \times \Psi$ and that the sublevel sets of $F_\delta$ are compact. Notice that $P_{w,\mu}$ is a special case with $a_1 = 1$ and $a_2 = -1$. Both properties still hold when we parameterize the approximating Gaussian by $(m,s)$, since the map $(m,s) \mapsto (m,s^2)$ and its inverse are continuous for $s > 0$.

    Suppose that $g(\psi) < t$ for every $\psi \in \mathcal M_\delta$ and $g(\psi) > t$ for every $\psi \in \mathcal M_1$. If the inequalities in (a) hold in the reverse direction, we can replace $g$ and $t$ by $-g$ and $-t$, respectively, without affecting (b).

    Fix some $\bar\psi \in \Psi$ and let
    \begin{equation*}
        \mathcal K = \{\psi \in \Psi : F_\delta(\psi) \leq F_1(\bar\psi) + 1\}.
    \end{equation*}
    By monotonicity of the \smash{R\'enyi} divergence in its order, $\bar\psi \in \mathcal K$ and, for every $\alpha \in [\delta,1]$ and $\psi \notin \mathcal K$,
    \begin{equation*}
        F_\alpha(\psi) \geq F_\delta(\psi) > F_1(\bar\psi) + 1 \geq F_\alpha(\bar\psi) + 1.
    \end{equation*}
    Thus, $\emptyset \neq \mathcal M_\alpha \subseteq \mathcal K$ for every $\alpha \in [\delta,1]$. Moreover, since $\mathcal K$ is compact and $F_\alpha(\psi)$ is jointly continuous in $(\alpha,\psi)$, the map
    \begin{equation*}
        \alpha \mapsto \min_{\psi \in \Psi} F_\alpha(\psi) = \min_{\psi \in \mathcal K} F_\alpha(\psi)
    \end{equation*}
    is continuous on $[\delta,1]$ by Berge's maximum theorem \citep{bergeTopologicalSpaces1963}.

    For $\alpha \in [\delta,1]$ and $\psi \in \Psi$, let
    \begin{equation*}
        \Delta_\alpha(\psi) = F_\alpha(\psi) - \min_{\tilde\psi \in \Psi} F_\alpha(\tilde\psi).
    \end{equation*}
    Then, $(\alpha,\psi) \mapsto \Delta_\alpha(\psi)$ is continuous and $\Delta_\alpha(\psi) \geq 0$, with equality if and only if $\psi \in \mathcal M_\alpha$. Notice that $\mathfrak G_{\mathrm{amort}}^\alpha(f) = \Delta_\alpha(f(\alpha))$. Also, by the inequality above, for every $\alpha \in [\delta,1]$ and $\psi \notin \mathcal K$,
    \begin{equation}\label{eq:barrier-outside-compact}
        \Delta_\alpha(\psi) \geq F_\alpha(\psi) - F_\alpha(\bar\psi) > 1.
    \end{equation}

    Now let
    \begin{equation*}
        S_\delta = \{\psi \in \Psi : g(\psi) \geq t\}, \qquad S_1 = \{\psi \in \Psi : g(\psi) \leq t\}, \qquad L_t = \{\psi \in \Psi : g(\psi) = t\},
    \end{equation*}
    and define
    \begin{equation*}
        S = (\{\delta\} \times S_\delta) \cup (\{1\} \times S_1) \cup ([\delta, 1] \times L_t).
    \end{equation*}
    We claim that $\Delta_\alpha(\psi) > 0$ for every $(\alpha,\psi) \in S$. By (a), every $\psi \in \mathcal M_\delta$ satisfies $g(\psi) < t$, so $\mathcal M_\delta \cap S_\delta = \emptyset$. Similarly, every $\psi \in \mathcal M_1$ satisfies $g(\psi) > t$, so $\mathcal M_1 \cap S_1 = \emptyset$. Finally, by (b), $\mathcal M_\alpha \cap L_t = \emptyset$ for every $\alpha \in [\delta, 1]$. Thus, if $(\alpha,\psi) \in S$, then $\psi \notin \mathcal M_\alpha$, which proves the claim.

    Since $g$ is continuous, $S_\delta$, $S_1$ and $L_t$ are closed in $\Psi$. Thus, $S$ is closed in $[\delta, 1] \times \Psi$, so $S \cap ([\delta, 1] \times \mathcal K)$ is compact. To see that this set is nonempty, choose some $\psi_1 \in \mathcal M_1$. We have $\psi_1 \in \mathcal K$, and by (a), $g(\psi_1) > t$, so $\psi_1 \in S_\delta$. Hence,
    \begin{equation*}
        (\delta,\psi_1) \in S \cap ([\delta, 1] \times \mathcal K).
    \end{equation*}
    Since $(\alpha,\psi) \mapsto \Delta_\alpha(\psi)$ is continuous and strictly positive on this nonempty compact set, the extreme value theorem gives
    \begin{equation*}
        \eta_{\mathcal K} \coloneqq \min_{(\alpha,\psi) \in S \cap ([\delta, 1] \times \mathcal K)} \Delta_\alpha(\psi) > 0.
    \end{equation*}
    Combining this with \eqref{eq:barrier-outside-compact}, we obtain
    \begin{equation*}
        \eta \coloneqq \inf_{(\alpha,\psi) \in S} \Delta_\alpha(\psi) \geq \min\{1, \eta_{\mathcal K}\} > 0.
    \end{equation*}
    Notice that $\eta$ does not depend on $f$. By the definition of $S$, we have
    \begin{equation}\label{eq:barrier-start}
        \Delta_\delta(\psi) \geq \eta \qquad \text{for every } \psi \in \Psi \text{ with } g(\psi) \geq t
    \end{equation}
    and
    \begin{equation}\label{eq:barrier-end}
        \Delta_1(\psi) \geq \eta \qquad \text{for every } \psi \in \Psi \text{ with } g(\psi) \leq t.
    \end{equation}
    Moreover, for every $\alpha \in [\delta, 1]$,
    \begin{equation}\label{eq:barrier-level-set}
        \Delta_\alpha(\psi) \geq \eta \qquad \text{for every } \psi \in \Psi \text{ with } g(\psi) = t.
    \end{equation}

    Now let $f : [\delta, 1] \to \Psi$ be continuous. Since $\alpha \mapsto \Delta_\alpha(f(\alpha))$ is continuous on $[\delta, 1]$, the amortization gap of $f$ attains its maximum on this interval. If $g(f(\delta)) \geq t$, then \eqref{eq:barrier-start} gives $\mathfrak G_{\mathrm{amort}}^\delta(f) \geq \eta$. Similarly, if $g(f(1)) \leq t$, then \eqref{eq:barrier-end} gives $\mathfrak G_{\mathrm{amort}}^1(f) \geq \eta$.

    If neither inequality holds, then
    \begin{equation*}
        g(f(\delta)) < t < g(f(1)).
    \end{equation*}
    Since $\alpha \mapsto g(f(\alpha))$ is continuous on $[\delta, 1]$, the intermediate value theorem gives some $\beta \in (\delta, 1)$ such that $g(f(\beta)) = t$. Thus, by \eqref{eq:barrier-level-set},
    \begin{equation*}
        \mathfrak G_{\mathrm{amort}}^\beta(f) = \Delta_\beta(f(\beta)) \geq \eta.
    \end{equation*}
    In all three cases,
    \begin{equation*}
        \max_{\alpha \in [\delta, 1]} \mathfrak G_{\mathrm{amort}}^\alpha(f) \geq \eta,
    \end{equation*}
    as required.
\end{proof}

\subsection{Proof of Theorem~\ref{cor:amortization-gap}}\label{app:amortization-gap-proof}
\begin{proof}
    In both parts, we apply Lemma~\ref{lem:barrier} on an interval $[\delta, 1]$ for some $\delta \in (0, 1)$. Notice that if $f : (0, 1] \to \Psi$ is continuous, then its restriction to $[\delta, 1]$ is also continuous. Moreover, for each $\alpha \in [\delta, 1]$, $\mathfrak G_{\mathrm{amort}}^\alpha(f)$ depends on $f$ only through $f(\alpha)$. Thus, if the conditions of Lemma~\ref{lem:barrier} hold, there exists $\eta > 0$ such that every continuous $f : (0, 1] \to \Psi$ satisfies
    \begin{equation*}
        \sup_{\alpha \in (0, 1]} \mathfrak G_{\mathrm{amort}}^\alpha(f) \geq \max_{\alpha \in [\delta, 1]} \mathfrak G_{\mathrm{amort}}^\alpha(f) \geq \eta.
    \end{equation*}
    Thus, in each case, it suffices to choose $\delta$, $g$ and $t$ independently of $f$ and verify (a) and (b) of Lemma~\ref{lem:barrier}.

    To show (i), let $w = 1/2$ and $\mu \geq 3$. By Theorem~\ref{thm:main-symmetric}(i), there exists $\delta > 0$ such that
    \begin{equation*}
        \mathcal M_\alpha = \{(0,s_\alpha)\} \qquad \text{for every } \alpha \in (0, \delta].
    \end{equation*}
    By part (iii) of the same theorem, $\delta < \alpha_c < 1$, so $\delta \in (0, 1)$.

    We first claim that there exists some $\kappa > 0$ such that for every $\alpha \in [\delta, 1]$ and every $(m,s) \in \mathcal M_\alpha$,
    \begin{equation*}
        m = 0 \qquad \text{or} \qquad |m| \geq \kappa.
    \end{equation*}
    Suppose for contradiction that no such $\kappa$ exists. Then, for each $n \geq 1$, there exist $\alpha_n \in [\delta, 1]$ and $(m_n,s_n) \in \mathcal M_{\alpha_n}$ such that
    \begin{equation*}
        0 < |m_n| < \frac{1}{n}.
    \end{equation*}
    Since $(\alpha_n,(m_n,s_n)) \in \Gamma$ for every $n$ and $\Gamma$ is compact by Lemma~\ref{lem:stability-minimizers}(i), there exists a subsequence such that
    \begin{equation*}
        (\alpha_{n_k},(m_{n_k},s_{n_k})) \to (\alpha_*,(m_*,s_*)) \in \Gamma.
    \end{equation*}
    Since $[\delta, 1]$ is closed, $\alpha_* \in [\delta, 1]$, so $\alpha_* \geq \delta > 0$. Moreover, $m_* = 0$ since $|m_n| < 1/n$, and $s_* > 0$ since $(m_*,s_*) \in \Psi$.

    As in Appendix~\ref{app:main-theorem-symmetric-proof}, since $\Psi$ is open and $F_{\alpha_{n_k}}$ is continuously differentiable, each global minimizer $(m_{n_k},s_{n_k})$ is a joint stationary point of $F_{\alpha_{n_k}}$. By construction, $m_{n_k} \neq 0$ for every $k$, and
    \begin{equation*}
        \alpha_{n_k} \to \alpha_* \in (0, 1], \qquad (m_{n_k},s_{n_k}) \to (0,s_*),
    \end{equation*}
    which contradicts Lemma~\ref{lem:no-merging}. This proves the claim.

    Now let
    \begin{equation*}
        g(m,s) = |m|, \qquad t = \frac{\kappa}{2}.
    \end{equation*}
    Notice that $g$ is continuous on $\Psi$. Since $\mathcal M_\delta = \{(0,s_\delta)\}$, the only point in $\mathcal M_\delta$ satisfies $g(0,s_\delta) = 0 < t$. By Theorem~\ref{thm:main-symmetric}(ii), every $(m,s) \in \mathcal M_1$ satisfies $m \neq 0$. Applying the claim with $\alpha = 1$ gives
    \begin{equation*}
        g(m,s) = |m| \geq \kappa > t \qquad \text{for every } (m,s) \in \mathcal M_1.
    \end{equation*}
    This verifies (a) of Lemma~\ref{lem:barrier}. To verify (b), let $\alpha \in [\delta, 1]$ and $(m,s) \in \mathcal M_\alpha$. By the claim, either $|m| = 0$ or $|m| \geq \kappa$, so $g(m,s) \neq \kappa/2$ in either case. Thus, Lemma~\ref{lem:barrier} applies. Since $\delta$ and $\kappa$ depend only on $\mu$, we can choose $\eta$ depending only on $\mu$ as well. This proves (i).

    To show (ii), let $A$ and $B$ be as in Theorem~\ref{thm:separated-mixtures}(iii). Take $\mu$ sufficiently large that parts (ii) and (iii) of that theorem hold and $\log\mu > B$. Let
    \begin{equation*}
        \delta = \frac{A}{\log\mu}, \qquad g(m,C) = \sqrt{\lambda_{\max}(C)}, \qquad t = r_\mu.
    \end{equation*}
    Then, $\delta \in (0,1)$ and $g$ is continuous since the largest eigenvalue of $C$ is continuous in $C$.

    Since the $a_i$ are distinct, at least two of them differ on some block, so $d_* \geq 1$. By Theorem~\ref{thm:separated-mixtures}(iii), every $\psi \in \mathcal M_\delta$ satisfies $k(\psi) = d_*$, so $g(\psi) > r_\mu$. On the other hand, every $\psi \in \mathcal M_1$ satisfies $k(\psi) = 0$, so $g(\psi) \leq r_\mu$. By part (ii) of the same theorem, no optimal Gaussian has a principal standard deviation equal to $r_\mu$ at any order. Thus, $g(\psi) < r_\mu$ for every $\psi \in \mathcal M_1$, and both (a) and (b) of Lemma~\ref{lem:barrier} hold. Applying the lemma gives (ii), as required.
\end{proof}

\subsection{Neural Network Approximation for Sufficiently Imbalanced Mixtures}\label{app:neural-approximation}
Suppose that $\mu = 3$ and $1 - 10^{-5} \leq w < 1$. By Theorem~\ref{thm:imbalanced-continuity} and Lemma~\ref{lem:general-small-order-minimizer}, the map $\alpha \mapsto \psi_\alpha = (m_\alpha, s_\alpha)$ is continuous on $(0, 1]$ and can be extended continuously to $[0, 1]$. We can therefore apply the universal approximation theorem \citep{cybenkoApproximationSuperpositionsSigmoidal1989, hornikApproximationCapabilitiesMultilayer1991} to each coordinate of $\psi_\alpha$ to obtain a sequence of feedforward neural networks $(f_{\phi_n})_{n=1}^\infty$, each with a single hidden layer, a continuous sigmoidal activation function and linear outputs, such that $\sup_{\alpha \in [0, 1]} \|f_{\phi_n}(\alpha) - \psi_\alpha\| \to 0$.

Now, since $s_\alpha$ is continuous and strictly positive on $[0, 1]$, we have $\min_{\alpha \in [0, 1]} s_\alpha > 0$. Together with uniform convergence, this implies that there exists a compact set $K \subseteq \Psi$ such that $\psi_\alpha, f_{\phi_n}(\alpha) \in K$ for all $\alpha \in [0, 1]$ and all sufficiently large $n$. Moreover, by Lemma~\ref{lem:kl-endpoints}(i), the map $(\alpha,\psi) \mapsto \alpha H_\alpha(\psi)$ is uniformly continuous on $[0, 1] \times K$. Since $F_\alpha = \alpha H_\alpha$ and $\psi_\alpha \in \mathcal M_\alpha$ for each $\alpha \in (0, 1]$, it follows that $\sup_{\alpha \in (0, 1]} \mathfrak G_{\mathrm{amort}}^\alpha(f_{\phi_n}) \to 0$. Hence, under the conditions of Theorem~\ref{thm:imbalanced-continuity}, we can make the worst-case amortization gap arbitrarily small.

\section{Additional Numerical Details and Results}\label{app:numerical-methods}

\subsection{Objective Evaluation}

To evaluate $H_\alpha$, we divide the range of integration into subintervals and use Gauss-Legendre quadrature on each one. We choose the endpoints using the means and standard deviations of the mixture components, the approximating Gaussian and the Gaussian product terms in the integrand. We extend the range of integration to 12 standard deviations on either side of the corresponding means. We also account for the point at which the two weighted component densities are equal.

We use the log-sum-exp formula to compute the log density of the mixture. For $\alpha \leq 0.01$ or $\alpha \geq 0.99$, we rewrite the expressions using \texttt{expm1} and \texttt{log1p} to reduce cancellation.

At $\alpha = 0$, we compute the forward KL divergence by evaluating the Gaussian cross-entropy analytically and the entropy of $P_{w,\mu}$ by quadrature. By Lemma~\ref{lem:general-small-order-minimizer}, the minimizer is the Gaussian with mean and standard deviation
\begin{equation*}
    M=(2w-1)\mu, \qquad \sqrt V=\sqrt{1+4w(1-w)\mu^2},
\end{equation*}
respectively. At $\alpha = 1$, we evaluate the reverse KL divergence directly. To compute the gradient and Hessian of $H_\alpha$, we differentiate analytically and evaluate the resulting integrals by quadrature.

As a check, we also evaluate the objective by adaptive quadrature, including the integrals over both infinite tails.

\subsection{Optimization and Branch Tracking}

We minimize $H_\alpha$ over the unconstrained parameters $(m/s_0,\log s)$, where
\begin{equation*}
    s_0=\sqrt{1+4w(1-w)\mu^2}
\end{equation*}
is the standard deviation of $P_{w,\mu}$.

At each order, we initialize the optimization at the moment-matching Gaussian and at each of the two components. We also use five equally spaced means in $[-\mu,\mu]$ and pair each with every standard deviation in $\{0.7,1,s_0,1.5s_0\}$.

We use BFGS with the analytic gradient, a gradient tolerance of $10^{-8}$ and at most 120 iterations. We then refine each candidate by solving for a zero of the gradient using the analytic Hessian and a tolerance of $10^{-10}$. As we increase the number of quadrature nodes, we check the agreement of the objective values, the norm of the gradient and the eigenvalues of the Hessian. If two solutions agree to numerical precision in $(m/s_0,\log s)$, we keep only one.

After searching independently at each order, we make up to three forward and backward passes over the grid in $\alpha$. At each step, we initialize at the minima found at previous orders and at the points obtained by secant extrapolation. To follow a branch of local minima, we match the solutions at neighbouring orders by minimum-cost assignment in $(m/s_0,\log s)$.

For the 66 targets in Section~\ref{sec:solution-paths}, we start with 201 equally spaced orders in $[0,1]$. We refine this grid up to three times by adding midpoints wherever two minima have similar objective values, the fitted parameters change considerably, the curvature is small or the set of identified branches changes.

Suppose that two local minima appear to exchange optimality. We estimate $\alpha_c$ by applying Brent's method to the difference between their objective values. At the estimated crossing, we refine both minima and search for others. We check that the difference changes sign and repeat the calculation independently using adaptive quadrature.

To check whether we missed any local minima, we also evaluate $H_\alpha$ on a two-dimensional grid at $\alpha = 0$, $\alpha = 1$ and every twentieth order on the initial grid. We use the local minima on this grid as additional initializations. We repeat this search at candidate crossings and for selected targets.

\subsection{Numerical Validation}

We check our implementation using the exact minimizer at $\alpha = 0$, the symmetry under reflection, independent quadrature and finite differences. Lemma~\ref{lem:stationary-curvature} gives a further check on both the stationary points and the Hessians we compute.

In particular, at any stationary point of $H_\alpha$ in $(m,s)$ with $\alpha > 0$, we have
\begin{equation*}
    s^2\frac{\partial^2 H_\alpha}{\partial m^2}=1.
\end{equation*}
We compute the left-hand side using both the analytic second derivative and a finite-difference approximation and check how close each value is to $1$.

For the 66 targets in Section~\ref{sec:solution-paths}, we identified 23,256 local minima over 13,832 combinations of $(w,\mu,\alpha)$. Table~\ref{tab:numerical-validation} gives the largest discrepancy for each check.

\begin{table}[ht]
    \caption{Maximum absolute discrepancies for the experiments in Section~\ref{sec:solution-paths}.}
    \label{tab:numerical-validation}
    \begin{center}
    \begin{tabular}{lc}
        \toprule
        Diagnostic & Maximum discrepancy \\
        \midrule
        Independent quadrature agreement
            & $5.60\times10^{-14}$ \\
        Scaled gradient norm
            & $5.24\times10^{-8}$ \\
        Analytic curvature identity residual
            & $5.18\times10^{-8}$ \\
        Finite-difference curvature identity residual
            & $3.41\times10^{-8}$ \\
        Critical order agreement across runs
            & $3.71\times10^{-14}$ \\
        \bottomrule
    \end{tabular}
    \end{center}
\end{table}

We checked the scaled gradient norm and the curvature identity at all 23,256 minima using the analytic derivatives. At 1,067 stationary points, we also evaluated the objective independently by adaptive quadrature and checked the curvature identity using finite differences.

For $\mu = 3$ and $w \in \{0.5,0.8\}$, we repeated the search using different grids in $\alpha$ and different search settings. The resulting estimates of $\alpha_c$ agreed to within $3.71 \times 10^{-14}$.

These checks do not give uniform error bounds or establish that we found a global minimum at each order. For example, the optimization can fail to converge, or none of the initializations may lie in the basin of attraction of a local minimum. Even if we find all the minima at each order on the grid, we can miss a branch or a crossing between two neighbouring orders. Thus, the absence of a detected discontinuity does not establish continuity.

\subsection{Additional Variational Solution Paths}
\label{app:additional-solution-paths}

\begin{figure}[p]
    \centering
    \includegraphics[width=\linewidth]{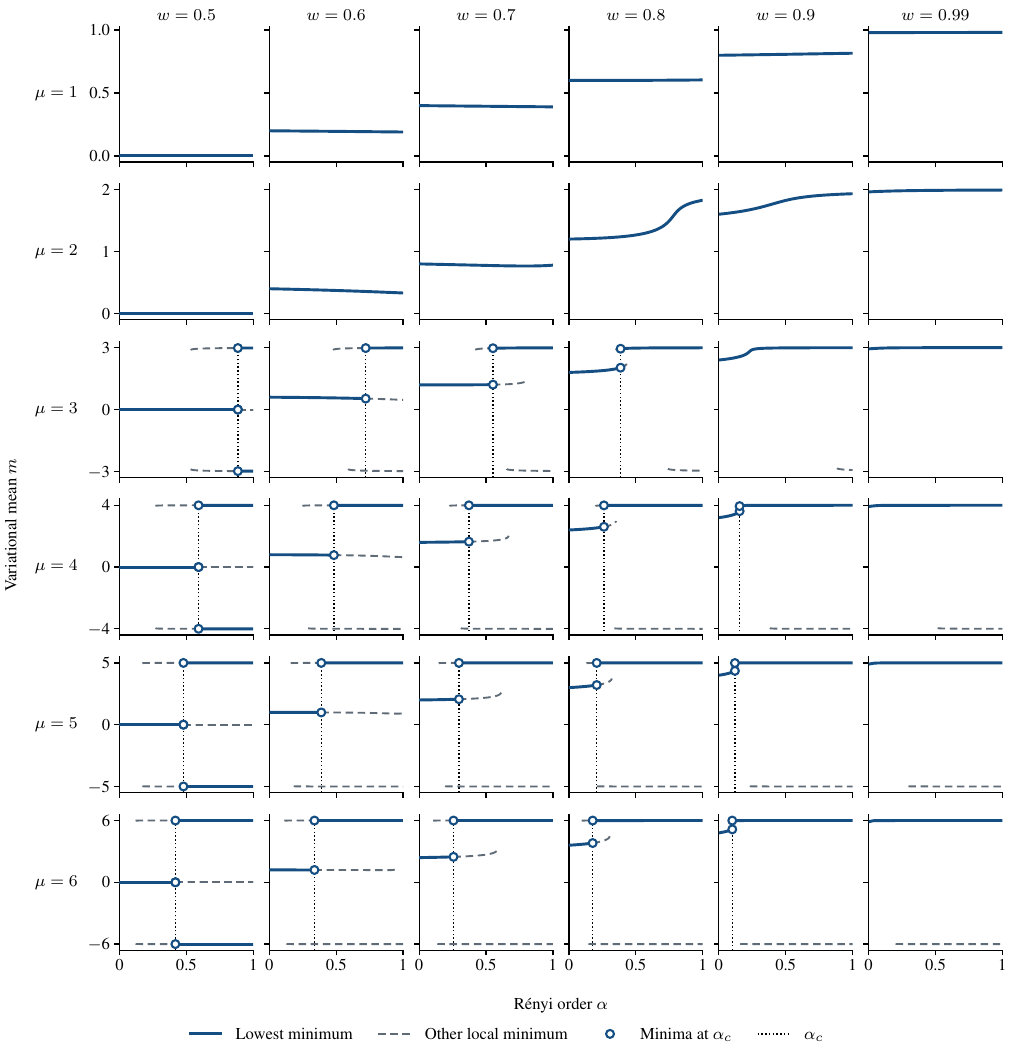}
    \caption{Fitted means as a function of $\alpha$ for fixed $\mu$ (rows) and $w$ (columns). Solid blue lines show the lowest identified minima and dashed grey lines show the other local minima. The vertical dotted lines indicate the estimated critical orders and the open circles show the competing minima at these orders. For $w = 1/2$, we show both members of each pair of reflected minima we identified. At $\alpha = 0$, we minimize the forward KL divergence.}
    \label{fig:appendix-means}
\end{figure}

\begin{figure}[p]
    \centering
    \includegraphics[width=\linewidth]{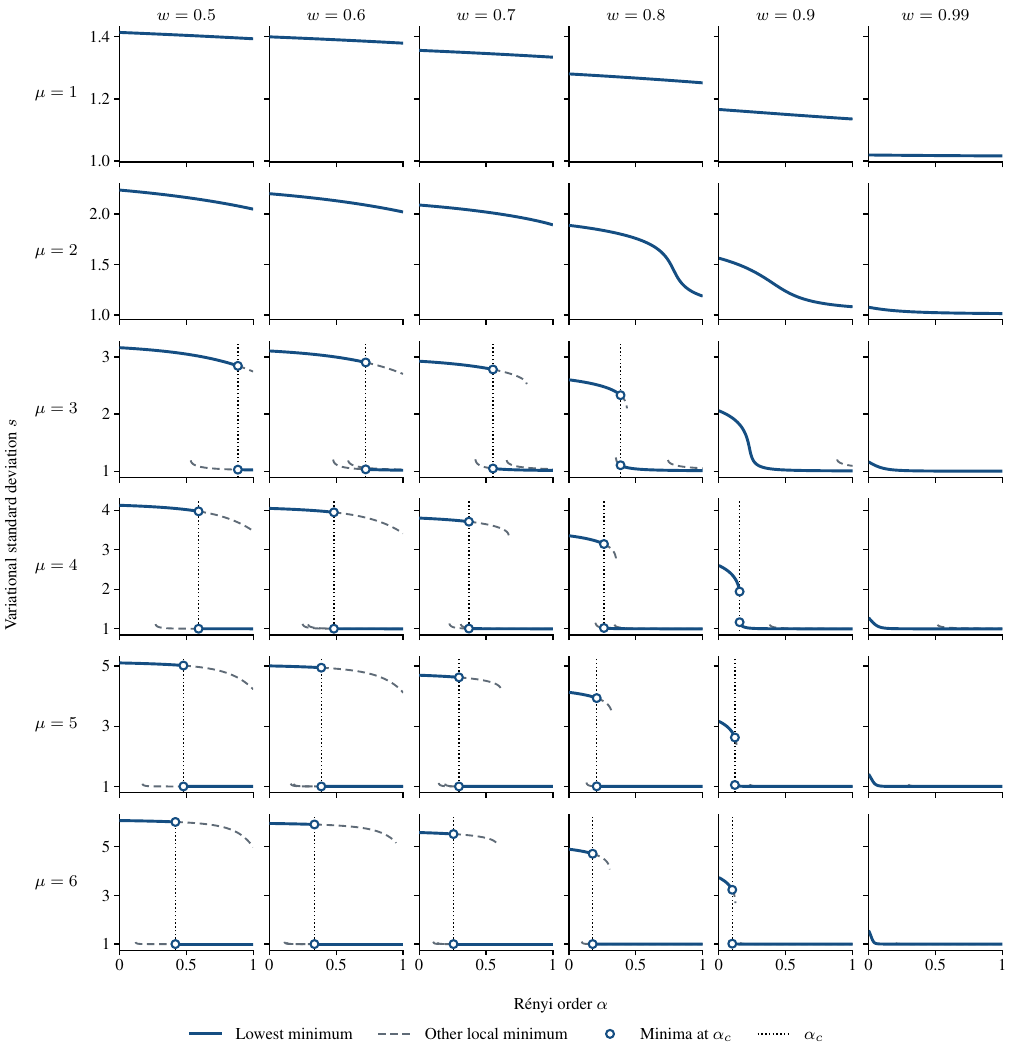}
    \caption{Fitted standard deviations as a function of $\alpha$ for the same targets and with the same conventions as in Figure~\ref{fig:appendix-means}. For $w = 1/2$, the two reflected minima have the same standard deviation, so their curves coincide.}
    \label{fig:appendix-sds}
\end{figure}

Figures~\ref{fig:appendix-means} and~\ref{fig:appendix-sds} show the fitted means and standard deviations, respectively, for the 36 targets in Section~\ref{sec:solution-paths} with
\begin{equation*}
    w\in\{0.50,0.60,0.70,0.80,0.90,0.99\},
    \qquad
    \mu\in\{1,2,3,4,5,6\}.
\end{equation*}
For $w = 1/2$, we plot the signed mean $m$ here and $|m|$ in Figure~\ref{fig:solution-paths}. To compare the fits as $w$ varies with $\mu$ fixed, we use the same vertical scale within each row. Table~\ref{tab:critical-orders} gives the estimated critical orders for all 66 targets.

\begin{table}[hbtp]
    \caption{Estimated critical orders $\alpha_c$ for the 66 targets in Section~\ref{sec:solution-paths}. A dash indicates that we detected no discontinuity.}
    \label{tab:critical-orders}
    \begin{center}
    \begin{tabular}{ccccccc}
        \toprule
        & \multicolumn{6}{c}{Component separation $\mu$} \\
        \cmidrule(lr){2-7}
        $w$ & 1 & 2 & 3 & 4 & 5 & 6 \\
        \midrule
        0.50 & - & - & 0.8851 & 0.5912 & 0.4782 & 0.4180 \\
        0.55 & - & - & 0.8036 & 0.5374 & 0.4336 & 0.3778 \\
        0.60 & - & - & 0.7206 & 0.4829 & 0.3886 & 0.3375 \\
        0.65 & - & - & 0.6365 & 0.4277 & 0.3433 & 0.2971 \\
        0.70 & - & - & 0.5519 & 0.3721 & 0.2978 & 0.2569 \\
        0.75 & - & - & 0.4680 & 0.3165 & 0.2524 & 0.2168 \\
        0.80 & - & - & 0.3858 & 0.2616 & 0.2074 & 0.1773 \\
        0.85 & - & - & 0.3068 & 0.2078 & 0.1634 & 0.1385 \\
        0.90 & - & - & -     & 0.1556 & 0.1205 & 0.1007 \\
        0.95 & - & - & -     & -     & -     & 0.0635 \\
        0.99 & - & - & -     & -     & -     & -     \\
        \bottomrule
    \end{tabular}
    \end{center}
\end{table}

\subsection{Detection and Magnitudes of Discontinuities}
\label{app:jump-magnitudes}

The 2,550 targets in Section~\ref{sec:discontinuity-regimes} include the 66 from Section~\ref{sec:solution-paths}. We record a discontinuity when two distinct local minima exchange optimality among the minima we identify.

For fixed $\mu$, we refine the grid in $w$ wherever we detect a discontinuity at one weight but not at a neighbouring weight. Using a spacing of $0.001$ gives 459 additional targets. We also repeat the search on a shifted grid in $\alpha$ and check the candidate crossings by adaptive quadrature. For example, at $\mu = 2.1$, the lower and upper endpoints of the range of weights for which we detect a discontinuity lie in $[0.719,0.720]$ and $[0.763,0.764]$, respectively.

At each estimated critical order, let $|\Delta m|$ and $|\Delta s|$ be the absolute differences in the means and standard deviations of the two competing Gaussians. To compare the sizes of the jumps across targets, we also divide the Wasserstein-2 distance between the two Gaussians by the standard deviation of $P_{w,\mu}$. This gives
\begin{equation*}
    J = \frac{\sqrt{(\Delta m)^2 + (\Delta s)^2}}
             {\sqrt{1 + 4w(1-w)\mu^2}}.
\end{equation*}
For $w = 1/2$, we choose the signs of the two means so that $|\Delta m|$ is as small as possible.

\begin{figure}[htbp]
    \centering
    \includegraphics[width=\linewidth]{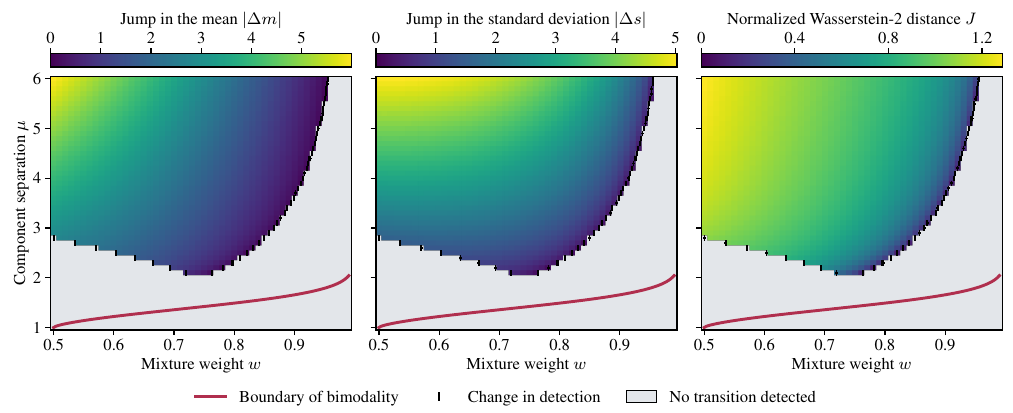}
    \caption{Jumps in the mean (left) and standard deviation (middle) and normalized Wasserstein-2 distance $J$ (right) for the targets in Figure~\ref{fig:discontinuity-regimes}. Grey cells indicate that we detected no discontinuity. Targets above the red curve are bimodal \citep{robertsonDescriptivePropertiesNormal1969, rayTopographyMultivariateNormal2005}. The black marks bracket the boundaries of the region in which we detected a discontinuity.}
    \label{fig:jump-magnitudes}
\end{figure}

As $w$ approaches the upper end of the range over which we detect a discontinuity, the two minima move closer together and the interval of orders over which we find both becomes shorter. For example, at $\mu = 3$ and $w = 0.865$, we obtain $\alpha_c \approx 0.2838$, $|\Delta m| \approx 0.095$ and $|\Delta s| \approx 0.164$.

We then followed the competing stationary points as $w$ varied and checked their objective values by adaptive quadrature to see whether we had missed any discontinuities. We detected five more discontinuities on the original grid and 50 more among the 459 additional targets. For example, at $\mu = 3$ and $w = 0.866$, we detected a discontinuity at $\alpha_c \approx 0.2823$. These additional discontinuities do not change the qualitative conclusions. Figures~\ref{fig:discontinuity-regimes} and~\ref{fig:jump-magnitudes} show the results of the original search.

\subsection{Critical Orders for Large Separation}
\label{app:large-separation-numerics}

For the targets in Section~\ref{sec:large-separation-experiments}, the two components have little overlap. We use this to approximate the integral defining the \smash{R\'enyi} divergence in closed form. Fix $\alpha \in (0,1)$ and $\psi = (m,s) \in \Psi$. As in Appendix~\ref{app:critical-order-proof}, let $I(\alpha,\psi) = \int q_\psi(x)^\alpha p_{w,\mu}(x)^{1-\alpha} \, dx$ and $h(\alpha,\psi) = \log I(\alpha,\psi)$, so that $F_\alpha(\psi) = h(\alpha,\psi)/(\alpha-1)$. Let $\varphi$ denote the standard Gaussian density. Since $\max\{a,b\}^{1-\alpha} \leq (a+b)^{1-\alpha} \leq a^{1-\alpha} + b^{1-\alpha}$ for all $a,b \geq 0$, we have
\begin{equation}\label{eq:closed-form-error}
    0 \leq \bar I(\alpha,\psi) - I(\alpha,\psi) \leq \int q_\psi(x)^\alpha \min\{w\varphi(x-\mu),(1-w)\varphi(x+\mu)\}^{1-\alpha} \, dx,
\end{equation}
where
\begin{align*}
    \bar I(\alpha,\psi)
    &= \int q_\psi(x)^\alpha \left((w\varphi(x-\mu))^{1-\alpha} + ((1-w)\varphi(x+\mu))^{1-\alpha}\right) dx\\
    &= \frac{s^{1-\alpha}}{\sqrt{\alpha+(1-\alpha)s^2}} \left(\begin{aligned}
        &w^{1-\alpha} \exp\left(-\frac{\alpha(1-\alpha)(m-\mu)^2}{2(\alpha+(1-\alpha)s^2)}\right)\\
        &{}+ (1-w)^{1-\alpha} \exp\left(-\frac{\alpha(1-\alpha)(m+\mu)^2}{2(\alpha+(1-\alpha)s^2)}\right)
    \end{aligned}\right).
\end{align*}
We evaluate the right-hand side of \eqref{eq:closed-form-error} using the standard Gaussian distribution function. At each critical order we computed in Section~\ref{sec:large-separation-experiments}, this bound was less than $10^{-16}\,\bar I(\alpha,\psi)$ for both competing Gaussians.

To maximize $\bar I(\alpha,(m,s))$, we first fix $s$ and maximize over $m \in \R$. A maximizer is $m = z\mu$, where $z$ is the largest solution of
\begin{equation*}
    z = \tanh(c+2kz), \qquad c = \frac{1-\alpha}{2}\log\frac{w}{1-w}, \qquad k = \frac{\alpha(1-\alpha)\mu^2}{2(\alpha+(1-\alpha)s^2)},
\end{equation*}
which we solve using Newton's method starting at $z = 1$. Notice that for every $m \in [-\mu,\mu]$, $\bar I(\alpha,(m,s))$ is increasing in $s$ for $s \leq 1$ and decreasing in $s$ for $s \geq \sqrt{1+4\mu^2}$. Thus, it suffices to consider $s \in [1,\sqrt{1+4\mu^2}]$. We search separately over $s \leq r_\mu$ and $s \geq r_\mu$. On each side of $r_\mu$, we use 2,001 equally spaced values of $\log s$ and refine the best value by bounded scalar optimization.

We now give sufficient conditions for a fixed target to satisfy (i) - (iii) of Corollary~\ref{thm:critical-order}. We follow the proof in Appendix~\ref{app:critical-order-proof}, using $H_0(\psi_0)$ in place of its upper bound $(1/2)\log V$. Recall from \eqref{eq:alpha-tilde} that $(1-\tilde\alpha)\log w = -\tilde\alpha H_0(\psi_0)$. As in the proof, for every $\alpha \in (0,1)$ and $\psi \in \mathcal M_\alpha$, we have
\begin{equation}\label{eq:optimal-h-bound}
    h(\alpha,\psi) \geq \max\left\{(1-\alpha)\log w, -\alpha H_0(\psi_0)\right\} \geq (1-\tilde\alpha)\log w.
\end{equation}
Suppose that there exist orders $0 < \alpha_- \leq \tilde\alpha \leq \alpha_+ < 1$ such that
\begin{equation}\label{eq:single-switch-conditions}
\begin{aligned}
    h(\alpha_-,(m,s)) &< (1-\tilde\alpha)\log w \qquad \text{for every } m \in \R \text{ and } s \leq r_\mu,\\
    h(\alpha_+,(m,s)) &< (1-\tilde\alpha)\log w \qquad \text{for every } m \in \R \text{ and } s \geq r_\mu.
\end{aligned}
\end{equation}
We show that (i) - (iii) then hold with $\alpha_- < \alpha_c < \alpha_+$.

First, let $\alpha \in (0,\alpha_-]$ and $\psi = (m,s)$ with $s \leq r_\mu$. Since $h(\alpha,\psi)$ is convex in $\alpha$ and $h(0,\psi) = 0$,
\begin{equation*}
    h(\alpha,\psi) \leq \frac{\alpha}{\alpha_-}h(\alpha_-,\psi) < \frac{\alpha}{\alpha_-}(1-\tilde\alpha)\log w = -\frac{\alpha\tilde\alpha}{\alpha_-}H_0(\psi_0) \leq -\alpha H_0(\psi_0),
\end{equation*}
so $\psi \notin \mathcal M_\alpha$ by \eqref{eq:optimal-h-bound}. Now let $\alpha \in [\alpha_+,1]$ and $\psi = (m,s)$ with $s \geq r_\mu$. By monotonicity of the \smash{R\'enyi} divergence and \eqref{eq:heavy-component-bound},
\begin{equation*}
    F_\alpha(\psi) \geq F_{\alpha_+}(\psi) = -\frac{h(\alpha_+,\psi)}{1-\alpha_+} > \frac{1-\tilde\alpha}{1-\alpha_+}\log(1/w) \geq \log(1/w) \geq F_\alpha(\mu,1),
\end{equation*}
so again $\psi \notin \mathcal M_\alpha$. In the notation of Appendix~\ref{app:critical-order-proof}, we have shown that $T \subseteq (\alpha_-,1]$ and $S \subseteq (0,\alpha_+)$. By \eqref{eq:optimal-h-bound} and \eqref{eq:single-switch-conditions}, we can repeat the convexity argument in that proof with $\alpha_-$ and $\alpha_+$ in place of $\bar\alpha/2$ and $1/2$, respectively. Thus, $\inf T = \sup S$, which gives (i).

Now suppose that $s = r_\mu$. By \eqref{eq:single-switch-conditions} and convexity, $h(\alpha,\psi) < (1-\tilde\alpha)\log w$ for every $\alpha \in [\alpha_-,\alpha_+]$. Together with the two cases above, this rules out $s = r_\mu$ at every order. Also, since $h(\alpha_-,\psi_0) \geq -\alpha_- H_0(\psi_0) \geq (1-\tilde\alpha)\log w$, the first inequality in \eqref{eq:single-switch-conditions} implies that $\sqrt V > r_\mu$. Thus, (a) - (c) of Lemma~\ref{lem:excluded-scale} hold with $r = r_\mu$, and (ii) and (iii) follow as in Appendix~\ref{app:critical-order-proof}.

The conditions in \eqref{eq:single-switch-conditions} are sufficient but not necessary. Since $h \leq \log\bar I$, it suffices to check both inequalities with $\log\bar I$ in place of $h$. We evaluate $H_0(\psi_0)$ by quadrature and search numerically for $\alpha_-$ and $\alpha_+$. If we find such a pair, we estimate $\alpha_c$ by applying Brent's method to the difference between the maxima of $\bar I(\alpha,\cdot)$ over $s \leq r_\mu$ and $s \geq r_\mu$. Of the 781 targets in Section~\ref{sec:large-separation-experiments}, the check failed for only five, all with $w = 0.99$ and $\mu < 27$ (Table~\ref{tab:large-separation-orders}).

\begin{table}[hbtp]
    \caption{Estimated critical orders $\alpha_c$ for large $\mu$. The second column gives the smallest $\mu$ for which the numerical check succeeds at this and all larger values on our grid. We use a spacing of $0.1$ for $\mu < 20$ and $1$ for $20 \leq \mu \leq 100$. The third column gives the smallest $\mu$, rounded up, for which all the conditions on $\mu$ in the proof of Corollary~\ref{thm:critical-order} hold. A dash indicates that the numerical check failed.}
    \label{tab:large-separation-orders}
    \begin{center}
    \begin{tabular}{ccccccccc}
        \toprule
        & \multicolumn{2}{c}{Smallest $\mu$} & \multicolumn{6}{c}{$\alpha_c$ at component separation $\mu$} \\
        \cmidrule(lr){2-3} \cmidrule(lr){4-9}
        $w$ & Check & Proof & $10$ & $10^2$ & $10^3$ & $10^4$ & $10^6$ & $10^8$ \\
        \midrule
        0.50 & 5.1 & 681 & 0.3140 & 0.1519 & 0.1007 & 0.0754 & 0.0502 & 0.0376 \\
        0.55 & 4.6 & 516 & 0.2813 & 0.1336 & 0.0881 & 0.0657 & 0.0436 & 0.0326 \\
        0.60 & 4.3 & 399 & 0.2492 & 0.1163 & 0.0762 & 0.0567 & 0.0375 & 0.0280 \\
        0.65 & 4.0 & 313 & 0.2175 & 0.0998 & 0.0650 & 0.0482 & 0.0318 & 0.0237 \\
        0.70 & 3.7 & 249 & 0.1864 & 0.0841 & 0.0544 & 0.0403 & 0.0265 & 0.0197 \\
        0.75 & 3.8 & 241 & 0.1558 & 0.0690 & 0.0444 & 0.0328 & 0.0215 & 0.0160 \\
        0.80 & 4.1 & 241 & 0.1259 & 0.0546 & 0.0349 & 0.0256 & 0.0168 & 0.0125 \\
        0.85 & 4.6 & 241 & 0.0966 & 0.0407 & 0.0258 & 0.0189 & 0.0123 & 0.0091 \\
        0.90 & 5.9 & 544 & 0.0680 & 0.0273 & 0.0171 & 0.0124 & 0.0081 & 0.0060 \\
        0.95 & 9.3 & 4979 & 0.0397 & 0.0142 & 0.0087 & 0.0062 & 0.0040 & 0.0029 \\
        0.99 & 27 & $1.54 \times 10^7$ & - & 0.0035 & 0.0019 & 0.0013 & 0.0008 & 0.0006 \\
        \bottomrule
    \end{tabular}
    \end{center}
\end{table}

For $w = 0.8$, the check succeeds from $\mu = 4.1$ on the finer grid in Table~\ref{tab:large-separation-orders}, whereas the conditions in Appendix~\ref{app:critical-order-proof} require $\mu \geq 241$. For $\mu \leq 6$ in Figure~\ref{fig:critical-order}(c), we use the estimates from Section~\ref{sec:discontinuity-regimes}. On the grid in Section~\ref{sec:large-separation-experiments}, the estimated critical orders were at most $0.32$ for $\mu \geq 10$ and at most $0.16$ for $\mu \geq 100$. Thus, the fitted Gaussian covers both modes only at small orders when the modes are well separated.

As a check, we repeated the calculation using the multistart search and adaptive quadrature for the 35 targets with $w \in \{0.5,0.6,0.7,0.8,0.9\}$ and $\mu \in \{10,20,50,100,200,500,1000\}$. The two estimates of $\alpha_c$ agreed to within $4 \times 10^{-15}$ and we found no smaller divergence at these orders. For $\mu = 6$ and the same five weights, the estimates obtained using $\bar I$ agreed with those in Section~\ref{sec:discontinuity-regimes} to within $2 \times 10^{-6}$. Since we maximize over $s$ numerically, these checks do not prove (i) - (iii) for any particular target.

\subsection{Discontinuities for Separated Gaussian Mixtures}
\label{app:several-components}

\paragraph{Three components in the plane.}
Suppose that the means of three components in $\R^2$ do not lie on a line and that $w_1 \geq w_2 \geq w_3 > 0$. As in Section~\ref{sec:several-components}, we allow the approximating Gaussian to have an unrestricted covariance matrix. Since $d_{\mathcal C}$ is zero for a singleton, one for a pair and two for all three components,
\begin{equation*}
    f(t) = \min\left\{2t,t+\log\frac{1}{w_1+w_2},\log\frac{1}{w_1}\right\}.
\end{equation*}
Notice that the second line is strictly below the other two if and only if
\begin{equation*}
    \log\frac{1}{w_1+w_2} < t < \log\frac{w_1+w_2}{w_1}.
\end{equation*}
Since $w_2 \geq w_3$, we have $w_2 \geq (1-w_1)/2$ and hence
\begin{equation*}
    (w_1+w_2)^2-w_1 \geq \left(\frac{1+w_1}{2}\right)^2-w_1 = \frac{(1-w_1)^2}{4} > 0.
\end{equation*}
Thus, this interval is nonempty for any choice of positive weights, and the slope of $f$ changes at both endpoints. By Theorem~\ref{thm:separated-mixtures}(ii) and (iv), for all sufficiently large $\mu$, the number of broad directions changes exactly twice, first from two to one and then from one to zero.

For Figure~\ref{fig:components-in-plane}, we take the means to be $(-\mu,0)$, $(\mu,0)$ and $(0,\sqrt{3}\mu)$ and vary $\log_{10}\mu$ from $1$ to $8$ in increments of $0.25$. At $\mu = 10$, we obtain $\alpha_c\log\mu \approx 0.311$ and $0.629$ at the first and second jumps, respectively. At $\mu = 10^8$, the corresponding values are $0.231$ and $0.579$.

\paragraph{Estimating the critical orders.}
Write $b_j = \mu a_j$ and let
\begin{equation*}
    P = \sum_{j=1}^K w_j \mathcal N(b_j,I_d), \qquad
    P_{\mathcal C} = \sum_{j \in \mathcal C}\frac{w_j}{w_{\mathcal C}}\mathcal N(b_j,I_d).
\end{equation*}
Let $b_{\mathcal C}$ and $\Sigma_{\mathcal C}$ be the mean and covariance matrix of $P_{\mathcal C}$, respectively, so that $Q_{\mathcal C} = \mathcal N(b_{\mathcal C},\Sigma_{\mathcal C})$.

We first show \eqref{eq:component-set-bound}. Let $p$ and $p_{\mathcal C}$ be the densities of $P$ and $P_{\mathcal C}$, respectively. Since $p \geq w_{\mathcal C}p_{\mathcal C}$, for any Gaussian $Q$ and $\alpha \in (0,1)$,
\begin{equation*}
    D_\alpha(Q \| P) \leq \log\frac{1}{w_{\mathcal C}} + D_\alpha(Q \| P_{\mathcal C}) = \log\frac{1}{w_{\mathcal C}} + \frac{\alpha}{1-\alpha}D_{1-\alpha}(P_{\mathcal C} \| Q) \leq \log\frac{1}{w_{\mathcal C}} + \frac{\alpha}{1-\alpha}D_{\mathrm{KL}}(P_{\mathcal C} \| Q),
\end{equation*}
where we used the skew symmetry of the \smash{R\'enyi} divergence and its monotonicity in the order. For fixed $\mathcal C$, the last bound is smallest for $Q = Q_{\mathcal C}$ since this Gaussian minimizes the forward KL divergence from $P_{\mathcal C}$.

We estimate the critical orders by the values of $\alpha$ at which the set minimizing the right-hand side of \eqref{eq:component-set-bound} changes. For $P_{w,\mu}$, comparing the bound for the heavier component with that for both components gives precisely $\tilde\alpha$ in \eqref{eq:alpha-tilde}.

Fix the weights and the vectors $a_j$. By \eqref{eq:submixture-kl}, $D_{\mathrm{KL}}(P_{\mathcal C} \| Q_{\mathcal C}) = d_{\mathcal C}\log\mu + O(1)$ as $\mu \to \infty$. For $\alpha = t/\log\mu$, the right-hand side of \eqref{eq:component-set-bound} converges to $d_{\mathcal C}t + \log(1/w_{\mathcal C})$ uniformly for $t$ in bounded intervals in $(0,\infty)$. For finite $\mu$, two sets with the same $d_{\mathcal C}$ can give quite different forward KL divergences, depending on the distances between their means.

Notice that a component with the largest weight gives the constant bound $\log(1/\max_j w_j)$. Thus, for a set with $d_{\mathcal C}>0$ to minimize the bound, $\alpha\log\mu$ must remain bounded. For all sufficiently large $\mu$, it therefore suffices to consider one set of largest total weight for each $d_{\mathcal C}$. In the case of a tie, we choose a set with the smallest forward KL divergence, breaking any remaining ties arbitrarily but consistently. This leaves at most $d+1$ bounds, each affine in $\alpha/(1-\alpha)$, so the minimizing set changes at most $d$ times.

We also use the minimizing set to predict which components the fitted Gaussian covers. For a Gaussian with density $q$, we define the \textit{share} of component $j$ at order $\alpha$ by
\begin{equation*}
    \frac{\int q(x)^\alpha p(x)^{-\alpha} w_j\varphi_d(x-b_j) \, dx}{\int q(x)^\alpha p(x)^{1-\alpha} \, dx},
\end{equation*}
where $\varphi_d$ is the standard Gaussian density on $\R^d$. At $\alpha = 0$, this share is $w_j$. We say that the Gaussian covers component $j$ if its share is at least $w_j/5$.

\paragraph{Numerical procedure.}
We generate 30 mixtures for each $d \in \{1,2,3\}$ and each number of components in $\{3,4,5\}$. We draw the weights uniformly from the simplex and the means independently and uniformly from the unit ball in $\R^d$. For each $\mu \in \{10,10^2,10^4,10^6\}$, we rescale the means so that the smallest distance between two of them is $2\mu$. This gives 1,080 targets. In a separate experiment, we generate 300 univariate mixtures, 100 for each number of components, with weights drawn uniformly from the simplex and independent log-uniform gaps between neighbouring means on $[6,60]$.

For fixed $\alpha \in (0,1)$, we update the mean and covariance matrix of the Gaussian with density $q$ by matching the first two moments of the density proportional to $q^\alpha p^{1-\alpha}$. By Jensen's inequality, this update does not increase the divergence, and its fixed points are precisely the stationary points of $D_\alpha(\cdot \| P)$. We use Newton's method to solve the fixed-point equation, reverting to the above update whenever a Newton step increases the divergence. At each order, we initialize at $Q_{\mathcal C}$ for every nonempty $\mathcal C$ and retain the solution with the smallest divergence.

\begin{figure}[htbp]
    \centering
    \includegraphics[width=3.25in]{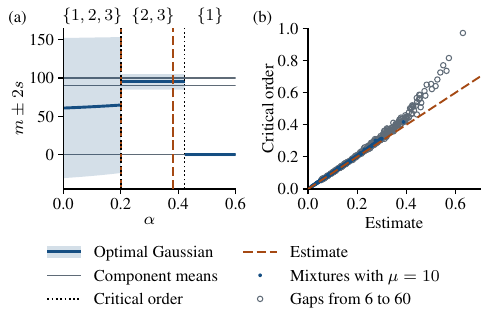}
    \caption{(a) Fitted mean $m$ and $m \pm 2s$ for a mixture with means $0$, $90$ and $100$ and weights $0.36$, $0.32$ and $0.32$, respectively. The sets above the panel indicate the covered components. The dotted lines give the detected critical orders and the dashed lines give their estimates. (b) Detected critical orders and their estimates from \eqref{eq:component-set-bound} for $\mu = 10$ (blue dots) and for univariate mixtures with gaps from $6$ to $60$ between neighbouring means (open circles).}
    \label{fig:several-components}
\end{figure}

For the first 1,080 targets and the mixtures in Figure~\ref{fig:components-in-plane}, we replace $p^{1-\alpha}$ by $\sum_j (w_j\varphi_d(\cdot-b_j))^{1-\alpha}$ as in Appendix~\ref{app:large-separation-numerics}. At the critical orders detected for the 1,080 targets, this changes the divergence by at most $1.2 \times 10^{-14}$. We approximate the share of component $j$ by the fraction of the resulting integral due to the $j$th term. Similarly, neglecting the overlap between components when computing the entropy of $P_{\mathcal C}$ gives
\begin{equation*}
    D_{\mathrm{KL}}(P_{\mathcal C} \| Q_{\mathcal C}) \approx \frac{1}{2}\log\det\Sigma_{\mathcal C} + \sum_{j \in \mathcal C}\frac{w_j}{w_{\mathcal C}}\log\frac{w_j}{w_{\mathcal C}}.
\end{equation*}
For the remaining 300 targets and the example in Figure~\ref{fig:several-components}(a), we use the trapezoidal rule with step size $0.1$ to evaluate both divergences.

For the first 1,080 targets and the example in Figure~\ref{fig:components-in-plane}, we start with 100 equally spaced intervals in $\alpha$ beginning at zero. We choose an upper endpoint at which the fitted Gaussian covers one component and the divergence at every other identified local minimum exceeds $\log(1/\max_j w_j)$ up to a tolerance of $10^{-9}$. By monotonicity in $\alpha$, a Gaussian whose divergence exceeds this bound cannot be optimal at any larger order. For the remaining 300 targets, we use a spacing of $0.01$ from zero to $0.99$ and include $0.998$. We supplement this grid with 60 equally spaced intervals from zero to the smaller of $0.99$ and $1.5$ times the largest estimated critical order from \eqref{eq:component-set-bound}. For Figure~\ref{fig:several-components}(a), we use a spacing of $0.0025$ from zero to $0.9975$ and include $0.998$.

Let $Q$ and $Q'$ be the fitted Gaussians at two neighbouring orders. If $D_{\mathrm{KL}}(Q \| Q') + D_{\mathrm{KL}}(Q' \| Q) \geq 0.05^2$, we bisect the interval between these orders. At the midpoint, we also initialize at $Q$ and $Q'$. If the inequality still holds when the length of the interval is less than $10^{-9}$, we record the midpoint as a critical order. The sum of the two divergences was at least $0.07$ at each of the 2,306 critical orders detected for the 1,380 random mixtures. The sets of covered components were also insensitive to the choice of threshold $w_j/5$. Of the 18,654 ratios of the share of component $j$ to $w_j$ evaluated on either side of the detected critical orders, only 37 were between $0.1$ and $0.3$.

\paragraph{Changes in the number of broad directions.}
For each of the first 1,080 targets, we compute $d_{\mathcal C}$ as the rank of the matrix with columns $b_j-b_i$ for $j \in \mathcal C$, where $i$ is any fixed element of $\mathcal C$. For each value of $d_{\mathcal C}$, only a set with the largest total weight can give the smallest value of $d_{\mathcal C}t+\log(1/w_{\mathcal C})$. We compute the successive slopes of $f$ by comparing these lines.

At each detected jump, let $\psi$ and $\psi'$ be the fitted parameters at the left and right endpoints of the final interval. For each fit, we count the principal standard deviations exceeding $\mu/(\log\mu)^2$ and record the pair $(k(\psi),k(\psi'))$. We omit pairs with equal entries and compare the remaining pairs, in order, with the slopes immediately to the left and right of each change in slope of $f$. Thus, a change from two broad directions to none counts as a single change. This comparison concerns only the detected jumps. In particular, it does not tell us whether a principal standard deviation crosses $r_\mu$ continuously between jumps.

\begin{table}[hbtp]
    \caption{Critical orders for mixtures of three to five Gaussians. Under Agreement, we compare the changes in $k$ at the detected jumps with the changes in the slope of $f$ (Slopes), the total number of jumps with the number of changes in slope (Jumps) and the sets of covered components with those predicted by \eqref{eq:component-set-bound} (Sets). Each column gives the number of mixtures for which we found agreement. We omit the first comparison for the separate sample of 300 mixtures. We report relative errors only for critical orders with a corresponding estimate.}
    \label{tab:several-components}
    \begin{center}
    \setlength{\tabcolsep}{3.75pt}
    \begin{tabular}{cccccccccc}
        \toprule
        & & & & \multicolumn{3}{c}{Agreement} & \multicolumn{3}{c}{Relative error (\%)} \\
        \cmidrule(lr){5-7} \cmidrule(lr){8-10}
        $d$ & $\mu$ & Mixtures & Critical orders & Slopes & Jumps & Sets & Median & 95th percentile & Largest \\
        \midrule
        1 & $10$ & 90 & 107 & 90 & 73 & 83 & 2.2 & 4.8 & 9.0 \\
        1 & $10^2$ & 90 & 95 & 90 & 85 & 88 & 0.77 & 1.7 & 8.3 \\
        1 & $10^4$ & 90 & 93 & 90 & 87 & 90 & 0.25 & 0.49 & 8.3 \\
        1 & $10^6$ & 90 & 92 & 90 & 88 & 90 & 0.12 & 0.22 & 0.83 \\
        \midrule
        2 & $10$ & 90 & 166 & 66 & 60 & 76 & 2.1 & 5.0 & 9.6 \\
        2 & $10^2$ & 90 & 165 & 75 & 73 & 87 & 0.51 & 1.1 & 2.4 \\
        2 & $10^4$ & 90 & 166 & 86 & 86 & 90 & 0.12 & 0.28 & 0.94 \\
        2 & $10^6$ & 90 & 166 & 88 & 88 & 90 & 0.05 & 0.13 & 0.38 \\
        \midrule
        3 & $10$ & 90 & 208 & 55 & 59 & 75 & 2.3 & 6.1 & 9.5 \\
        3 & $10^2$ & 90 & 232 & 80 & 81 & 87 & 0.45 & 2.3 & 7.9 \\
        3 & $10^4$ & 90 & 234 & 88 & 89 & 90 & 0.10 & 0.27 & 3.2 \\
        3 & $10^6$ & 90 & 234 & 89 & 89 & 90 & 0.04 & 0.10 & 3.2 \\
        \midrule
        1 & $3$ to $30$ & 300 & 348 & - & 249 & 253 & 5.1 & 18 & 35 \\
        \bottomrule
    \end{tabular}
    \end{center}
\end{table}

At $\mu = 10^6$, we detect as many jumps as there are changes in the slope of $f$ for 265 of the 270 mixtures (Table~\ref{tab:several-components}). However, the changes in the number of broad directions agree with the changes in slope for 267 mixtures. In two of the three exceptions, the number of broad directions decreases from two to zero at a single jump, whereas the slope decreases from two to one and then to zero. In the remaining case, the fitted Gaussian is broad in two directions on both sides of the first jump, whereas the slope decreases from three to two.

\paragraph{Changes in the set of covered components.}
We detect two jumps for the univariate mixture in Figure~\ref{fig:several-components}(a). For small $\alpha$, the fitted Gaussian covers all three components. Notice that at the first jump it ceases to cover the component with the largest weight, while at the second it concentrates on this same component. Taking $2\mu$ to be the smallest distance between the means gives $\mu = 5$ and $r_\mu \approx 1.93$. At the first jump, $s$ decreases from $44.39$ to $5.08$, so the Gaussian remains broad. At the second, $s$ decreases from $5.03$ to $1$.

We compared the successive changes in the set minimizing the bound in \eqref{eq:component-set-bound} with the pairs of sets covered immediately before and after each detected jump. The two sequences agreed for 234 of the 270 random mixtures at $\mu = 10$, 262 at $\mu = 10^2$ and all 270 at both $\mu = 10^4$ and $\mu = 10^6$. In 35 of the 44 exceptions, the fitted Gaussian gradually ceased to cover at least one component.

To assess the accuracy of the estimated critical orders, we used only the set covered just above each jump. We compared the detected order with the value of $\alpha$ at which \eqref{eq:component-set-bound} predicted a change to this set. We found a match for 1,956 of the 1,958 critical orders for the first 1,080 targets and 338 of the 348 critical orders for the remaining 300 targets. For the latter, the relative error reached $35\%$ (Figure~\ref{fig:several-components}(b)). Only five estimates exceeded the detected order, each by less than $0.8\%$.

\paragraph{Gradual loss of a component.}
A change in the set minimizing the bound need not correspond to a jump. In particular, the probability assigned to a neighbourhood of a component with small weight may decrease continuously with $\alpha$. We use the following heuristic to distinguish the two cases.

Suppose that at some small order the set minimizing the bound changes from $\mathcal C$ to $\mathcal C' = \mathcal C \setminus \{j\}$, where component $j$ has small weight and its mean is far from the other means. Let $b_{\mathcal C'}$ be the mean of $P_{\mathcal C'}$ and write
\begin{equation}\label{eq:gradual-loss}
    \lambda = \frac{w_j}{w_{\mathcal C'}}(b_j-b_{\mathcal C'})^\top\Sigma_{\mathcal C'}^{-1}(b_j-b_{\mathcal C'}).
\end{equation}
Now let $q$ be the density of a Gaussian that covers the components in $\mathcal C'$ and is a stationary point of the divergence. Let $\zeta$ be the ratio of the share of component $j$ to $w_j/w_{\mathcal C}$. We approximate the covariance matrix of this Gaussian by $\Sigma_{\mathcal C'} + \zeta(w_j/w_{\mathcal C'})(b_j-b_{\mathcal C'})(b_j-b_{\mathcal C'})^\top$. Comparing $q^\alpha$ at $b_j$ with its values at the other means gives
\begin{equation*}
    \zeta \approx \exp\left(-\frac{\alpha}{2}\cdot\frac{(b_j-b_{\mathcal C'})^\top\Sigma_{\mathcal C'}^{-1}(b_j-b_{\mathcal C'})}{1+\lambda\zeta}\right).
\end{equation*}
For $\lambda \leq e^2$, the corresponding fixed-point equation has a unique solution $\zeta \in (0,1)$ for each $\alpha > 0$. The solution decreases continuously with $\alpha$, suggesting that the share of component $j$ decreases gradually. For $\lambda > e^2$, there are several solutions at some orders and we expect a jump.

In the two-component case, $\lambda = 4\mu^2(1-w)/w$. For $\mu = 10$, $20$, $50$ and $10^3$, we find numerically that the jump disappears at $\lambda \approx 6.91$, $7.22$, $7.35$ and $7.39$, respectively, compared with $e^2 \approx 7.39$. If the minimizing set loses several components at once, we sum the right-hand side of \eqref{eq:gradual-loss} over these components.

To assess the heuristic, we considered the 2,379 predicted changes from a set to one of its subsets. For $\lambda > e^2$, we detected a jump between the predicted sets in 2,258 of 2,283 cases, compared with only 9 of 96 cases for $\lambda \leq e^2$. In the remaining 25 cases with $\lambda > e^2$, the fitted Gaussian either skipped a predicted set or covered an additional set between two predicted ones.

\paragraph{Numerical checks.}
To check the sensitivity to initialization, we repeated the search with 300 random initializations at each of 1,299 orders for 210 mixtures and found no smaller divergence. For 90 mixtures at $\mu = 10$, we increased the number of intervals in the initial grid from 100 to 501. For 30 of the 300 additional univariate mixtures, we used 500 equally spaced intervals in $[0,0.998]$ and halved the step size in the trapezoidal rule. In all 120 cases, we detected the same number of critical orders. We also recomputed 60 critical orders using BFGS, a separate quadrature rule for the integral of $q^\alpha p^{1-\alpha}$ and Brent's method. The two sets of estimates agreed to within $5 \times 10^{-10}$. For two components, we recovered 121 critical orders from Sections~\ref{sec:discontinuity-regimes} and~\ref{sec:large-separation-experiments} to within $5 \times 10^{-10}$. These numerical checks do not establish that the optimal Gaussian always covers the set minimizing the bound in \eqref{eq:component-set-bound}.

\subsection{Additional Amortization Gap Results}
\label{app:amortization-results}

For each of the two mixtures in Section~\ref{sec:numerical-amortization} with $\mu = 3$ and $w \in \{1/2,0.8\}$, we construct a continuous predictor $f_\delta$ by interpolating between the two competing minima on the interval
\begin{equation*}
    \mathcal I_\delta =
    \left[\alpha_c-\frac{\delta}{2},
          \alpha_c+\frac{\delta}{2}\right],
\end{equation*}
where $\alpha_c$ is the estimated critical order. Outside $\mathcal I_\delta$, we use piecewise linear interpolation in $(m,\log s)$ along the branch with the smallest identified divergence. For $w = 1/2$, we take the noncentred branch with positive mean above $\alpha_c$. On $\mathcal I_\delta$, we interpolate linearly in the same coordinates between the values at the two endpoints.

We consider the six widths
\begin{equation*}
    \delta \in \{0.1,0.05,0.02,0.01,0.005,0.001\}.
\end{equation*}
For each $\delta$, we estimate the average and worst-case amortization gaps,
\begin{equation*}
    \overline{\mathfrak G}_{\mathrm{amort}}(f_\delta)
    =
    \int_0^1 \mathfrak G_{\mathrm{amort}}^\alpha(f_\delta)
    \,d\alpha,
    \qquad
    \mathfrak G_{\mathrm{amort}}^{\max}(f_\delta)
    =
    \sup_{\alpha\in(0,1]}
    \mathfrak G_{\mathrm{amort}}^\alpha(f_\delta).
\end{equation*}
The average is with respect to the uniform distribution on $(0,1]$.

To estimate the gap at a given order, we first refine the minimum of $H_\alpha$ using Newton's method. We initialize at the interpolated parameters on the branch with the smallest identified divergence and require a positive definite Hessian and a gradient norm below $10^{-9}$. We use Gauss-Legendre quadrature with up to 192 nodes. Since $F_\alpha = \alpha H_\alpha$ for $\alpha > 0$, we multiply the difference between $H_\alpha(f_\delta(\alpha))$ and the refined minimum by $\alpha$ to obtain the excess \smash{R\'enyi} divergence.

We split $[0,1]$ at the two endpoints of $\mathcal I_\delta$ and divide each of the resulting intervals into 512 equal subintervals. Thus, the number of points we use on $\mathcal I_\delta$ stays the same as $\delta$ decreases. We estimate the average gap by the composite trapezoidal rule and the worst-case gap by the largest gap on this grid. We repeated the calculation using 256 subintervals in each case. Over both mixtures and all six values of $\delta$, the estimates changed by at most $1.2\times10^{-8}$ and $7.9\times10^{-6}$, respectively.

\begin{table}[htbp]
    \caption{Estimated amortization gaps for $f_\delta$ at $\mu = 3$. We compute the average under the uniform distribution on $(0,1]$ and the maximum over the grid in $\alpha$.}
    \label{tab:amortization-gaps}
    \begin{center}
    \begin{tabular}{ccccc}
        \toprule
        & \multicolumn{2}{c}{$w=0.50$}
        & \multicolumn{2}{c}{$w=0.80$} \\
        \cmidrule(lr){2-3}
        \cmidrule(lr){4-5}
        $\delta$ & Average & Maximum & Average & Maximum \\
        \midrule
        0.100 & $1.637\times10^{-2}$ & 0.3222
              & $7.082\times10^{-4}$ & 0.01322 \\
        0.050 & $8.196\times10^{-3}$ & 0.3226
              & $3.114\times10^{-4}$ & 0.01154 \\
        0.020 & $3.282\times10^{-3}$ & 0.3231
              & $1.135\times10^{-4}$ & 0.01064 \\
        0.010 & $1.642\times10^{-3}$ & 0.3233
              & $5.485\times10^{-5}$ & 0.01038 \\
        0.005 & $8.210\times10^{-4}$ & 0.3234
              & $2.694\times10^{-5}$ & 0.01026 \\
        0.001 & $1.642\times10^{-4}$ & 0.3236
              & $5.309\times10^{-6}$ & 0.01018 \\
        \bottomrule
    \end{tabular}
    \end{center}
\end{table}

\begin{figure}[htbp]
    \centering
    \includegraphics[width=3.25in]{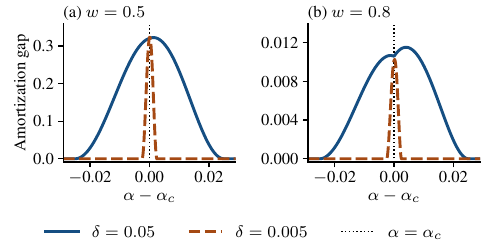}
    \caption{Amortization gap as a function of $\alpha - \alpha_c$ for $\mu = 3$ and $\delta = 0.05$ (solid blue) and $0.005$ (dashed orange). At each order, we compute the gap relative to the smallest \smash{R\'enyi} divergence we found. The vertical scales differ between panels.}
    \label{fig:amortization-gap}
\end{figure}

Notice in Table~\ref{tab:amortization-gaps} that for small $\delta$, halving $\delta$ approximately halves the average gap but has little effect on the maximum. Thus, even when the average gap is small, the gap near $\alpha_c$ can still be substantial.

For $w = 0.8$, decreasing $\delta$ from $0.1$ to $0.001$ reduces the maximum observed gap from $0.013$ to $0.010$. Figure~\ref{fig:amortization-gap} shows how the gap varies with $\alpha$ near $\alpha_c$ for both weights.

The maximum observed gap depends on how we interpolate, so it does not estimate the lower bound in Theorem~\ref{cor:amortization-gap}. For example, let $w = 1/2$ and $\mu = 3$ and hold $\alpha$ fixed at the estimated critical order. Interpolating linearly in $(m,\log s)$ between the two competing Gaussians at this order gives a maximum gap of approximately $0.32$. If we interpolate linearly in $(m,s)$ or $(m,s^2)$, we obtain maximum gaps of approximately $0.24$ and $0.19$, respectively.

Since $f_\delta$ is continuous for each $\delta$, $\mathfrak G_{\mathrm{amort}}^{\max}(f_\delta)$ gives an upper bound on the infimum of the worst-case amortization gap over all continuous functions $f \colon (0,1] \to \Psi$. The maxima in Table~\ref{tab:amortization-gaps} are numerical estimates of these suprema. Theorem~\ref{cor:amortization-gap} in Section~\ref{sec:amortization} gives a lower bound that holds for every continuous predictor under its assumptions.

For comparison, we repeated the experiment with $w = 0.99$ and $\mu = 3$. Since we detected no discontinuity for this target, we centred the interpolation interval at $\alpha = 0.5$. The maximum gap we observed was below $6\times10^{-9}$ for all six values of $\delta$.

\subsection{Simulation Infrastructure}
We ran the experiments in Python~3.12 on a MacBook Pro with an Apple M6 chip and 32\,GB of memory.

\section{Reduction to the Univariate Case}\label{app:multivariate}
Let $P$ be a mixture of two Gaussians on $\R^d$ with means $b_1$ and $b_2$, weights $w$ and $1-w$, respectively, and a common positive definite covariance matrix $\Sigma$. Suppose that the variational family consists of all Gaussians on $\R^d$ with positive definite covariance matrices. Subtracting $(b_1+b_2)/2$, multiplying by $\Sigma^{-1/2}$ and rotating the coordinate axes, we obtain a mixture with means $\mu e_1$ and $-\mu e_1$ and common covariance matrix $I_d$, where $\mu$ is half the Mahalanobis distance between the component means, given by
\begin{equation*}
    \mu = \frac{1}{2}\sqrt{(b_1-b_2)^\top\Sigma^{-1}(b_1-b_2)}.
\end{equation*}
This invertible affine transformation preserves the \smash{R\'enyi} divergence and maps the variational family onto itself.

In these coordinates, the transformed target $P'$ has density $p_{w,\mu}(x)\varphi_{d-1}(z)$, where $\varphi_{d-1}$ is the standard Gaussian density on $\R^{d-1}$. For a variational distribution $Q$ with first marginal $Q_1$ and corresponding marginal density $q_1$, let $\widetilde Q$ have density $q_1(x)\varphi_{d-1}(z)$. By the data processing inequality \citep[Theorem~9]{vanervenRenyiDivergenceKullbackLeibler2014},
\begin{equation*}
    D_\alpha(Q \| P') \geq D_\alpha(Q_1 \| P_{w,\mu}) = D_\alpha(\widetilde Q \| P').
\end{equation*}
Since $\widetilde Q$ belongs to the variational family for any nondegenerate univariate Gaussian $Q_1$, the minimum divergence is the same in both problems. Equality in the data processing inequality holds only if $Q = \widetilde Q$. For $0 < \alpha < 1$, this follows from the equality condition in H\"older's inequality applied to the conditional densities given the first coordinate, and for $\alpha = 1$, it follows from the chain rule for the KL divergence.

Thus, in the transformed coordinates, the optimal multivariate approximations are precisely the distributions $\widetilde Q$ for which $Q_1$ is optimal in the univariate problem. In particular, taking the first marginal of a continuous selection of optimal multivariate approximations would give a continuous selection for the univariate problem. Also, subtracting the common minimum from both sides of the inequality shows that the amortization gap is at least as large as that of the first marginal. Hence, Theorems~\ref{thm:large-separation}, \ref{thm:main-symmetric} and~\ref{thm:imbalanced-continuity}, the two-component case of Corollary~\ref{thm:critical-order} and Theorem~\ref{cor:amortization-gap}(i) extend to this setting.

\end{document}